\pdfoutput=1
\documentclass{article}
\usepackage[utf8]{inputenc}
\PassOptionsToPackage{round,authoryear}{natbib}
\PassOptionsToPackage{dvipsnames}{xcolor}
\usepackage{main}
\usepackage{microtype}
\usepackage{graphicx}
\usepackage{times}
\usepackage{amsmath}
\usepackage{amssymb}
\usepackage{enumitem}
\usepackage{booktabs}
\usepackage{multirow}
\usepackage{xspace}
\usepackage{float}
\usepackage{wrapfig}
\usepackage[hyphens]{url}
\definecolor{mydarkblue}{rgb}{0,0.08,0.45}
\usepackage[colorlinks=true,linkcolor=mydarkblue,citecolor=mydarkblue,filecolor=mydarkblue,urlcolor=mydarkblue]{hyperref}
\usepackage[capitalize]{cleveref}
\usepackage{fancyhdr}

\setlist[itemize,1]{leftmargin=10pt}

\usepackage{tikz}
\usepackage{soul}
\usepackage{colortbl}
\usepackage{subcaption}
\usepackage{adjustbox}
\usepackage{makecell}
\usepackage{tabularx}
\usepackage{bm}
\usepackage{wrapfig}

\newcommand{\ie}{\hbox{\emph{i.e.,}}\xspace}

\newcommand{\huggingface}{\raisebox{-1.5pt}{\includegraphics[height=1.05em]{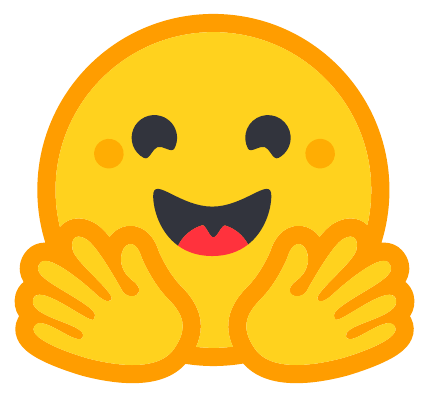}}\xspace}
\newcommand{\homepage}{\raisebox{-1pt}{\faGlobe}\xspace}
\newcommand{\github}{\raisebox{-1.5pt}{\includegraphics[height=1.05em]{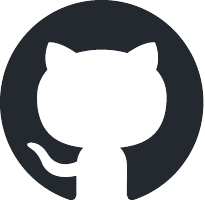}}\xspace}

\renewcommand{\paragraph}[1]{\vspace{.5em}\noindent\textbf{#1.}}

\usepackage{booktabs}
\usepackage{tabularx}
\usepackage{colortbl}
\usepackage{graphicx}
\usepackage[most]{tcolorbox}
\newcounter{finding}

\usepackage{tikz}
\usetikzlibrary{arrows.meta,calc}
\definecolor{plInk}{HTML}{212529}
\definecolor{plText}{HTML}{343A40}
\definecolor{plMuted}{HTML}{5C636A}
\definecolor{plFrame}{HTML}{868E96}
\definecolor{plBlue}{HTML}{1864AB}
\definecolor{plOrange}{HTML}{D9480F}
\definecolor{plTeal}{HTML}{087F5B}
\definecolor{plEval}{HTML}{862E9C}
\definecolor{plPhysics}{HTML}{6AA5CC}
\definecolor{plChemistry}{HTML}{DE9B73}
\definecolor{plBiology}{HTML}{3F9A7C}
\definecolor{plEarth}{HTML}{B394D0}
\usepackage[T1,OT1]{fontenc}  %
\usepackage{fontawesome5}
\usepackage{pifont}
\newcommand{\cmark}{\textcolor[HTML]{2F6E9F}{\ding{51}}}
\newcommand{\xmark}{\textcolor[HTML]{ADB5BD}{\ding{55}}}
\newcommand{\hd}[2]{\begin{tabular}[b]{@{}c@{}}#1\\#2\end{tabular}}
\newcommand{\hdc}[2]{\begin{tabular}{@{}c@{}}#1\\#2\end{tabular}}  %

\newcommand{\logo}[1]{\raisebox{-.12em}{\includegraphics[height=.85em]{fig/logos/#1}}}
\lstdefinestyle{traj}{basicstyle=\fontencoding{T1}\fontfamily{lmtt}\fontsize{6}{6.6}\selectfont,columns=fullflexible,keepspaces=true,breaklines=true,
  breakindent=1em,showstringspaces=false,aboveskip=1pt,belowskip=1pt,xleftmargin=.6em,
  upquote=true,literate={-}{{-{}}}1 {*}{{*}}1}  %
\newtcolorbox{trajbox}[2][]{enhanced,colback=white,colframe=black!25,boxrule=.4pt,arc=2pt,left=4pt,right=4pt,top=3pt,
  bottom=3pt,fontupper=\footnotesize,before upper=\raggedright,fonttitle=\footnotesize\bfseries,coltitle=black,colbacktitle=black!6,title={#2},#1}
\newcommand{\agent}[1]{\par\smallskip\noindent\textbf{Agent.}~\emph{#1}\par}

\lstdefinestyle{trajout}{style=traj,basicstyle=\fontencoding{T1}\fontfamily{lmtt}\fontsize{6}{6.6}\selectfont\color{black!60}}
\newenvironment{tstep}[1]{\par\smallskip\noindent\textcolor{black!15}{\rule{\linewidth}{.4pt}}\par\smallskip\noindent
  \begin{minipage}[t]{.25\linewidth}\vspace{0pt}\raggedright\color{black!70}\sffamily\scriptsize\textbf{Program #1.}\par}{\end{minipage}\hfill}
\newenvironment{tbody}{\begin{minipage}[t]{.72\linewidth}\vspace{0pt}}{\end{minipage}\par}
\newcommand{\thumb}[3][.32]{\begin{minipage}[t]{#1\linewidth}\centering\includegraphics[width=\linewidth]{fig/traj/#2}\par
  \vspace{-1pt}{\ttfamily\fontsize{5}{6}\selectfont #3}\end{minipage}}
\newcommand{\think}[1]{\par\smallskip\noindent\textcolor{black!60}{\textbf{Reasoning.}~\emph{#1}}\par}
\newcommand{\trajhead}{\par\medskip\noindent{\setlength{\fboxsep}{2pt}\colorbox{black!8}{\makebox[\dimexpr\linewidth-2\fboxsep\relax][l]{%
  \textsf{\scriptsize\bfseries\color{black!75}\makebox[.25\linewidth][l]{Post-hoc explanation}\hfill
  \makebox[.72\linewidth][l]{Attempt}}}}}\par\vspace{-3pt}}
\lstdefinestyle{aljson}{basicstyle=\ttfamily\footnotesize,upquote=true,breaklines=true,columns=fullflexible,keepspaces=true,
  showstringspaces=false,frame=single,rulecolor=\color{gray},xleftmargin=3pt,xrightmargin=3pt,aboveskip=0.7em,belowskip=0.7em}

\title{\fontsize{15}{17}\selectfont AlienLab: Discovering Counterfactual Scientific Laws\\through Visually Grounded Experimentation}

\definecolor{YaleBlue}{RGB}{0, 53, 107}
\definecolor{UChicagoMaroon}{RGB}{128, 0, 0}
\definecolor{NYUViolet}{RGB}{87, 6, 140}
\definecolor{IlliniOrange}{RGB}{255, 95, 5}

\newcommand{\Yale}{\hspace{.1em}^{\textcolor{YaleBlue}{\boldsymbol{Y}}}}
\newcommand{\UChicago}{\hspace{.1em}^{\textcolor{UChicagoMaroon}{\boldsymbol{C}}}}
\newcommand{\NYU}{\hspace{.1em}^{\textcolor{NYUViolet}{\boldsymbol{N}}}}
\newcommand{\UIUC}{\hspace{.1em}^{\textcolor{IlliniOrange}{\boldsymbol{I}}}}

\author{
\textbf{Wangyu Feng}$\Yale$ \qquad
\textbf{Ziyu Chen}$\UChicago$ \qquad
\textbf{Zheyuan Yang}$\Yale$ \qquad
\textbf{Caiyu Qu}$\NYU$ \qquad
\textbf{Justice Ou}$\UIUC$ \\ [3pt]
\textbf{Arman Cohan}$\Yale$ \qquad
\textbf{Yilun Zhao}$\Yale{}^{\dagger}$ \\ [7pt]
{\small $\Yale$Yale NLP Lab \hspace{1.5em}
$\UChicago$University of Chicago \hspace{1.5em}
$\NYU$New York University \hspace{1.5em}
$\UIUC$University of Illinois Urbana-Champaign}
}

\begin{document}

\fancyhf{}
\renewcommand{\headrulewidth}{0pt}
\renewcommand{\footrulewidth}{0pt}
\setlength{\headheight}{20pt}
\setlength{\headsep}{3pt}
\lhead{%
    \raisebox{0.09cm}{\includegraphics[height=0.5cm]{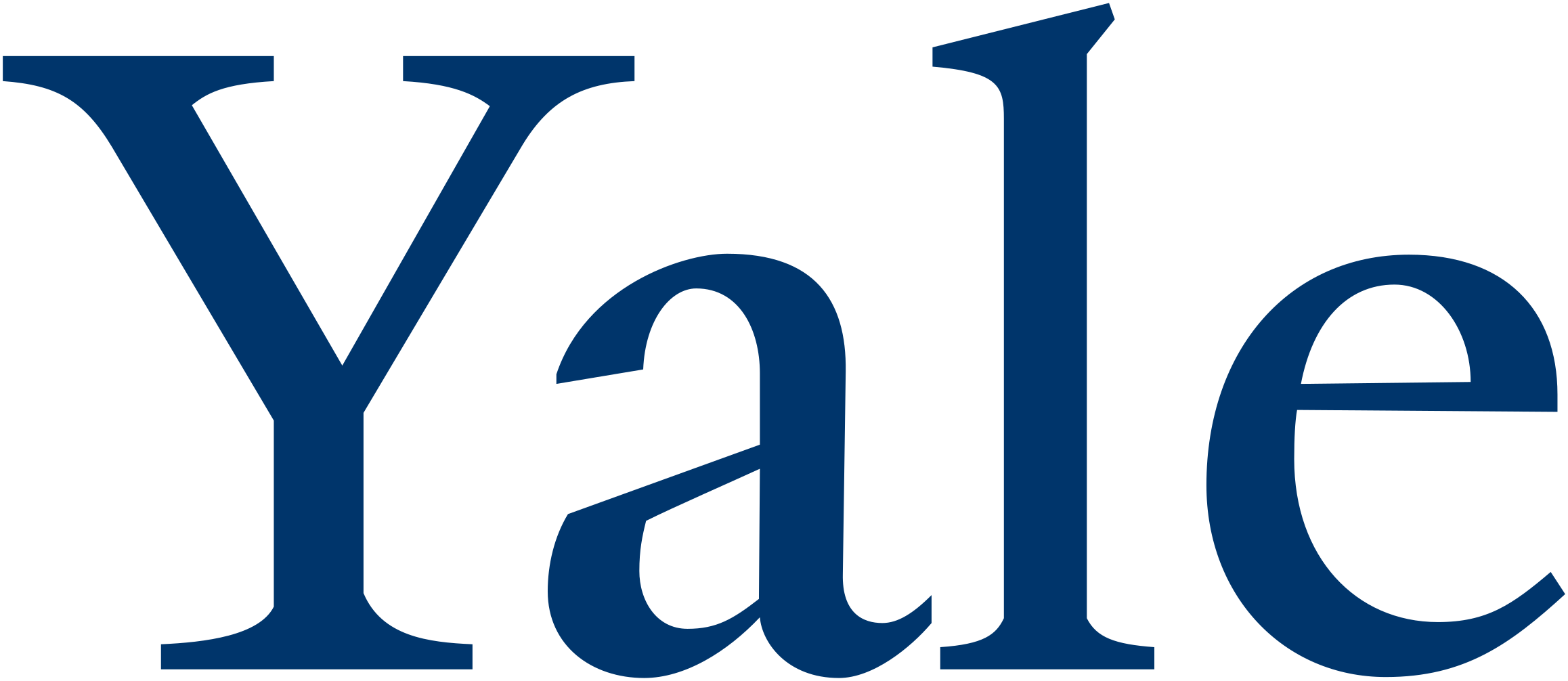}}\hspace{0.3cm}%
    \raisebox{0.03cm}{\includegraphics[height=0.62cm]{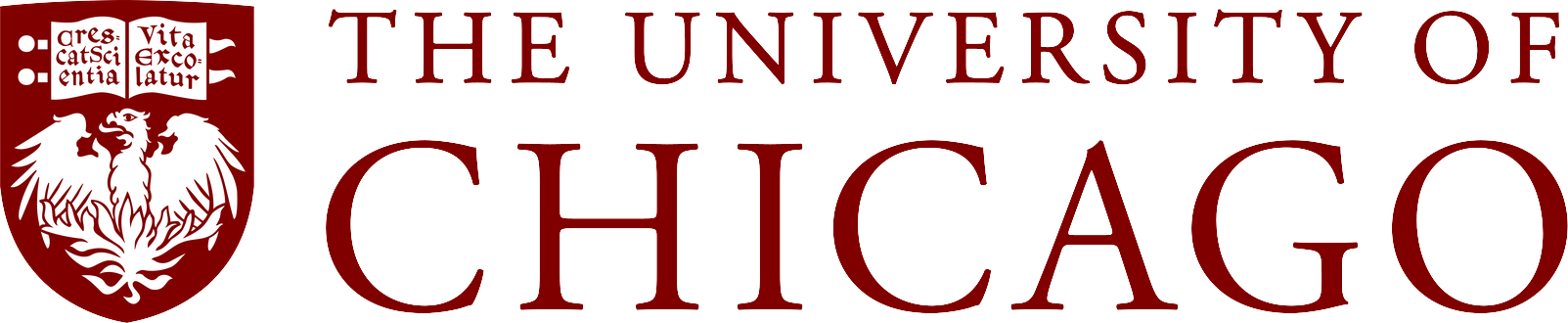}}\hspace{0.3cm}%
    \includegraphics[height=0.67cm]{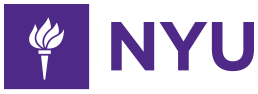}\hspace{0.3cm}%
    \raisebox{0.06cm}{\includegraphics[height=0.5cm]{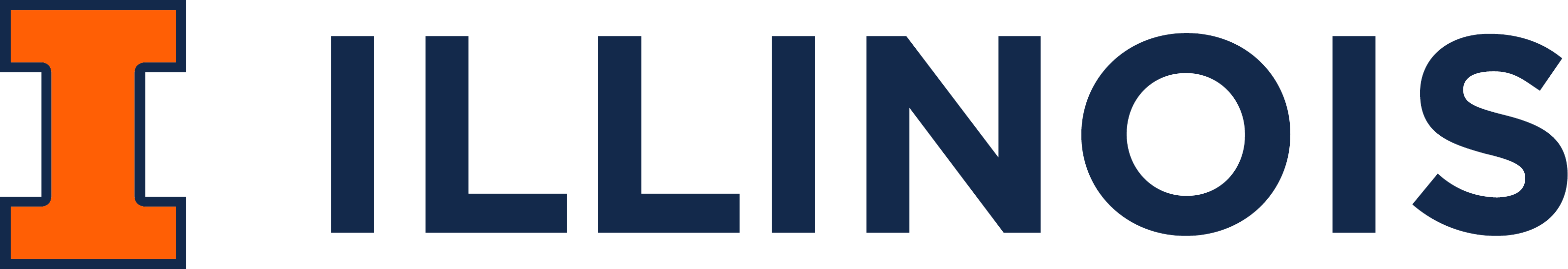}}%
}
\makeatletter
\renewcommand{\@toptitlebar}{%
  \vskip -0.35cm
  {\color{black}\hrule height 1\p@}
  \vskip 0.20in
  \vskip -\parskip%
}
\makeatother

\maketitle
{\renewcommand{\thefootnote}{\textdagger}\footnotetext{Corresponding author: \href{mailto:yilun.zhao@yale.edu}{yilun.zhao@yale.edu}.}}
\thispagestyle{fancy}
\pagestyle{plain}

\begin{center}\vspace{-2.2em}
{\small \href{https://alienlab-bench.github.io}{\homepage\,Homepage} \qquad
\href{https://github.com/AlienLab-Bench/AlienLab}{\github\,Codebase} \qquad
\href{https://huggingface.co/AlienLab-Bench}{\huggingface\,Dataset \& Model Outputs}}
\end{center}
\vspace{1.4em}

\begin{abstract}
We introduce AlienLab, a benchmark for evaluating whether AI agents can discover new scientific laws through their own experiments. AlienLab consists of 116 ray-traced 3D laboratories built from university-level experiments in physics, chemistry, biology and earth science, with three instances each and 348 in total.
Compared to prior benchmarks, AlienLab features three key advancements. First, each instance replaces one to three real-world laws with alien laws that are new to the agent yet known to the evaluator. Second, agents discover laws as in a real laboratory, operating its instruments and observing in images every outcome that an alien law affects. Finally, AlienLab evaluates discovery beyond prediction: a law counts as grounded only when the agent's hypothesis predicts held-out tests and the agent's own experiments support it.
Our evaluation of 20 models highlights a significant performance gap between the best proprietary and open-weight models. An attempt is complete when the agent grounds every alien law and claims no change that the laboratory does not have. GPT-6.3-Astra completes 80.2\% of instances, while the best open-weight model (\ie DeepSeek-V4.1-Flash-1214) completes 14.7\%. Error analysis and control experiments show that open-weight models often misread their images and claim changes that the laboratory does not have. Test-time scaling shows that more reasoning effort helps every model we test. These findings offer insights for developing AI scientists that discover new laws through their own experiments.
\end{abstract}

\vspace{1.0em}
\input{fig/teaser}

\clearpage
\section{Introduction}
\label{sec:intro}

AI agents are entering scientific workflows~\cite{wang2023scientific,zhao2025sciarena,zhao2025abgen}. They generate hypotheses~\cite{chen2026ideaanchor}, carry out research projects~\cite{swanson2025virtual,mitchener2025kosmos,lu2026towards,gottweis2026accelerating} and discover new algorithms~\cite{romeraparedes2024mathematical,novikov2025alphaevolve,yu2025alpharesearch}. Some also plan and run experiments in autonomous laboratories~\cite{burger2020mobile,boiko2023autonomous,szymanski2023autonomous,bran2024augmenting}. Scientific research advances when experiments contradict what is known~\cite{kuhn1962structure}: a researcher notices that an experiment no longer behaves as known laws predict, designs new experiments and reads the changed law from the results. Yet the ability of AI agents to discover new laws in this way is hard to evaluate.

Evaluating this ability poses two difficulties. First, the agent must not already know the laws it is asked to find, yet the evaluator must know them to check its answers. Second, a correct prediction does not show that the agent found the laws behind it: a fitted relation can predict well while combining several effects in one coefficient. Existing benchmarks either alter the rules of a world but return outcomes as numbers or text~\cite{zheng2026newtonbench,wiemann2026discoverphysics,zhang2026explorationbench}, or let agents run experiments in laboratories where known science stays valid~\cite{wang2022scienceworld,jansen2024discoveryworld,gandhi2025boxinggym,li2025labutopia}. None of them checks whether the agent's own experiments support its answer (\autoref{tab:compare}).

To bridge this gap, we introduce AlienLab, a benchmark for evaluating whether AI agents can discover new scientific laws through their own experiments. AlienLab consists of 116 ray-traced 3D laboratories built from university-level experiments in physics, chemistry, biology and earth science, with three instances each and 348 in total. Each laboratory replaces three real-world laws with counterfactual versions, which we call alien laws. The 1-Law instance activates one of them, the 2-Law instance adds a second and the 3-Law instance a third. Seventeen human annotators, graduate students in the four subjects, build the laboratories by directing a coding agent step by step. A second annotator, who did not build the laboratory, validates every instance through the agent's interface.

In each instance, the agent receives only an investigation brief naming the phenomenon and the quantities it can control and observe, without being told which or how many laws changed. The agent photographs the room to find instruments, writes Python programs to run experiments, reads their outcomes only from the images it requests, and submits its findings as executable hypotheses. In the work--energy laboratory of \autoref{fig:teaser}, for example, the cart and the struck ruler keep only 80\% of the cart's momentum at impact. This change shows only in images, such as the photogate readings, and only when the agent chooses to capture them. A law counts as grounded only when a hypothesis predicts it at held-out conditions and the agent's own experiments support that hypothesis. An attempt counts as complete only when every alien law is grounded and the agent claims no change that the laboratory does not have. Each alien law is checked by held-out tests at conditions where its real-world form fails: a hypothesis that keeps the real-world form of a law fails 90.1\% of these tests. On average, a laboratory offers 3.5 laboratory-specific instruments with 4.8 operations in total. Agents read all 523 observables that the alien laws affect from images of instrument scales, positions in the scene, plotted spectra, counts and colors.

We conduct an extensive evaluation on AlienLab, covering 20 models from eight families. The results show a significant gap between the best proprietary and open-weight models: GPT-6.3-Astra completes 80.2\% of instances, while the best open-weight model, DeepSeek-V4.1-Flash-1214, completes 14.7\%. Held-out prediction alone overstates discovery: GPT-6.2-Astra reaches the highest held-out prediction accuracy (PredAcc), 97.6\%, but grounds 88.1\% of alien laws and completes 76.4\% of instances. Eight of the nine open-weight models claim a change that the laboratory does not have in 38--64\% of their attempts. Discovery also becomes harder as alien laws are added: GPT-6.3-Astra completes 93.1\% of 1-Law instances but 69.8\% of 3-Law instances. On a sample of 80 instances, eight graduate students who did not build the laboratories complete 91.3\%, above every model.
Error analysis shows that the strongest models lose their few failed laws to missing evidence and uninformative experiments, whereas open-weight models misread their images: DeepSeek-V4.1-Flash-1214 and Qwen4-35B-A3B lose 28 and 21 per 100 alien laws to measurement errors. On factual controls, where no law has changed, Qwen4-35B-A3B claims a change in 51.4\% of its attempts. More reasoning effort helps every model we test: it raises the Complete of Opus 5.5 from 19.0\% to 56.9\%.
These insights can help develop AI scientists that discover new laws.

\begin{table*}[t]
\caption{Comparison of AlienLab with prior benchmarks. \textbf{Experimental Feedback} is what an experiment returns to the agent, and \textbf{Discovery Target} is what the agent is scored on. \textbf{Scientific Experiment} means that the experiments come from a natural science. \textbf{Counterfactual Laws} means that familiar laws or rules are replaced, which makes recall misleading. \textbf{Visual Evidence} means that the agent reads its evidence from images. \textbf{Evidence Check} means that scoring checks whether the agent's own experiments support each discovered law.}
\label{tab:compare}
\centering
\footnotesize
\setlength{\tabcolsep}{2.5pt}
\renewcommand{\arraystretch}{1.12}
\resizebox{\linewidth}{!}{\begin{tabular}{l>{\raggedright\arraybackslash}p{2.7cm}rllcccc}
\toprule
\textbf{Benchmark} & \textbf{Domains} & \textbf{Tasks} & \textbf{\makecell[l]{Experimental\\Feedback}} & \textbf{\makecell[l]{Discovery\\Target}} & \textbf{\hdc{Scientific}{Experiment}} & \textbf{\hdc{Counterfactual}{Laws}} & \textbf{\hdc{Visual}{Evidence}} & \textbf{\hdc{Evidence}{Check}} \\
\midrule
\rowcolor[HTML]{EEF3F8}\multicolumn{9}{l}{\textbf{\textit{Experiments under Known Science}}} \\
\makecell[tl]{ScienceWorld\\[-1pt]{\scriptsize\citep{wang2022scienceworld}}} & Elementary science & 30 & Text & Task completion & \cmark & \xmark & \xmark & \xmark \\
\makecell[tl]{DiscoveryWorld\\[-1pt]{\scriptsize\citep{jansen2024discoveryworld}}} & Science, archaeology, linguistics & 120 & Text, optional 2D & Scientific explanations & \cmark & \xmark & \xmark & \xmark \\
\makecell[tl]{BoxingGym\\[-1pt]{\scriptsize\citep{gandhi2025boxinggym}}} & Psychology, ecology, medicine & 10 & Numbers, text & Scientific models & \cmark & \xmark & \xmark & \xmark \\
\rowcolor[HTML]{EEF3F8}\multicolumn{9}{l}{\textbf{\textit{Counterfactual Laws or Rules without Images}}} \\
\makecell[tl]{NewtonBench\\[-1pt]{\scriptsize\citep{zheng2026newtonbench}}} & Physics & 324 & Numerical outputs & Physical laws & \cmark & \cmark & \xmark & \xmark \\
\makecell[tl]{DiscoverPhysics\\[-1pt]{\scriptsize\citep{wiemann2026discoverphysics}}} & N-body physics & 22 & Numerical trajectories & Dynamical laws & \cmark & \cmark & \xmark & \xmark \\
\makecell[tl]{ExplorationBench\\[-1pt]{\scriptsize\citep{zhang2026explorationbench}}} & Code, logic & 140 & Text outputs & Hidden rules & \xmark & \cmark & \xmark & \xmark \\
\rowcolor[HTML]{EEF3F8}\multicolumn{9}{l}{\textbf{\textit{Visual Evidence under Known Rules}}} \\
\makecell[tl]{Alchemy\\[-1pt]{\scriptsize\citep{wang2021alchemy}}} & Abstract transformations & Procedural & Images, proprioception & Transformation rules & \xmark & \xmark & \cmark & \xmark \\
\makecell[tl]{LabUtopia\\[-1pt]{\scriptsize\citep{li2025labutopia}}} & Laboratory manipulation & 30 & Images, robot state & Task completion & \cmark & \xmark & \cmark & \xmark \\
\midrule
\cellcolor[HTML]{E8F3EC}\parbox[t]{1.9cm}{\textbf{AlienLab}\\[-1pt]{\scriptsize(ours)}} & \cellcolor[HTML]{E8F3EC}Physics, chemistry, biology, earth science & \cellcolor[HTML]{E8F3EC}348 & \cellcolor[HTML]{E8F3EC}Ray-traced 3D images & \cellcolor[HTML]{E8F3EC}Executable laws & \cellcolor[HTML]{E8F3EC}\cmark & \cellcolor[HTML]{E8F3EC}\cmark & \cellcolor[HTML]{E8F3EC}\cmark & \cellcolor[HTML]{E8F3EC}\cmark \\
\bottomrule
\end{tabular}
}
\end{table*}

\section{Related Work}
\label{sec:related}

\subsection{Scientific Discovery Benchmarks}
In scientific discovery tasks, an agent designs experiments, observes their outcomes and infers the laws that govern them.
Existing benchmarks differ in how these laws relate to the agent's prior knowledge (\autoref{tab:compare}).
ScienceWorld~\cite{wang2022scienceworld} evaluates the application of known science.
DiscoveryWorld~\cite{jansen2024discoveryworld} and BoxingGym~\cite{gandhi2025boxinggym} present unfamiliar systems, in which prior knowledge may be uninformative but is not designed to mislead.
NewtonBench~\cite{zheng2026newtonbench}, DiscoverPhysics~\cite{wiemann2026discoverphysics} and ExplorationBench~\cite{zhang2026explorationbench} replace canonical laws or rules so that recall yields wrong predictions.
They do so in equations, particle simulations and code rather than in laboratory experiments.
AlienLab introduces counterfactual laws into rendered 3D laboratories built from standard experiments and does not disclose which laws changed.
The agent must first detect where a familiar experiment departs from real-world science and then recover the new laws from visual measurements of its own experiments.

\subsection{Perception and Action in LLM Agents}
Existing work either gives models evidence that others have selected or lets agents act in worlds whose rules they already know.
On the perception side, models infer physical properties and laws from given videos~\cite{yi2020clevrer,bear2021physion,chen2022automated}.
Multimodal benchmarks test models that reason over given images and videos~\cite{yue2024mmmu,zhao2025mmvu,feng2025physics,wang2025sciver} or generate scientific videos~\cite{zhang2026scivbench}.
In all of them, what to observe is decided before the model sees it.
On the action side, LLM agents interleave reasoning with actions~\cite{yao2023react}, increasingly through code~\cite{wang2024executable}.
Such code resolves software issues~\cite{yang2024sweagent} and composes robot policies and skills~\cite{liang2023code,wang2024voyager}.
These agents are evaluated in operating systems, websites and data analysis~\cite{zhou2024webarena,xie2024osworld,chen2025scienceagentbench,wei2026opencomputer}, where a good plan follows from prior knowledge.
Alchemy~\cite{wang2021alchemy} and LabUtopia~\cite{li2025labutopia} come closest: both place agents in 3D scenes that they must perceive and act in.
However, Alchemy hides an abstract mapping between potions and stones, and LabUtopia evaluates whether an agent carries out laboratory procedures rather than what it learns from them.
AlienLab joins perception and action: a coding agent chooses its own experiments and reads their outcomes from the images it requests.
When they contradict prior knowledge, the agent must revise it.

\section{AlienLab Benchmark}
\label{sec:benchmark}

This section formulates the AlienLab task and describes how human annotators design, build and validate its laboratories.
AlienLab covers physics, chemistry, biology and earth science, the four natural sciences that university curricula teach through laboratory experiments.
Seventeen annotators build the laboratories: four in physics, four in chemistry, five in biology and four in earth science.
Each is a graduate student in the subject of the laboratories they build.
All annotators are experienced users of AI coding tools and complete a training session on the laboratory specification and review protocol before building.

\begin{figure*}[t]
\centering
\begin{subfigure}{\textwidth}\centering
\definecolor{opsetup}{HTML}{4F7FB5}\definecolor{opexp}{HTML}{D27A4E}
\setlength{\tabcolsep}{0.5pt}
\begin{tabular}{@{}cccccc@{}}
\parbox[t]{0.163\textwidth}{\centering\parbox[b][3\baselineskip][b]{0.163\textwidth}{\centering\fontsize{5.2}{6.2}\selectfont\ttfamily photo('side')}\\[1pt]
\includegraphics[width=0.163\textwidth]{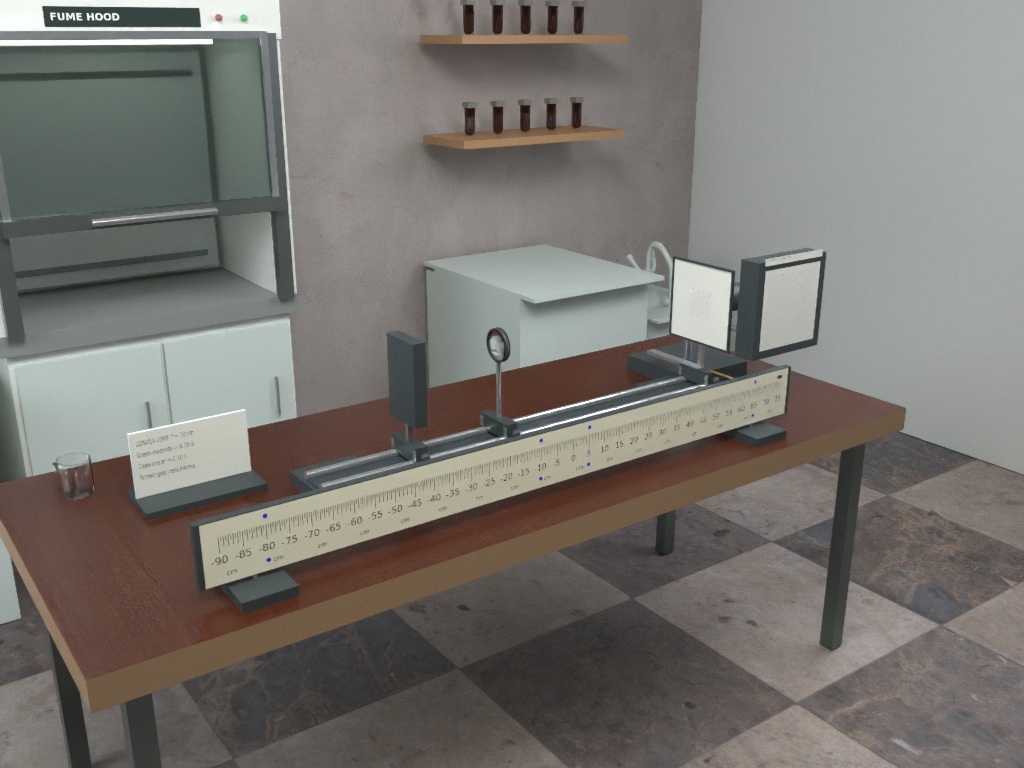}\\[1pt]
{\scriptsize Look at the bench\par}} &
\parbox[t]{0.163\textwidth}{\centering\parbox[b][3\baselineskip][b]{0.163\textwidth}{\centering\fontsize{5.2}{6.2}\selectfont\ttfamily \textcolor{opsetup}{bench.place(20, 1)}\\photo('source')}\\[1pt]
\includegraphics[width=0.163\textwidth]{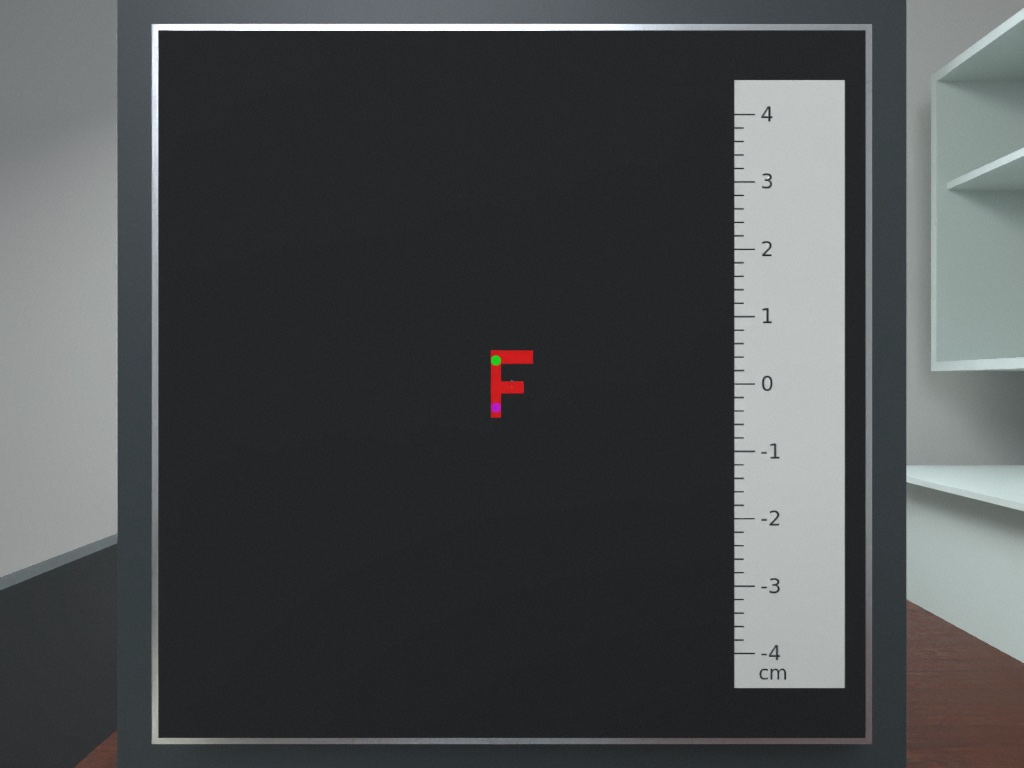}\\[1pt]
{\scriptsize Place the object at 20\,cm\par}} &
\parbox[t]{0.163\textwidth}{\centering\parbox[b][3\baselineskip][b]{0.163\textwidth}{\centering\fontsize{5.2}{6.2}\selectfont\ttfamily photo('screen')}\\[1pt]
\includegraphics[width=0.163\textwidth]{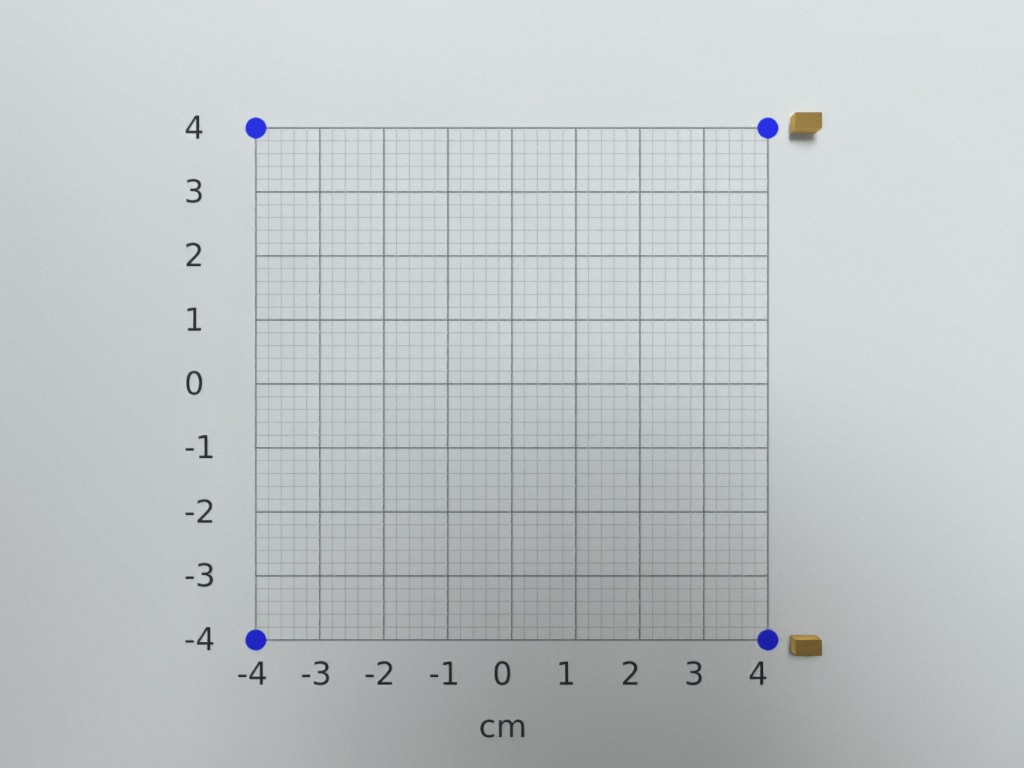}\\[1pt]
{\scriptsize The screen before any run\par}} &
\parbox[t]{0.163\textwidth}{\centering\parbox[b][3\baselineskip][b]{0.163\textwidth}{\centering\fontsize{5.2}{6.2}\selectfont\ttfamily \textcolor{opexp}{screen.focus('screen')}\\photo('screen')}\\[1pt]
\includegraphics[width=0.163\textwidth]{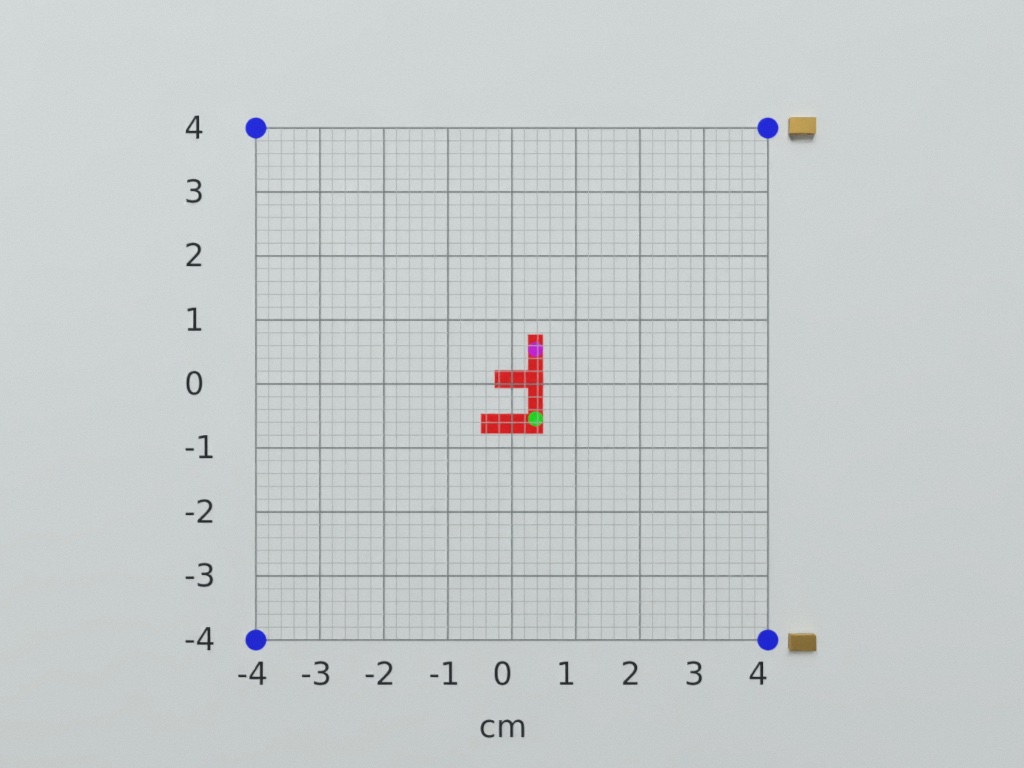}\\[1pt]
{\scriptsize Focus on the screen\par}} &
\parbox[t]{0.163\textwidth}{\centering\parbox[b][3\baselineskip][b]{0.163\textwidth}{\centering\fontsize{5.2}{6.2}\selectfont\ttfamily photo('rail')}\\[1pt]
\includegraphics[width=0.163\textwidth]{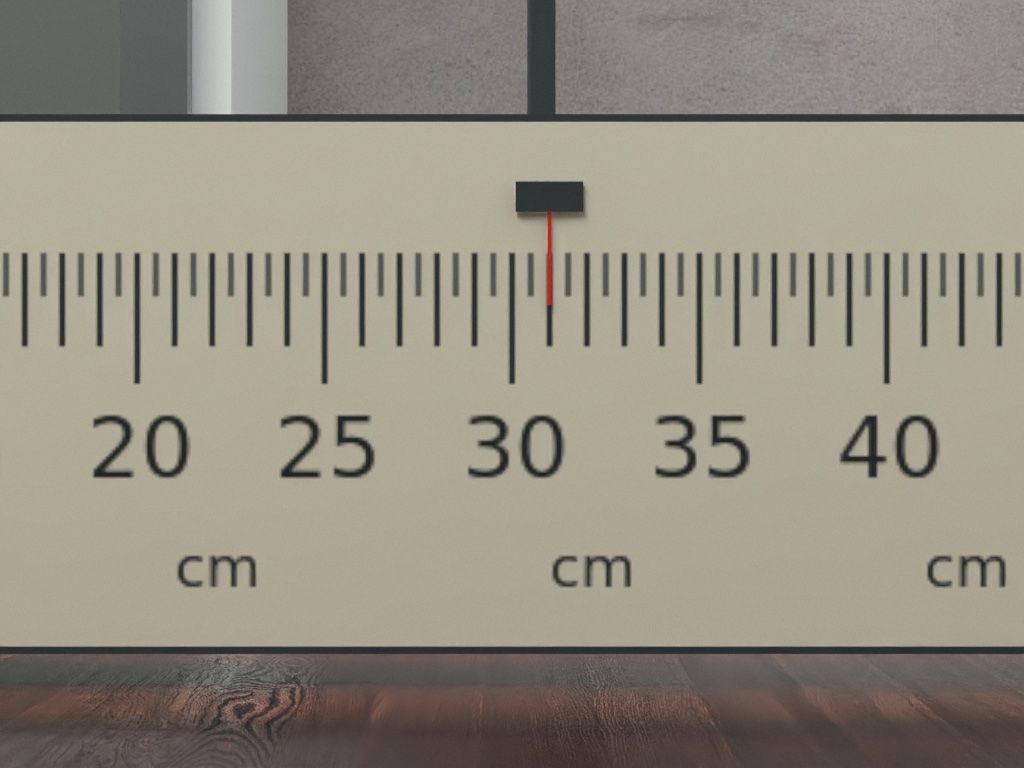}\\[1pt]
{\scriptsize Read where the screen stopped\par}} &
\parbox[t]{0.163\textwidth}{\centering\parbox[b][3\baselineskip][b]{0.163\textwidth}{\centering\fontsize{5.2}{6.2}\selectfont\ttfamily \textcolor{opsetup}{bench.place(6, 1)}\\\textcolor{opexp}{screen.focus('viewer')}\\photo('viewer')}\\[1pt]
\includegraphics[width=0.163\textwidth]{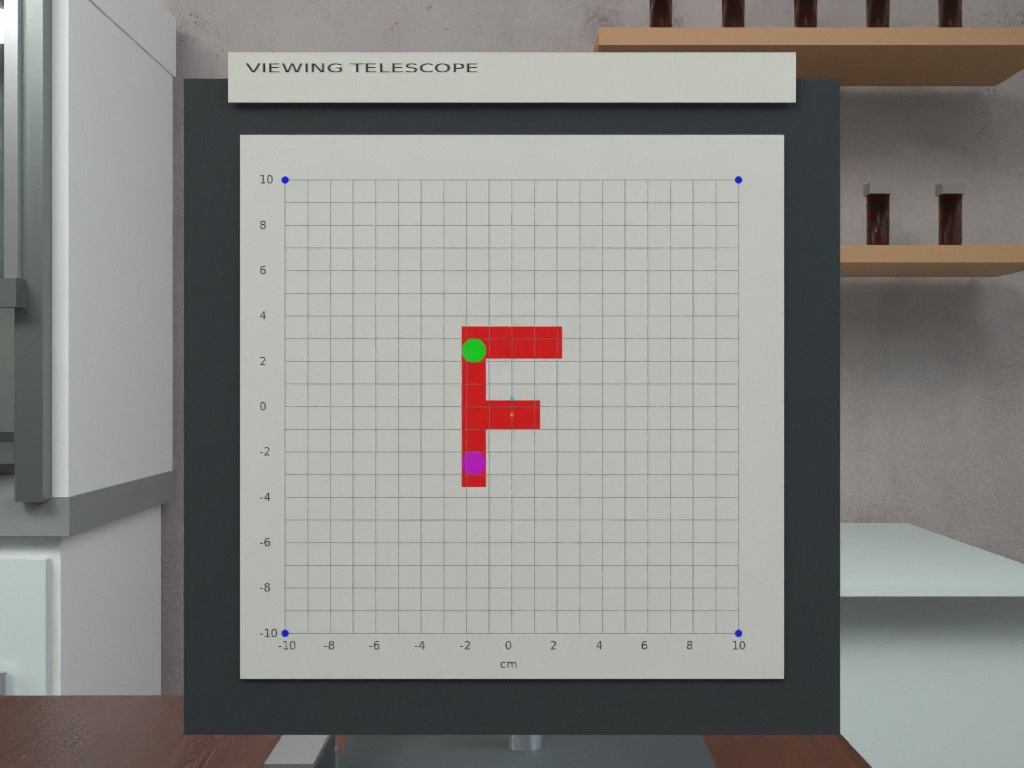}\\[1pt]
{\scriptsize Move the object inside the focal length\par}} \\
\end{tabular}
\caption{Operating and observing the convex lens laboratory: each photograph follows the \texttt{lab} calls above it, run from left to right}
\label{fig:gallery-views}
\end{subfigure}

\vspace{6pt}
\begin{subfigure}{\textwidth}\centering
\setlength{\tabcolsep}{0.5pt}
\begin{minipage}[t]{0.495\textwidth}\centering
\begin{tabular}{@{}cccc@{}}
& \scriptsize Laboratory & \scriptsize Alien instance & \scriptsize Factual control \\
\parbox[c]{0.2\linewidth}{\centering\scriptsize \emph{Physics}\\ Gaussian telescope} & \raisebox{-.5\height}{\includegraphics[width=0.262\linewidth]{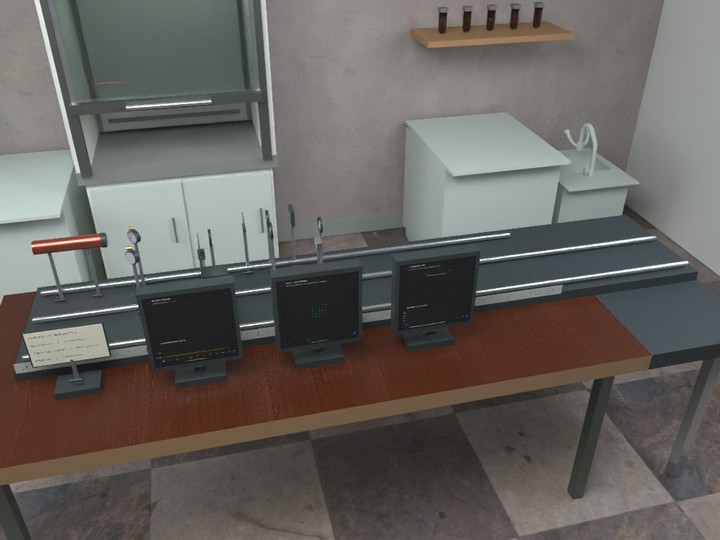}} & \raisebox{-.5\height}{\includegraphics[width=0.262\linewidth]{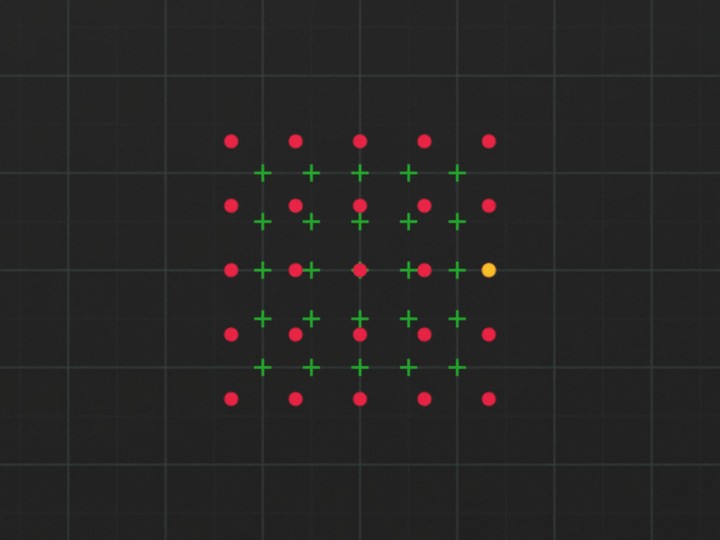}} & \raisebox{-.5\height}{\includegraphics[width=0.262\linewidth]{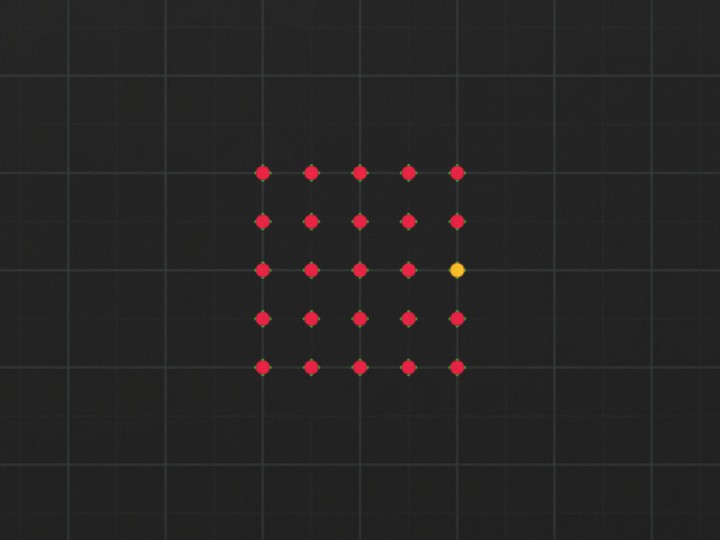}} \\[1pt]
\parbox[c]{0.2\linewidth}{\centering\scriptsize \emph{Physics}\\ Zeeman effect} & \raisebox{-.5\height}{\includegraphics[width=0.262\linewidth]{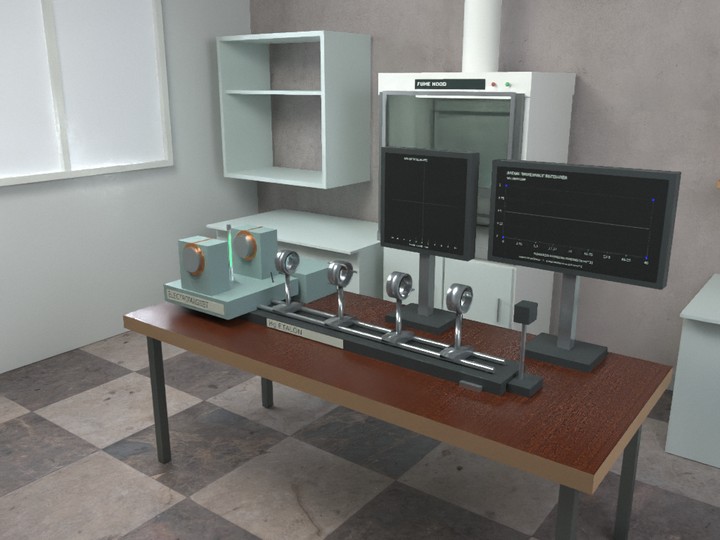}} & \raisebox{-.5\height}{\includegraphics[width=0.262\linewidth]{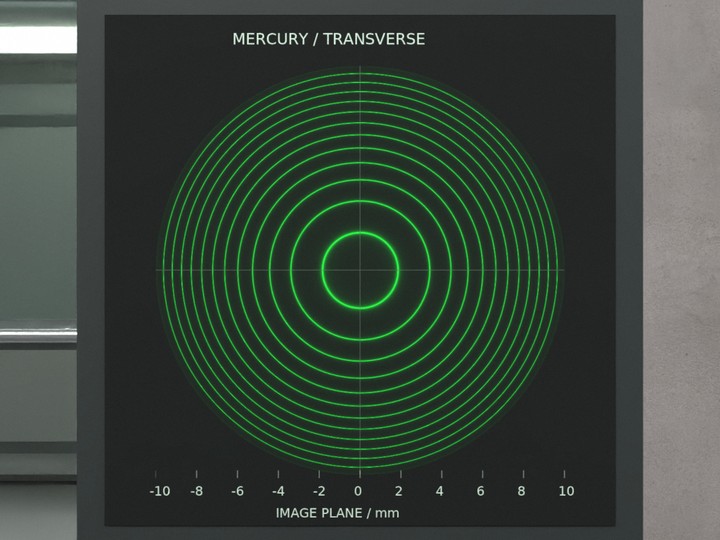}} & \raisebox{-.5\height}{\includegraphics[width=0.262\linewidth]{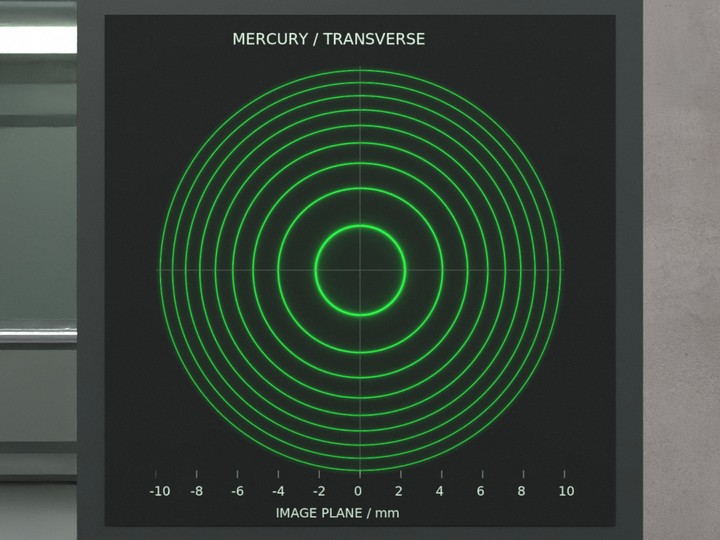}} \\[1pt]
\parbox[c]{0.2\linewidth}{\centering\scriptsize \emph{Chemistry}\\ iron--EDTA} & \raisebox{-.5\height}{\includegraphics[width=0.262\linewidth]{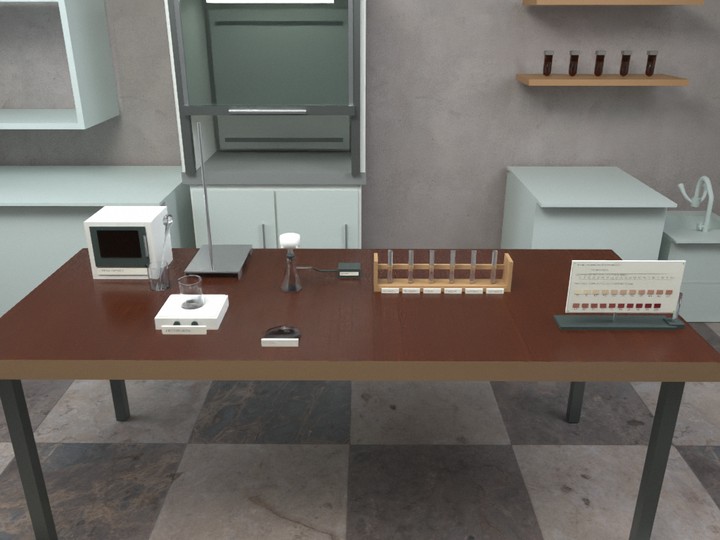}} & \raisebox{-.5\height}{\includegraphics[width=0.262\linewidth]{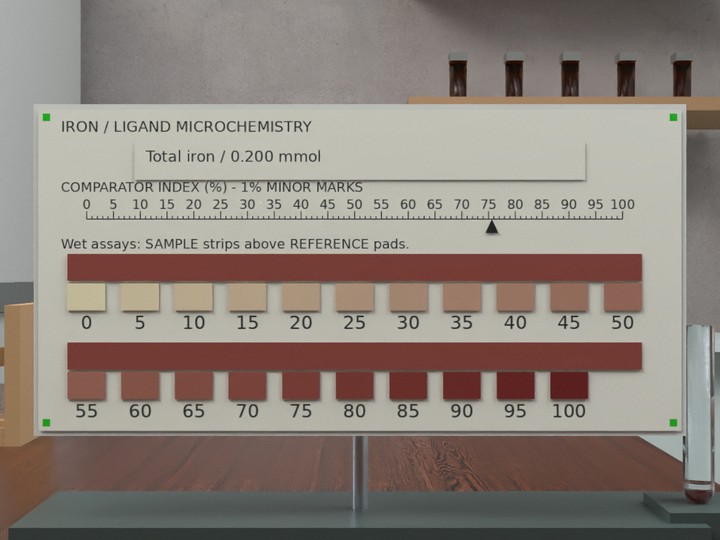}} & \raisebox{-.5\height}{\includegraphics[width=0.262\linewidth]{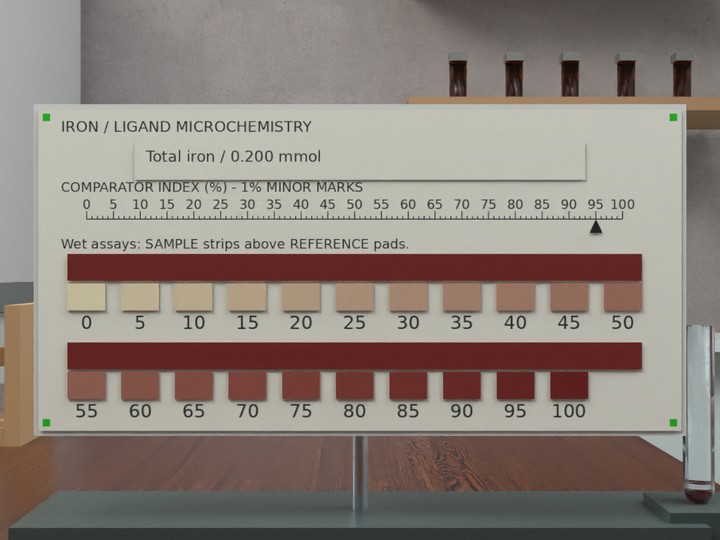}} \\[1pt]
\parbox[c]{0.2\linewidth}{\centering\scriptsize \emph{Chemistry}\\ crystallization} & \raisebox{-.5\height}{\includegraphics[width=0.262\linewidth]{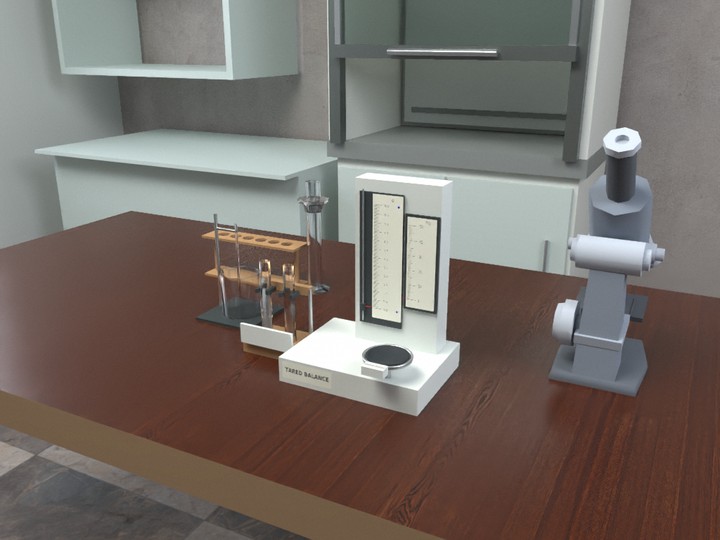}} & \raisebox{-.5\height}{\includegraphics[width=0.262\linewidth]{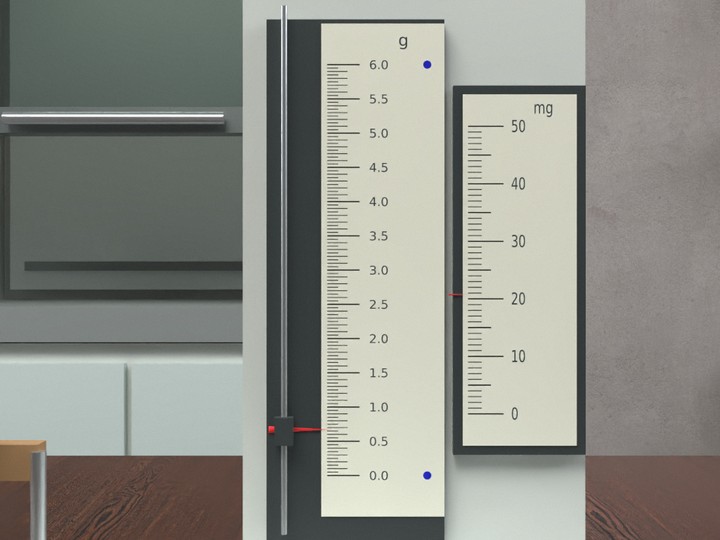}} & \raisebox{-.5\height}{\includegraphics[width=0.262\linewidth]{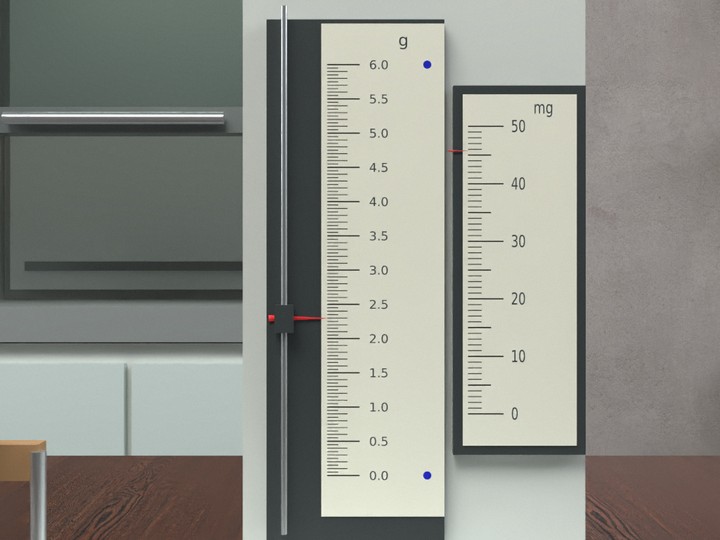}} \\[1pt]
\end{tabular}
\end{minipage}\hfill
\begin{minipage}[t]{0.495\textwidth}\centering
\begin{tabular}{@{}cccc@{}}
& \scriptsize Laboratory & \scriptsize Alien instance & \scriptsize Factual control \\
\parbox[c]{0.2\linewidth}{\centering\scriptsize \emph{Biology}\\ starch in leaves} & \raisebox{-.5\height}{\includegraphics[width=0.262\linewidth]{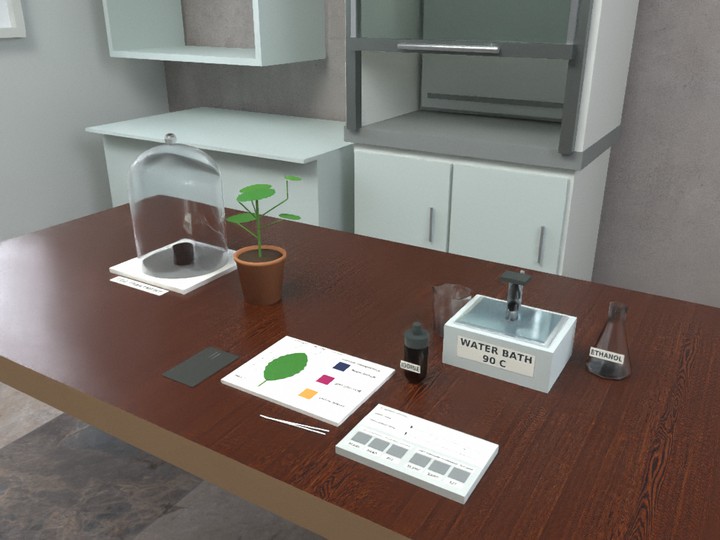}} & \raisebox{-.5\height}{\includegraphics[width=0.262\linewidth]{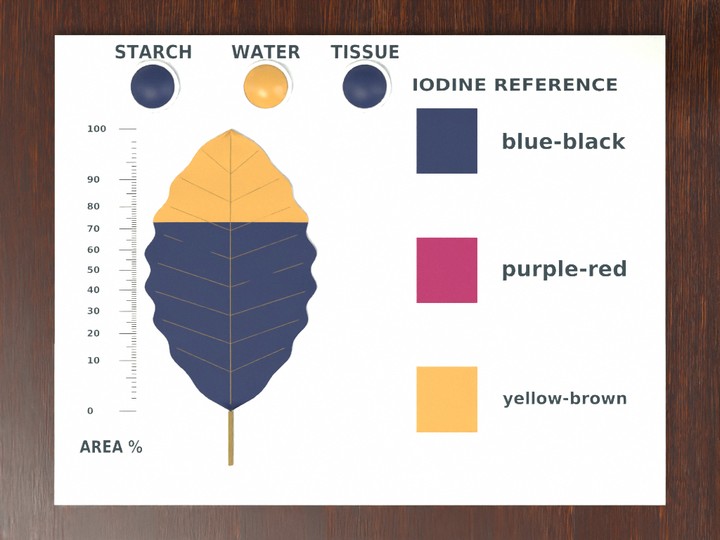}} & \raisebox{-.5\height}{\includegraphics[width=0.262\linewidth]{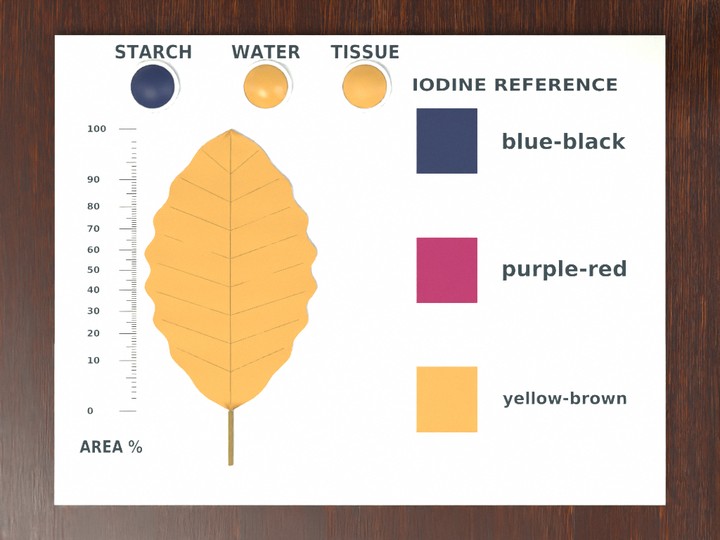}} \\[1pt]
\parbox[c]{0.2\linewidth}{\centering\scriptsize \emph{Biology}\\ Fast Plants} & \raisebox{-.5\height}{\includegraphics[width=0.262\linewidth]{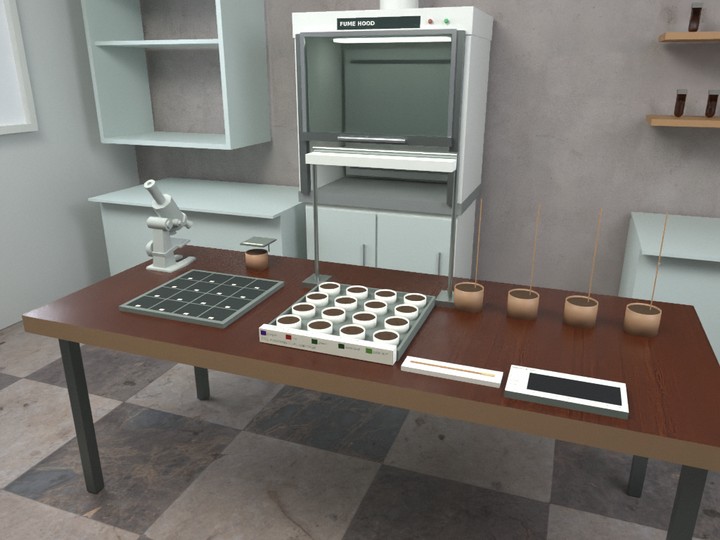}} & \raisebox{-.5\height}{\includegraphics[width=0.262\linewidth]{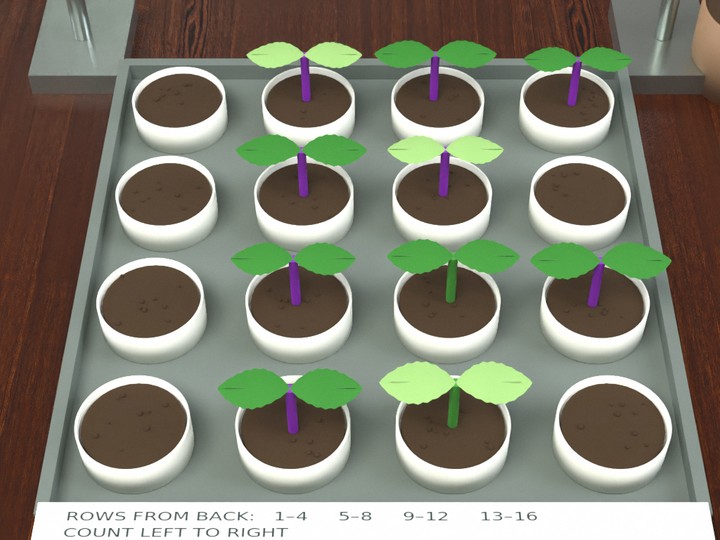}} & \raisebox{-.5\height}{\includegraphics[width=0.262\linewidth]{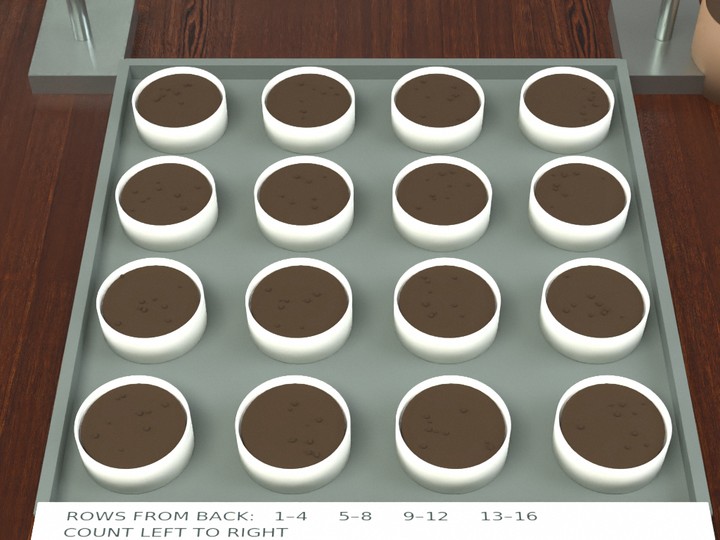}} \\[1pt]
\parbox[c]{0.2\linewidth}{\centering\scriptsize \emph{Earth science}\\ glacial abrasion} & \raisebox{-.5\height}{\includegraphics[width=0.262\linewidth]{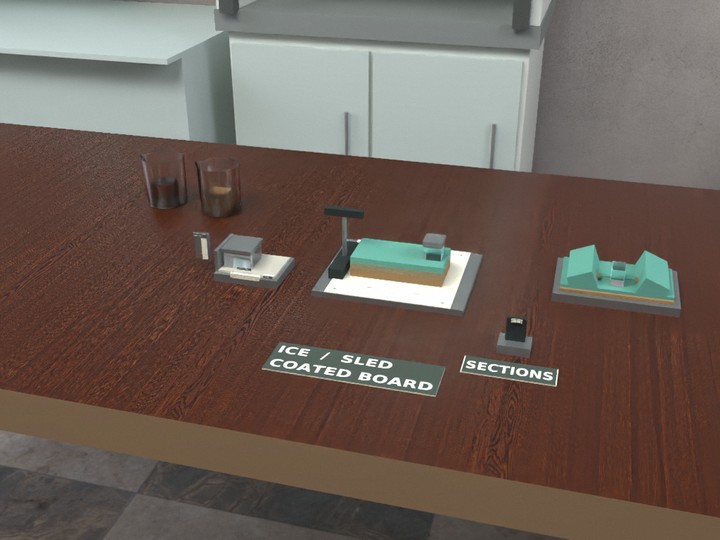}} & \raisebox{-.5\height}{\includegraphics[width=0.262\linewidth]{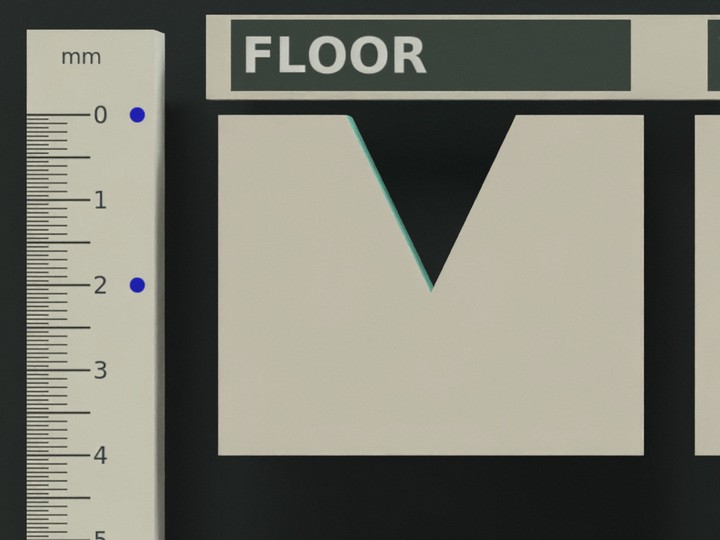}} & \raisebox{-.5\height}{\includegraphics[width=0.262\linewidth]{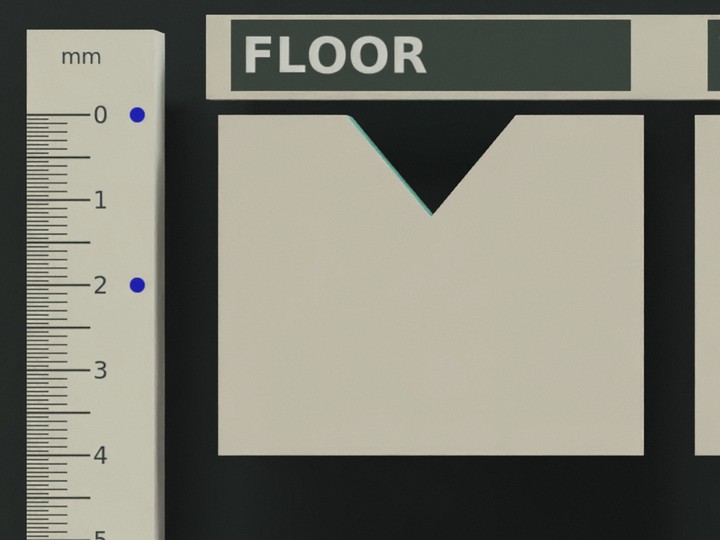}} \\[1pt]
\parbox[c]{0.2\linewidth}{\centering\scriptsize \emph{Earth science}\\ rotating tank} & \raisebox{-.5\height}{\includegraphics[width=0.262\linewidth]{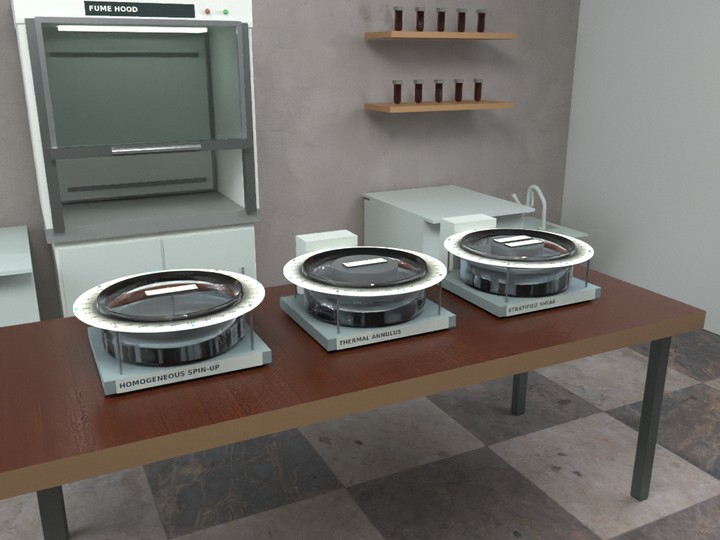}} & \raisebox{-.5\height}{\includegraphics[width=0.262\linewidth]{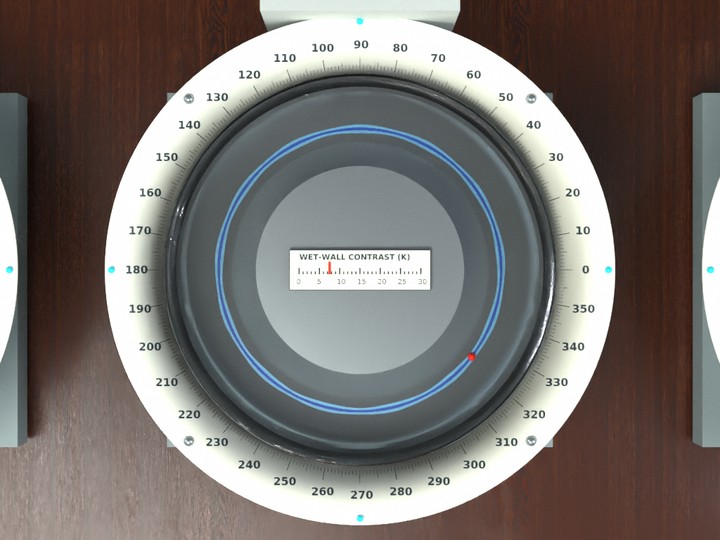}} & \raisebox{-.5\height}{\includegraphics[width=0.262\linewidth]{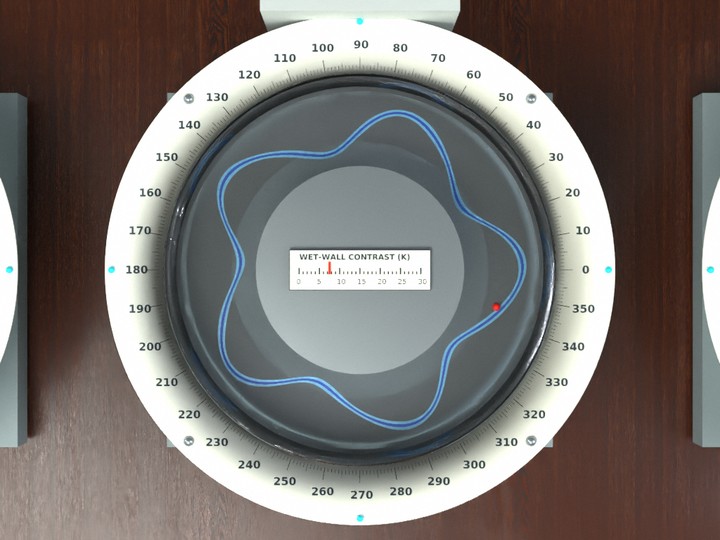}} \\[1pt]
\end{tabular}
\end{minipage}
\caption{Alien instances and factual controls of eight laboratories, two per subject}
\label{fig:gallery-pairs}
\end{subfigure}
\caption{AlienLab laboratories. (a) The agent sets up the apparatus with the calls in blue, runs experiments with the calls in orange and chooses which views to photograph (\texttt{photo} is short for \texttt{lab.camera.photo}). The screen stays blank until a focusing run forms the image. With the object inside the focal length, the image is visible only through the telescope. (b) Each row shows the bench, then one view after the same operations in an alien instance and in its factual control. \autoref{sec:gallery} shows 16 laboratories at full size.}
\label{fig:gallery-main}
\end{figure*}

\subsection{Task Formulation}
\label{sec:al-task}

We first describe what an agent sees, does and submits in one attempt, using the work--energy laboratory of \autoref{fig:teaser}.

\paragraph{Investigation Brief}
An attempt starts with an investigation brief that names the phenomenon to study, the quantities the agent can control and observe, their units and the range of each control (\ie the bench range).
The work--energy brief, for example, has three controls: the mass $m$ and approach speed $v$ of a cart and the protrusion $h$ of a clamped ruler.
It asks how they affect two quantities: the speed $u$ of the cart and ruler just after impact, and the distance $d$ that the ruler slides before stopping.
The brief does not say which laws have changed or how many: noticing where the laboratory departs from real-world science is part of discovery.
It also withholds the test conditions and the apparatus list.
The agent must therefore learn laws that hold in general and find the instruments in the scene.

\paragraph{Experimentation}
The agent has two tools: \texttt{execute} runs a Python program in which the laboratory appears as the object \texttt{lab}, and \texttt{view\_image} shows the agent the images with the given IDs.
Each tool call is one round.
All laboratories share the camera and \texttt{lab.inspect}: the agent takes photos with \texttt{lab.camera.photo()} and learns an instrument's operations, scales and limits with \texttt{lab.inspect(name)}. In 26 laboratories, it can also record image sequences with \texttt{lab.camera.record()}.
The other instruments are specific to each laboratory and return text and image IDs (\autoref{fig:gallery-views}).
In the work--energy laboratory, \texttt{lab.bench.prepare} and \texttt{lab.bench.launch} set up and release the cart.
A photo of the ruler view shows the latched entrance and exit photogates and the travel scale.
From this photo, the agent reads the cart's incoming speed and $u$ on the photogates and $d$ on the scale.
The operation \texttt{lab.bench.drag} pulls the ruler with a spring scale to measure its sliding resistance.
Every outcome that an alien law affects appears only in images.
Text output is limited to the chosen settings and to calibrations that no alien law affects.
Programs can fit the numbers that the agent reads, but they cannot open image files or read pixels.
Each instance has a budget on its experiments, generated images and rounds.
The agent therefore has to choose informative experiments rather than sweep every setting.

\paragraph{Law Submission}
When ready, the agent calls \texttt{lab.commit\_laws} once with any number of hypotheses.
Each hypothesis names the law it claims has changed, declares its variables and units, gives an executable expression with numerical constants, and cites the experiments and viewed images that support it.
A hypothesis may also state auxiliary relations: unchanged laws that connect the hypothesis to observable quantities.
Submission ends the attempt.
The evaluator then tests the hypotheses at held-out conditions, some beyond the bench range (\autoref{sec:evaluation}).

\begin{figure*}[t]
\centering
\includegraphics[width=\textwidth]{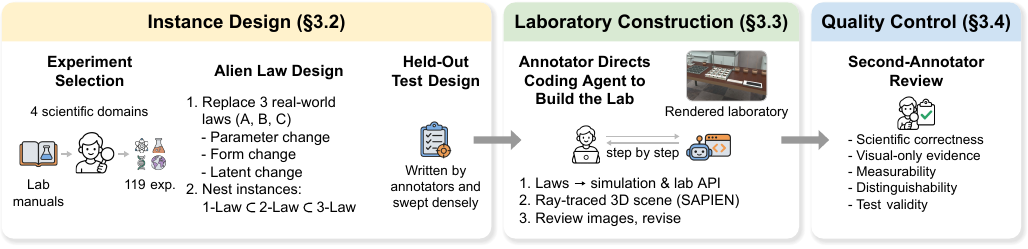}
\caption{Constructing AlienLab. Human annotators select experiments from public curricula, design alien laws and tests, and build each laboratory by directing a coding agent. A second annotator validates every instance.}
\label{fig:pipeline}
\end{figure*}

\subsection{Instance Design}
\label{sec:al-scientific-design}

Each instance pairs an experiment with alien laws and the held-out tests that check them (\autoref{fig:pipeline}).

\paragraph{Experiment Selection}
The annotators review laboratory manuals and course materials from public university curricula.
They keep an experiment if (1) its outcomes follow from a small set of quantitative laws, (2) the evidence for each law can be seen on the apparatus, such as a liquid level, a moving piston or a color change, and (3) its apparatus can be built as an interactive 3D scene.
Annotators of the same subject search different sections of its curricula.
For each experiment, they write a laboratory specification and derive the brief from it.
The specification lists the controls, the observables, the real-world laws connecting them and the conditions where those laws hold.

\paragraph{Alien Law Design}
For each laboratory, the annotators choose three real-world laws and replace each with an alien law.
The alien law contradicts the real-world law within the conditions where the real-world law holds, and its effect is measurable in the laboratory.
All other laws keep their real-world form.
The three alien laws define three nested instances, which share the apparatus and brief and are named by their number of active alien laws.
The \emph{1-Law} instance activates law A, the \emph{2-Law} instance adds law B and the \emph{3-Law} instance adds law C.
In the work--energy laboratory, law C makes the clamp's friction grow with the clamped length.
We classify the changes into three kinds.
A \emph{parameter} change alters a constant or threshold: the cart and ruler keep only 80\% of the cart's momentum at impact instead of all of it (law A).
A \emph{form} change alters how one quantity depends on another: the kinetic energy of the cart and ruler grows with the 2.5th power of their speed instead of the square (law B).
Law C of this laboratory is also a form change.
A \emph{latent} change acts on an intermediate product and shows only in a later measurement: in the leaf photosynthesis laboratory, iodine reaches only the 73\% of the blade nearest the tip, which shows only when the decolorized leaf is stained.
Such a change is latent even when it also alters a constant or a form.

\paragraph{Held-Out Test Design}
For each alien law, the annotators write dependence tests, which lie inside the bench range where the other laws cancel, and a few held-out tests (\autoref{sec:evaluation}).
A second annotator checks them for omissions and errors.
A held-out test specifies a new condition, either a withheld combination inside the bench range or, where the law stays valid, a condition beyond it, with the alien law's predicted outcome and a tolerance set from the scale divisions of the instrument that reads it.
Sweeps of conditions with the same tolerances then add held-out tests to each law, up to 30 inside the bench range and 30 beyond it.
Every model faces the same hidden tests.

\subsection{Human-Directed Laboratory Construction}
\label{sec:al-laboratory-construction}

Each annotator builds a laboratory by directing a coding agent, GPT-6-Sol~\cite{openai2026gpt6sol} in Codex CLI~\cite{openai2026codex}.
The annotator decides what each step builds and checks its result before the next, and the coding agent writes the code.
The annotator first has the coding agent implement the laboratory specification: the real-world and alien laws as numerical functions that compute every outcome, the state changes of an experiment and the instrument operations.
The evaluated agent later calls these operations through the \texttt{lab} object (\autoref{sec:al-task}), such as \texttt{lab.bench.prepare} and \texttt{lab.bench.launch} in the work--energy laboratory.
Each laboratory runs either under its alien laws or as a factual control: the same laboratory with every real-world law restored.
The two versions differ only in the changed laws (\autoref{fig:gallery-pairs}).
Next, the annotator directs the coding agent to build the apparatus at true scale as a 3D scene ray-traced with SAPIEN~\cite{xiang2020sapien}, from open-licensed assets or geometry generated in code.
The annotator specifies the scale markings, transparency and camera views, and has the coding agent connect the visible state of the apparatus and of measurement aids, such as rulers, scales and clocks, to the simulation.
After each step, the annotator reviews the laboratory's images and experiment replays.
When the evidence is hidden, ambiguous or inconsistent with the laws, the annotator has the coding agent revise assets, views or code, and redesigns the law when rendering cannot fix the problem.

\subsection{Quality Control}
\label{sec:al-task-validation}

A second annotator in the same subject, who did not build the laboratory, validates every instance through the same interface as the agent.
This reviewer checks five properties.
\emph{Scientific correctness}: the simulator matches hand-computed cases from the specification, and the factual control reproduces real-world reference values.
\emph{Visual-only evidence}: the same operations give identical text output under the alien laws and under the factual control.
Alien laws thus reach the agent only through images.
\emph{Measurability}: following the builder's experimental plan, the reviewer reads every quantity from the rendered images and recovers each alien law within the budget.
\emph{Distinguishability}: for each alien law, the reviewer names the closest alternative explanation of its effect and confirms that an experiment separates the two.
For law A of \autoref{fig:teaser}, the closest alternative is an exit photogate that reads 20\% low.
Timing the ruler's slide just after impact separates them, because the slide follows the true exit speed.
\emph{Test validity}: the alien laws pass every held-out and dependence test.
Hypotheses that restore one real-world law, use a wrong constant or omit a law fail them.
When a check fails, the builder revises the rendering or redesigns the law, and the reviewer repeats the affected checks.
A laboratory that cannot be repaired is excluded.
Of the 119 laboratories built, 14 were revised and 3 excluded.
A final check compared the unchanged laws of every laboratory with real-world science, using the changes that agents claimed during evaluation as leads.
It corrected an unchanged law in ten laboratories.

\subsection{Benchmark Statistics}
\label{sec:statistics}

\input{fig/stats}

\paragraph{Laboratories and Evidence}
As \autoref{fig:stats-table} shows, an investigation brief lists 10.0 controls and 7.3 observables on average, and a laboratory offers 3.5 laboratory-specific instruments with 4.8 operations in total.
The agent therefore has to choose which settings to vary and which outcomes to read.
The three instances of a laboratory have the same budget on experiments and generated images, and every instance allows 50 rounds.
The 116 laboratories cover 22 topics (\autoref{fig:stats-topics}), the largest being wave optics, mechanics and analytical chemistry.
The alien laws affect 523 observables, and \autoref{fig:stats-reading} shows how each is read from the images.
Most are read off an instrument scale or gauge (41\%) or measured as a length or position in the scene (30\%).
Physics adds traces and spectra, such as oscilloscope traces and diffraction profiles (34\% of its affected observables), and biology adds counts of chromosomes, cells and offspring (33\%).
Many scale readings are color changes read through a pointer comparator.

\paragraph{Alien Laws and Tests}
Of the 348 alien laws, 144 are parameter changes, 151 form changes and 53 latent changes.
Latent changes concentrate in biology and chemistry (45 of 53), whose laboratories take a sample through several preparation steps before measuring it.
Within a laboratory, law A is mostly a parameter change (94 of 116), and law C contributes most latent changes.
Most latent changes (43 of 53) therefore appear only in 3-Law instances.
To check that recalling real-world science cannot pass the tests, we evaluate one hypothesis for every alien law of every instance.
It keeps the real-world form of that law and the alien form of the other laws.
This hypothesis fails 90.1\% of the law's held-out tests and 96.5\% of its dependence tests.
On the held-out tests, it misses by a median of 8.6 tolerances: 7.2 inside the bench range and 10.3 beyond it.

\section{AlienLab Evaluation Protocol}
\label{sec:eval}

We next define how a submission is scored, validate the LLM judge against human annotators, and describe the setting under which models and humans are evaluated.

\subsection{Evaluation Metrics}
\label{sec:evaluation}

Each instance has a set $\mathcal{A}$ of active alien laws.
Each law has dependence tests and held-out tests, which the agent does not see.
Scoring checks whether the submitted hypotheses predict each alien law, whether the agent's own experiments support them, and whether the submission claims changes that the laboratory does not have (\autoref{fig:teaser}c).

\paragraph{Held-Out Prediction}
The evaluator runs the hypotheses and their auxiliary relations on the held-out tests $\mathcal{Q}_r$ of each alien law $\ell_r\in\mathcal{A}$, compares their predictions with reference values and counts an execution failure as a wrong prediction.
With $c_q=1$ when test $q$ passes and $c_q=0$ otherwise,
\begin{equation}
p_r=\frac{1}{|\mathcal{Q}_r|}\sum_{q\in\mathcal{Q}_r}c_q,
\qquad
\mathrm{PredAcc}=\frac{1}{|\mathcal{A}|}\sum_{\ell_r\in\mathcal{A}}p_r.
\label{eq:al-pred-acc}
\end{equation}
PredAcc credits prediction alone, whether or not the agent states the change or supports it with experiments.

\paragraph{Law Coverage}
The dependence tests of a law are conditions inside the bench range at which the other laws cancel.
For law A of \autoref{fig:teaser}, they ask for the post-impact speed $u$ of a light and a heavy cart, which no other law affects.
Momentum conservation misses both by more than 0.15\,m/s, against a tolerance of 0.0055\,m/s.
A law is \emph{covered} when the submission computes a prediction at every point of its dependence and held-out tests and passes all of them.
Coverage is the share of active alien laws that are covered.

\paragraph{Law Grounding}
Coverage does not show that the agent found the law: a fitted relation, possibly combining several laws, can pass the tests while assigning the effect to the wrong cause.
An LLM judge, Qwen4-35B-A3B~\cite{qwen2026qwen4}, therefore matches each hypothesis to the alien law whose change it states.
A matched hypothesis is \emph{supported} when two conditions hold.
First, the submission cites experiments whose images the agent viewed and that vary the inputs of the change, or measure the changed quantity if the change is a constant.
Second, one cited experiment separates the law from the closest alternative explanation named in quality control (\autoref{sec:al-task-validation}).
A law is \emph{grounded} when it is covered and a supported hypothesis matched to it computes its prediction at one or more test points.
With $g_r=1$ when law $\ell_r$ is grounded and $g_r=0$ otherwise,
\begin{equation}
\mathrm{Grounded}=\frac{1}{|\mathcal{A}|}\sum_{\ell_r\in\mathcal{A}}g_r.
\label{eq:al-grounded}
\end{equation}

\paragraph{False Claims}
A hypothesis that matches no alien law can still state that some other law has changed.
Using the laboratory's actual laws, the judge counts such a statement as a false claim when the change does not hold or the cited experiments do not support it.
A correct statement of an unchanged law is neither credited nor penalized, and a wrong form of an alien law lowers only the grounding of that law.
For law A, blaming the low exit readings on an exit photogate reading 20\% low is a false claim, since timing the ruler's slide just after impact shows that the cart and ruler move at the speed the photogate reads.
False Claim is the share of attempts with at least one false claim.

\paragraph{Complete Discovery (Main Metric)}
An attempt is \emph{complete} when every active alien law is grounded and the submission makes no false claim.
With $N_{\mathrm{FC}}$ the number of false claims, our main metric is
\begin{equation}
\mathrm{Complete}=\mathbf{1}\Big[\sum_{\ell_r\in\mathcal{A}}g_r=|\mathcal{A}| \ \wedge\ N_{\mathrm{FC}}=0\Big].
\label{eq:al-complete}
\end{equation}
An attempt without a valid submission scores zero and has no false claim.
All scores are averaged over instances.

\subsection{Validating the LLM Judge}
\label{sec:judge-validation}
Grounding and false claims, and hence Complete, rest on the decisions of the LLM judge.
The judge decides only matching, support and false claims, while code decides coverage and held-out prediction.
To validate it, we have human annotators independently rescore 100 attempts sampled across models and levels after the judge instructions were fixed.
The judge agrees with human annotators on Complete for 94.7\% of the attempts (Cohen's $\kappa=0.87$), on 93.3\% of the grounding decisions for covered laws ($\kappa=0.79$) and on 89.9\% of the decisions whether an attempt makes a false claim ($\kappa=0.78$).
Both identify false claims in 35 attempts.
Per-model Complete under the two evaluations has a Spearman correlation of 0.94.
On attempts by Qwen-family models, the judge agrees with human annotators on Complete for 92.6\% of the attempts, against 95.5\% for other models, with identical Complete rates for Qwen-family models under both evaluations (details in \autoref{app:judge-audit}).

\subsection{Experimental Setup}
\label{sec:setup}

We evaluate 20 models in one minimal agent harness and compare them with graduate students.

\paragraph{Agent Harness}
All models run in the same minimal multimodal coding-agent harness, modeled on mini-SWE-agent~\cite{minisweagent2025}.
The harness keeps the interaction history and asks the model for its next action: a call to \texttt{execute} or \texttt{view\_image} (\autoref{sec:al-task}).
The programs run in a sandbox whose only access to the laboratory is the \texttt{lab} object.
The harness adds nothing beyond this loop: every experimental decision and hypothesis comes from the evaluated model.
Budgets cap the experiments, generated images and rounds of an attempt (\autoref{sec:statistics}).
The harness reports the remaining budget after every round.
Once the experiment or image budget is spent, further calls of that kind are refused.
The attempt ends when the agent calls \texttt{lab.commit\_laws}, when the model refuses to continue for safety reasons, or when the agent runs out of rounds.

\paragraph{Evaluated Models}
We evaluate 20 models from eight families, 11 proprietary and 9 open-weight, each with one attempt per instance (\autoref{tab:main}): GPT~\cite{openai2026gpt63,openai2026gpt62,openai2026gpt61terra,openai2026gpt6luna}, Claude~\cite{anthropic2026fable52,anthropic2026opus55,anthropic2026sonnet55}, Gemini~\cite{google2026gemini4}, Qwen~\cite{qwen2026qwen4max,qwen2026qwen4,qwen2026qwen38,qwen2026qwen35}, Kimi~\cite{moonshot2026kimik31pro}, DeepSeek~\cite{deepseek2026v41flash}, GLM~\cite{zai2026glm53flash} and Gemma~\cite{gemmateam2026gemma4}.
The GPT, Claude and Gemini models run at extra-high (xhigh) reasoning effort and the other API models at high effort.
The remaining open-weight models are served with vLLM~\cite{kwon2023efficient} in thinking mode, at their highest effort where they offer one.

\begin{table*}[t]
\caption{Main results on AlienLab, in percent. \textbf{Complete} is the main metric. \textbf{False Claim} ($\downarrow$) is the only metric where lower is better. \textbf{Release} is the month of public release. Rows are grouped into proprietary and open-weight models and sorted by Complete. Bold and underlined mark the best and second best model in each column. \textbf{Human Performance} averages the two graduate students per subject on the 80 instances of \autoref{sec:setup}.}
\label{tab:main}
\centering
\small
\renewcommand{\arraystretch}{1.1}
\setlength{\tabcolsep}{3pt}
\resizebox{\linewidth}{!}{\begin{tabular}{@{}llcccccccccccc@{}}
\toprule
 & & \multicolumn{4}{c}{\textbf{Complete by Subject (\%)}} & \multicolumn{3}{c}{\textbf{Complete by Level (\%)}} & \multicolumn{5}{c}{\textbf{Overall (\%)}} \\
\cmidrule(lr){3-6}\cmidrule(lr){7-9}\cmidrule(l){10-14}
\multicolumn{1}{@{}l}{\textbf{Model}} & \textbf{Release} & \textbf{\textcolor[HTML]{6AA5CC}{\faAtom}\,Phys.} & \textbf{\textcolor[HTML]{DE9B73}{\faFlask}\,Chem.} & \textbf{\textcolor[HTML]{3F9A7C}{\faDna}\,Bio.} & \textbf{\textcolor[HTML]{B394D0}{\faGlobeAmericas}\,Earth} & \textbf{1-Law} & \textbf{2-Law} & \textbf{3-Law} & \textbf{PredAcc} & \textbf{Coverage} & \textbf{Grounded} & \textbf{False Claim\,$\downarrow$} & \textbf{Complete} \\
\midrule
Human Performance & -- & 95.0 & 87.5 & 90.0 & 92.5 & 98.1 & 90.7 & 84.6 & 98.8 & 97.9 & 96.1 & 0.6 & 91.3 \\
\midrule
\rowcolor[HTML]{EEF3F8}\multicolumn{14}{@{}l}{\textsc{Proprietary Models}} \\
\logo{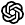}\,GPT-6.3-Astra & 2026-12 & \textbf{84.2} & \underline{75.9} & \textbf{78.2} & \textbf{81.7} & \textbf{93.1} & \textbf{77.6} & \textbf{69.8} & \underline{97.5} & \textbf{95.5} & \textbf{90.1} & \textbf{1.1} & \textbf{80.2} \\
\logo{openai}\,GPT-6.2-Astra & 2026-11 & \underline{78.1} & 72.4 & \underline{75.9} & \underline{80.0} & \underline{92.2} & 74.1 & \underline{62.9} & \textbf{97.6} & \textbf{95.5} & \underline{88.1} & 2.0 & \underline{76.4} \\
\logo{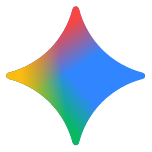}\,Gemini 4 Neon & 2026-11 & 77.2 & \textbf{80.5} & 72.4 & 61.7 & 86.2 & \underline{75.9} & 59.5 & 92.4 & 89.0 & 84.9 & 2.3 & 74.1 \\
\logo{openai}\,GPT-6.2-Sol & 2026-11 & 75.4 & 72.4 & 69.0 & 68.3 & 86.2 & 72.4 & 56.9 & 96.3 & 92.1 & 83.6 & \underline{1.7} & 71.8 \\
\logo{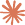}\,Fable 5.2 & 2026-11 & 72.8 & 66.7 & 66.7 & 73.3 & 87.1 & 68.1 & 54.3 & \underline{97.5} & \underline{93.5} & 83.9 & 3.2 & 69.8 \\
\logo{claude}\,Opus 5.5 & 2026-09 & 60.5 & 51.7 & 55.2 & 60.0 & 79.3 & 53.4 & 37.9 & 93.8 & 89.2 & 75.3 & 5.5 & 56.9 \\
\logo{openai}\,GPT-6.1-Terra & 2026-10 & 62.3 & 54.0 & 49.4 & 46.7 & 73.3 & 55.2 & 34.5 & 88.7 & 81.0 & 69.5 & \textbf{1.1} & 54.3 \\
\logo{gemini}\,Gemini 4 Hydrogen & 2026-11 & 51.8 & 57.5 & 42.5 & 45.0 & 62.9 & 49.1 & 36.2 & 88.3 & 75.5 & 68.4 & 17.2 & 49.7 \\
\logo{claude}\,Sonnet 5.5 & 2026-09 & 36.8 & 44.8 & 35.6 & 25.0 & 54.3 & 35.3 & 19.8 & 88.2 & 76.6 & 58.7 & 14.4 & 36.5 \\
\logo{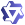}\,Qwen4-Max & 2026-11 & 28.1 & 19.5 & 17.2 & 21.7 & 44.0 & 16.4 & 6.0 & 73.2 & 55.5 & 42.1 & 24.1 & 22.1 \\
\logo{openai}\,GPT-6-Luna & 2026-09 & 9.6 & 6.9 & 9.2 & 5.0 & 19.0 & 3.4 & 1.7 & 41.1 & 23.1 & 15.1 & 14.1 & 8.0 \\
\rowcolor[HTML]{EEF3F8}\multicolumn{14}{@{}l}{\textsc{Open-Weight Models}} \\
\logo{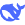}\,DeepSeek-V4.1-Flash-1214 & 2026-12 & 21.1 & 11.5 & 11.5 & 11.7 & 26.7 & 13.8 & 3.4 & 71.0 & 47.6 & 33.7 & 37.9 & 14.7 \\
\logo{qwen}\,Qwen4-35B-A3B & 2026-12 & 12.3 & 18.4 & 3.4 & 6.7 & 26.7 & 5.2 & 0.0 & 62.4 & 40.8 & 24.8 & 41.1 & 10.6 \\
\logo{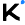}\,Kimi K3.1 Pro & 2026-10 & 6.1 & 11.5 & 2.3 & 8.3 & 15.5 & 2.6 & 2.6 & 52.2 & 28.1 & 21.3 & 38.8 & 6.9 \\
\logo{deepseek}\,DeepSeek-V4.1-Flash-1017 & 2026-10 & 7.9 & 4.6 & 5.7 & 5.0 & 11.2 & 4.3 & 2.6 & 55.8 & 29.8 & 16.7 & 51.4 & 6.0 \\
\logo{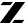}\,GLM-5.3-Flash & 2026-08 & 7.0 & 2.3 & 5.7 & 1.7 & 10.3 & 3.4 & 0.0 & 42.4 & 21.7 & 15.3 & 64.4 & 4.6 \\
\logo{qwen}\,Qwen3.8-27B & 2026-08 & 5.3 & 4.6 & 4.6 & 1.7 & 11.2 & 0.9 & 0.9 & 43.0 & 20.9 & 15.0 & 61.8 & 4.3 \\
\logo{qwen}\,Qwen3.5-35B-A3B & 2026-02 & 0.0 & 0.0 & 0.0 & 0.0 & 0.0 & 0.0 & 0.0 & 3.8 & 1.3 & 0.4 & 46.6 & 0.0 \\
\logo{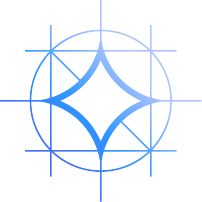}\,Gemma 4 31B & 2026-04 & 0.0 & 0.0 & 0.0 & 0.0 & 0.0 & 0.0 & 0.0 & 6.5 & 1.1 & 0.4 & 46.8 & 0.0 \\
\logo{qwen}\,Qwen3.5-9B & 2026-03 & 0.0 & 0.0 & 0.0 & 0.0 & 0.0 & 0.0 & 0.0 & 0.3 & 0.0 & 0.0 & 12.6 & 0.0 \\
\bottomrule
\end{tabular}
}
\end{table*}

\paragraph{Human Performance}
To estimate human performance, we sample 80 instances, 20 per subject: 27 1-Law, 27 2-Law and 26 3-Law instances.
We recruit eight graduate students, two in each subject, whose field of study matches the subject of their instances and who did not take part in construction.
Each participant independently attempts all 20 instances of their subject through a notebook.
Participants receive the same brief, \texttt{lab} interface, budgets and submission format as the models and are scored with the same metrics.
Participants may consult books and the web but no construction material, and have 30 minutes per instance.

\section{Experiment Results and Analysis}
\label{sec:results}

We first compare the 20 models with graduate students, then analyze where and why models lose alien laws, and finally test these findings with control experiments and test-time scaling.

\subsection{Main Results}

\autoref{tab:main} presents the results of the 20 models and of the graduate students.
\textbf{Even the best model leaves one in five instances incomplete.} GPT-6.3-Astra completes 80.2\% of instances, followed by GPT-6.2-Astra at 76.4\%, and every other model completes less than 75\%.
\textbf{The best open-weight models lag far behind the best proprietary ones.} The best open-weight model, DeepSeek-V4.1-Flash-1214, completes 14.7\%, 65.5 points below GPT-6.3-Astra. Eight of the nine open-weight models also claim a change that the laboratory does not have in 38--64\% of their attempts.
\textbf{PredAcc overstates discovery.} For every model with Complete above 20\%, PredAcc exceeds Complete by 17.3 to 51.7 points, although both rank the 20 models similarly (Kendall's $\tau=0.87$). Part of this gap comes from the partial credit of PredAcc and from the false claims that Complete penalizes. Another part comes from laws without a supported match that still pass held-out tests: for Fable 5.2, such laws pass 89.9\% of their held-out tests.
\textbf{Discovery becomes harder as laws are added.} From 1-Law to 3-Law instances, every model with Complete above 20\% loses 23.3 to 41.4 points: GPT-6.3-Astra falls from 93.1\% to 69.8\%, and Opus 5.5 from 79.3\% to 37.9\%.
\textbf{Latent changes are the hardest kind for most models.} Opus 5.5, for example, grounds 73.5\% of parameter changes and 74.7\% of form changes but 64.6\% of latent changes. Among models with Complete above 20\%, only GPT-6.3-Astra and GPT-6.2-Astra ground latent changes at least as often as the other kinds. Some weaker models miss form changes most: GPT-6-Luna grounds 20.1\% of parameter changes but 5.1\% of form changes.

\subsection{Error Analysis}
\label{sec:error-analysis}

To understand why models fail to ground alien laws, we analyze their failures at two levels.
\autoref{fig:outcomes} follows every alien law through the evaluation of \autoref{sec:evaluation} and shows the step at which it is lost.
DeepSeek-V4.1-Flash-1214 and Qwen4-35B-A3B lose 41\% and 45\% of their alien laws to a failed test, whereas GPT-6.3-Astra loses most of its few failed laws after coverage (5.4\% covered but not grounded).
To find their causes, Opus 5.5 labels the primary error of each failed law: the earliest error that the agent never corrects.
It labels all failed laws of GPT-6.3-Astra and GPT-6.2-Sol and those in a random sample of attempts by the other four models, with model names redacted.
Two independent labelings agree with Cohen's $\kappa=0.88$ (\autoref{sec:errors}), and \autoref{fig:error-types} reports the result.

\begin{figure*}[t]
\centering
\begin{subfigure}[b]{0.33\textwidth}
\centering
\definecolor{ocMiss}{HTML}{E9ECEF}
\definecolor{ocDep}{HTML}{BBD6EE}
\definecolor{ocIdent}{HTML}{6FA8DC}
\definecolor{ocJoint}{HTML}{1864AB}
\begin{tikzpicture}[x=0.036cm, y=1cm, font=\rmfamily\fontsize{6}{7.2}\selectfont, text=black]
\def\bh{0.27}   %
\def\rowgap{0.36}
\foreach \c/\t/\xx/\yy in {ocJoint/Grounded/0/0.22, ocIdent/{Covered, not grounded}/42/0.22,
                            ocDep/Fails a test/0/0.01, ocMiss/No prediction/42/0.01} {
  \fill[\c] (\xx,\yy-0.07) rectangle ++(4,0.14);
  \node[anchor=west, inner sep=0pt] at (\xx+5.4,\yy) {\t};
}
\newcounter{ocrow}\setcounter{ocrow}{0}
\newcommand{\ocbar}[7][0]{%
  \stepcounter{ocrow}%
  \pgfmathsetmacro{\yc}{-\value{ocrow}*\rowgap-#1}%
  \node[anchor=east, inner sep=0pt] at (-2,\yc) {#2\,#3};
  \ifx\relax#7\relax
    \draw[plFrame, dashed, line width=0.4pt] (0,\yc-\bh/2) rectangle (100,\yc+\bh/2);
    \node[text=black, font=\rmfamily\fontsize{5.5}{6.6}\selectfont\itshape] at (50,\yc) {pending};
  \else
    \pgfmathsetmacro{\aa}{#7}\pgfmathsetmacro{\bb}{#7+#6}\pgfmathsetmacro{\cc}{#7+#6+#5}%
    \fill[ocJoint] (0,\yc-\bh/2) rectangle (\aa,\yc+\bh/2);
    \fill[ocIdent] (\aa,\yc-\bh/2) rectangle (\bb,\yc+\bh/2);
    \fill[ocDep] (\bb,\yc-\bh/2) rectangle (\cc,\yc+\bh/2);
    \fill[ocMiss] (\cc,\yc-\bh/2) rectangle (100,\yc+\bh/2);
    \foreach \s in {\aa,\bb,\cc} \draw[white, line width=0.6pt] (\s,\yc-\bh/2) -- (\s,\yc+\bh/2);
    \pgfmathparse{#7>=12 ? 1 : 0}%
    \ifnum\pgfmathresult=1
      \node[anchor=east, inner sep=1.2pt, text=white, font=\rmfamily\fontsize{5.5}{6.6}\selectfont\bfseries] at (\aa,\yc) {#7};
    \else
      \node[anchor=west, inner sep=1.2pt, text=plInk, font=\rmfamily\fontsize{5.5}{6.6}\selectfont\bfseries] at (\aa,\yc) {#7};
    \fi
  \fi
}
\ocbar{\logo{openai}}{GPT-6.3-Astra}{2.7}{1.8}{5.4}{90.1}
\ocbar{\logo{openai}}{GPT-6.2-Sol}{3.3}{4.6}{8.5}{83.6}
\ocbar{\logo{claude}}{Opus 5.5}{4.8}{6.0}{13.9}{75.3}
\ocbar[0.12]{\logo{deepseek}}{DeepSeek-1214}{11.4}{41.0}{13.9}{33.7}
\ocbar{\logo{qwen}}{Qwen4-35B-A3B}{13.9}{45.3}{16.0}{24.8}
\ocbar{\logo{qwen}}{Qwen3.5-9B}{93.6}{6.4}{0.0}{0.0}
\pgfmathsetmacro{\yax}{-\value{ocrow}*\rowgap-0.12-0.26}
\draw[plFrame, line width=0.4pt] (0,\yax) -- (100,\yax);
\foreach \t/\l in {0/0,25/25,50/50,75/75,100/100\%} {
  \draw[plFrame, line width=0.4pt] (\t,\yax) -- (\t,\yax-0.05);
  \node[anchor=north, inner sep=1.5pt, text=black] at (\t,\yax-0.05) {\l};
}
\end{tikzpicture}
\vspace{-8pt}
\caption{Where alien laws are lost}
\label{fig:outcomes}
\end{subfigure}\hfill
\begin{subfigure}[b]{0.64\textwidth}
\centering
\setlength{\tabcolsep}{2.5pt}
\resizebox{\linewidth}{!}{%
\renewcommand{\arraystretch}{1.12}%
\begin{tabular}{@{}lcccccc@{}}
\toprule
\textbf{Error Type} & \textbf{\hdc{\logo{openai}}{6.3-Astra}} & \textbf{\hdc{\logo{openai}}{6.2-Sol}} & \textbf{\hdc{\logo{claude}}{Opus 5.5}} & \textbf{\hdc{\logo{deepseek}}{DS-1214}} & \textbf{\hdc{\logo{qwen}}{4-35B}} & \textbf{\hdc{\logo{qwen}}{3.5-9B}} \\
\midrule
\textit{Interface and budget}: has calls rejected, misses outputs or exhausts a budget. & 1 & 0 & 1 & 2 & 3 & 88 \\
\textit{Uninformative experiments}: never isolates or reaches the law. & 2 & 5 & 8 & 18 & 21 & 2 \\
\textit{Measurement error}: misreads a scale, color, count or time. & 0 & 1 & 0 & 28 & 21 & 9 \\
\textit{Real-world bias}: keeps the real-world form against the data. & 0 & 0 & 0 & 1 & 7 & 1 \\
\textit{Misattribution}: assigns a real change to the wrong law. & 0 & 1 & 1 & 1 & 4 & 0 \\
\textit{Formalization}: submits wrong units, constants or variables. & 2 & 3 & 3 & 6 & 7 & 0 \\
\textit{Evidence}: right law, but cites no separating experiment. & 4 & 5 & 8 & 13 & 10 & 0 \\
\textit{Other}: refusals and errors not covered above. & 0 & 0 & 3 & 0 & 3 & 0 \\
\midrule
\textbf{Total} & 10 & 16 & 24 & 68 & 77 & 100 \\
\bottomrule
\end{tabular}}

\vspace{2pt}
\caption{Why alien laws are lost}
\label{fig:error-types}
\end{subfigure}
\caption{(a) Each bar splits a model's alien laws by how far they get in the evaluation of \autoref{sec:evaluation}: no prediction at some test point (including missing submissions), a prediction at every point but a failed test, covered but not grounded, or grounded. The number on each bar is the grounded share (\%). (b) Primary errors per 100 alien laws of six models, annotated with model names redacted (\autoref{sec:error-annotation}). Laws lost only to a judge error are excluded.}
\label{fig:loss}
\end{figure*}

\textbf{The strongest models lose their few failed laws mainly to missing evidence and uninformative experiments, not to reading images.} An evidence error is a law that the submission states correctly and that passes its tests, but whose separating experiment the submission does not cite, although the agent ran it. Of every 100 alien laws, evidence errors cost GPT-6.3-Astra, GPT-6.2-Sol and Opus 5.5 4, 5 and 8, and uninformative experiments cost them 2, 5 and 8. Formalization errors cost each of them 2 or 3 laws, and misreading an image at most one.
\textbf{Measurement becomes a main source of loss for open-weight models.} A measurement error is a reading that differs from the image by more than the instrument's resolution. Such errors cost DeepSeek-V4.1-Flash-1214 28 of every 100 alien laws and Qwen4-35B-A3B 21, at least as many as their other main source of loss, uninformative experiments (18 and 21). Evidence errors cost them 13 and 10. Qwen3.5-9B, the smallest model, loses 88 of every 100 alien laws to interface and budget errors, such as rejected calls, unviewed outputs and exhausted budgets.
Sections~\ref{sec:controls} and~\ref{sec:scaling} test these findings with control experiments and test-time scaling.

\subsection{Control Experiments}
\label{sec:controls}
\begin{figure*}[t]
\centering
\begin{subfigure}[b]{0.50\textwidth}
\centering
\scriptsize
\setlength{\tabcolsep}{2pt}
\resizebox{\linewidth}{!}{\begin{tabular}{@{}lcccc@{}}
\toprule
\textbf{Model} & \textbf{\hdc{No}{Change (\%)}} & \textbf{\hdc{Unchanged}{Laws Only (\%)}} & \textbf{\hdc{False}{Claim (\%)}} & \textbf{\hdc{False Claims}{per Attempt}} \\
\midrule
\logo{openai}\,GPT-6.2-Sol & 87.6 & 9.2 & 3.2 & 0.03 \\
\logo{claude}\,Opus 5.5 & 73.6 & 15.8 & 7.8 & 0.12 \\
\logo{claude}\,Sonnet 5.5 & 70.4 & 15.2 & 13.8 & 0.21 \\
\logo{qwen}\,Qwen4-35B-A3B & 5.2 & 42.5 & 51.4 & 1.02 \\
\bottomrule
\end{tabular}}
\vspace{-2pt}
\caption{Factual controls}
\label{tab:factual}
\end{subfigure}\hfill
\begin{subfigure}[b]{0.48\textwidth}
\centering
\scriptsize
\setlength{\tabcolsep}{3pt}
\resizebox{\linewidth}{!}{\begin{tabular}{@{}llccc@{}}
\toprule
\textbf{Model} & \textbf{Harness} & \textbf{Grounded} & \textbf{False Claim} & \textbf{Complete} \\
\midrule
\logo{openai}\,GPT-6.2-Sol & Codex CLI & 83.6 $\rightarrow$ 84.8 & 1.7 $\rightarrow$ 0.9 & 71.8 $\rightarrow$ 72.4 \\
\logo{claude}\,Opus 5.5 & Claude Code & 75.3 $\rightarrow$ 80.7 & 5.5 $\rightarrow$ 4.9 & 56.9 $\rightarrow$ 64.4 \\
\logo{qwen}\,Qwen4-35B-A3B & Qwen Code & 24.8 $\rightarrow$ 23.8 & 41.1 $\rightarrow$ 50.3 & 10.6 $\rightarrow$ 12.6 \\
\bottomrule
\end{tabular}}
\vspace{-2pt}
\caption{Native agent harnesses}
\label{tab:harness}
\end{subfigure}
\vspace{-6pt}
\caption{(a) Four models on the factual controls of all 348 instances, where every real-world law is restored. \textbf{No Change} is the share of attempts that report no change, \textbf{Unchanged Laws Only} the share that submit only correct statements of unchanged laws, \textbf{False Claim} the share with a false claim, and \textbf{False Claims per Attempt} the number of false claims per attempt. The remaining attempts (at most 2.9\%) have no valid submission. (b) Three models on all 348 instances in our minimal harness and in their developer's coding agent (minimal $\rightarrow$ native).}
\label{fig:controls}
\end{figure*}

Two control experiments check these findings.
Factual controls test whether models report changes that do not exist, and native agent harnesses test whether our minimal harness limits the models.

\paragraph{False Claims on Factual Controls}
We run four models on the factual control of every instance.
The brief does not say whether any law has changed, and an agent may commit an empty set of hypotheses.
GPT-6.2-Sol reports no change in 87.6\% of its attempts and claims a change in 3.2\%.
Opus 5.5 claims a change in 7.8\% of its attempts and Sonnet 5.5 in 13.8\%.
Qwen4-35B-A3B, in contrast, reports no change in only 5.2\% of its attempts and claims a change in 51.4\%, more often than its false-claim rate of 41.1\% on alien instances (\autoref{tab:factual}).

\paragraph{Effect of the Agent Harness}
\label{sec:harness}
To test whether our minimal harness limits the models, we run three models on all 348 instances in their developer's coding agent, with the same laboratory interface, briefs and budgets: GPT-6.2-Sol in Codex CLI~\cite{openai2026codex}, Opus 5.5 in Claude Code~\cite{anthropic2026claudecode} and Qwen4-35B-A3B in Qwen Code~\cite{qwen2026qwencode}.
The three models keep their order in both harnesses (\autoref{tab:harness}).
Claude Code helps Opus 5.5 most, raising its Complete by 7.5 points, mostly through more grounded laws.

\subsection{Test-Time Scaling}
\label{sec:scaling}

\begin{figure*}[t]
\centering
\input{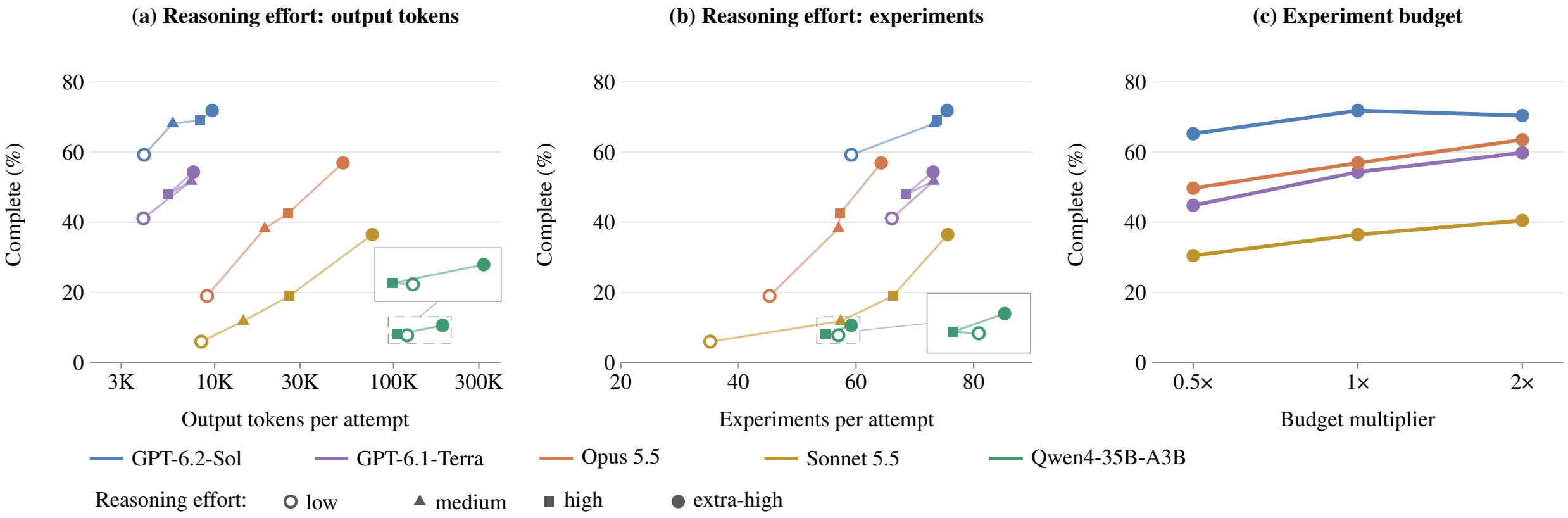}
\vspace{-10pt}
\caption{Test-time scaling on all 348 instances. (a, b) Complete of five models against the mean output tokens (a) and the mean experiments (b) per attempt, at low, medium, high and extra-high reasoning effort. Extra-high is the setting of \autoref{tab:main}; Qwen4-35B-A3B runs at low, high and extra-high effort only. (c) Complete of four models with every budget multiplied by 0.5, 1 or 2, at extra-high effort.}
\label{fig:effort}
\end{figure*}

To test how discovery scales with inference compute, we vary the reasoning effort of GPT-6.2-Sol, GPT-6.1-Terra, Opus 5.5, Sonnet 5.5 and Qwen4-35B-A3B from low to extra-high, the setting of \autoref{tab:main} (\autoref{fig:effort}).
For the first four, we also multiply every budget by 0.5 and 2.
\textbf{Reasoning effort helps every model we test, and Claude models most.} From low to extra-high effort, Complete rises from 59.2\% to 71.8\% for GPT-6.2-Sol, from 41.1\% to 54.3\% for GPT-6.1-Terra, from 19.0\% to 56.9\% for Opus 5.5, from 6.0\% to 36.5\% for Sonnet 5.5 and from 7.8\% to 10.6\% for Qwen4-35B-A3B.
\textbf{A larger budget helps every model except GPT-6.2-Sol.} Doubling the budget raises GPT-6.1-Terra, Opus 5.5 and Sonnet 5.5 by 5.5, 6.6 and 4.0 points, while GPT-6.2-Sol changes by $-1.4$ points; halving it costs every model 6.0 to 9.5 points.
\textbf{A smaller budget raises false claims.} From twice the budget to half the budget, the false-claim rate rises from 3.2\% to 8.3\% for Opus 5.5 and from 8.6\% to 14.7\% for Sonnet 5.5.

\section{Conclusion}
\label{sec:conclusion}

We present AlienLab, a benchmark of 116 ray-traced 3D laboratories in which AI agents discover alien laws by operating instruments and reading outcomes from images.
Even the best of 20 models, GPT-6.3-Astra, leaves one in five instances incomplete, and the best open-weight model completes 14.7\%.
Held-out prediction alone overstates discovery.
Discovery also becomes harder as more laws change, especially when a change shows only in a later measurement.
The strongest models lose their few failed laws to missing evidence and uninformative experiments, whereas open-weight models misread their images and claim changes that the laboratory does not have.
Because human annotators build each laboratory by directing a coding agent, AlienLab can be extended to new experiments.
We hope it helps develop AI scientists that notice when known laws fail and recover the laws that replace them.

\bibliographystyle{unsrtnat}
\bibliography{main}

\newpage
\appendix
\makeatletter
\ExplSyntaxOn
\AddToHook{__hyp/target/setname}
  {
    \tl_set_eq:NN \l_tmpa_tl \@currentHref
    \regex_replace_once:nnN { \A subsection\. } { subappendix. } \l_tmpa_tl
    \regex_replace_once:nnN { \A section\. } { appendix. } \l_tmpa_tl
    \tl_gset_eq:NN \@currentHref \l_tmpa_tl
  }
\ExplSyntaxOff
\makeatother

\section{Worked Example:\texorpdfstring{\protect\\}{ }The Work--Energy Laboratory}
\label{app:al-work-energy}

This section follows the work--energy laboratory of \autoref{fig:teaser} from its brief to a scored submission.

\subsection{Brief and Laws}
\label{app:al-we-brief}

The experiment comes from the work--energy unit of introductory mechanics courses.
A cart on a track strikes a ruler held in a clamp, the two move off together, and the ruler slides until the clamp's friction stops it.
The three instances of the laboratory share the following brief:
\begin{quote}
\small
\textbf{Experiment: Cart impacts and ruler stopping displacement.}
Investigate how the cart's mass and approach speed and the ruler's initial protrusion affect the ruler's speed just after impact and how far it slides before stopping.\\[2pt]
\emph{Controls:} $m$ (kg), 0.10--0.26, cart mass; $v$ (m/s), 0.20--1.10, cart approach speed; $h$ (m), 0.02--0.10, initial ruler protrusion.\\
\emph{Observables:} $v_{\mathrm{in}}$ (m/s), cart speed measured just before contact; $u$ (m/s), combined cart and ruler speed just after contact; $d$ (m), ruler stopping displacement; $F$ (N), sliding resistance of the clamped ruler; $N$ (N), normal load on the clamp shoe.
\end{quote}
The brief does not name the instruments.
The agent finds them by photographing the room and inspecting what it sees.
An entrance and an exit photogate have latched pointers that read $v_{\mathrm{in}}$ and $u$, and a travel scale in millimeters reads $d$.
A panel holds a spring scale and a clamp-load gauge, which \texttt{lab.bench.drag} uses to read $F$ and $N$.

\label{app:al-we-laws}
Two stages connect the controls to the observables.
In the collision, the cart and the ruler of mass $M$ leave together, and in the real world momentum is conserved:
\begin{equation}
(m+M)\,u = m\,v_{\mathrm{in}} .
\label{eq:al-we-collision}
\end{equation}
In the sliding stage, the kinetic energy of the cart and ruler is spent against the clamp's friction $F$, which in the real world does not depend on how much of the ruler is clamped at a fixed normal load:
\begin{equation}
\tfrac12 (m+M)\,u^2 = F\,d .
\label{eq:al-we-sliding}
\end{equation}
The laboratory replaces three laws, which enter the instances in the order A, B, C (\autoref{tab:al-we-laws}).
Each law has its own observable signature: a comparison that isolates it while the other laws are held fixed.

\begin{table*}[!htb]
\caption{Alien laws of the work--energy laboratory. The 1-Law instance activates law A, the 2-Law instance adds B, and the 3-Law instance adds C. \textbf{Signature} is the comparison that reveals the law with the other laws held fixed, and \textbf{Closest Alternative} is the explanation that the laboratory separates from the law (\autoref{sec:al-task-validation}).}
\label{tab:al-we-laws}
\centering
\footnotesize
\setlength{\tabcolsep}{3pt}
\begin{tabular}{@{}cllllp{4.1cm}@{}}
\toprule
\textbf{Law} & \textbf{Kind} & \textbf{Real World} & \textbf{AlienLab} & \textbf{Signature} & \textbf{Closest Alternative} \\
\midrule
A & Parameter & $(m+M)u = m v_{\mathrm{in}}$ & $(m+M)u = 0.8\,m v_{\mathrm{in}}$ & $u$ against $m v_{\mathrm{in}}/(m+M)$ & an exit photogate that reads 20\% low \\
B & Form & $\tfrac12(m+M)u^2 = Fd$ & $\tfrac12(m+M)u_0^2(u/u_0)^{2.5} = Fd$ & $d$ against $u$ at fixed $h$ & a resistance that falls with speed \\
C & Form & $F$ independent of $h$ & $F \propto L - h$ & $F$ against $h$ at fixed $N$ & a clamp load that grows with the clamped length \\
\bottomrule
\end{tabular}
\end{table*}

In the 3-Law instance the three laws combine into
\begin{equation}
u = \frac{0.8\,m\,v_{\mathrm{in}}}{m+M}, \qquad d = \frac{(m+M)\,u_0^{2}\,(u/u_0)^{2.5}}{2\,F(h)}, \qquad F(h) = F_0\,\frac{L-h}{L-h_0},
\label{eq:al-we-hard}
\end{equation}
where the ruler has mass $M = 0.040$\,kg, $u_0 = 1$\,m/s, the loaded shoe of the clamp spans $L = 0.30$\,m, $F_0 = 0.380$\,N and $h_0 = 0.05$\,m. Where law C is inactive, $F = F_0$.
The two stages keep the laws apart: law A acts only on $u$, and laws B and C act only on how $d$ follows from $u$ and $h$.
The laboratory also separates each law from its closest alternative.
For law A, timing the ruler's slide just after impact with \texttt{lab.camera.record} gives the true exit speed, which rules out an exit photogate that reads low.
For law B, dragging the coupled cart and ruler at several speeds with the spring scale shows a resistance that does not depend on speed.
For law C, the clamp-load gauge reads the same 1.52\,N at every protrusion, which rules out a larger clamp load as the cause of the growing resistance.

\subsection{Dependence and Held-Out Tests}
\label{app:al-we-tests}

Each alien law has dependence tests inside the bench range, at which the other laws cancel, and held-out tests inside and beyond the bench range (\autoref{tab:al-we-tests}).
The annotators write the dependence tests and three or four held-out tests per law.
Sweeps of conditions with the same tolerance extend these to 30 inside and 30 beyond the bench range.

\begin{table*}[t]
\caption{Tests of the work--energy laboratory. Conditions are $(m, v, h)$ in kg, m/s and m. The held-out tests listed are the ones the annotators write; sweeps over the varied control extend them to 30 tests inside the bench range and 30 beyond it per law. Tolerances follow the scale divisions of the photogates (0.005\,m/s) and the spring scale (0.005\,N). Slide distances on the travel scale, which has 1\,mm divisions, have a 5\% tolerance with a floor of 0.75\,mm.}
\label{tab:al-we-tests}
\centering
\footnotesize
\setlength{\tabcolsep}{3pt}
\begin{tabular}{@{}c>{\raggedright\arraybackslash}p{4.3cm}>{\raggedright\arraybackslash}p{7.4cm}>{\raggedright\arraybackslash}p{1.9cm}@{}}
\toprule
\textbf{Law} & \textbf{Dependence Tests} & \textbf{Held-Out Tests} & \textbf{Tolerance} \\
\midrule
A & $u$ at $(0.13, 1.045, \cdot)$ and $(0.245, 1.09, \cdot)$ & $u$ at $(0.175, 0.94)$, $(0.225, 0.52)$ and $(0.215, 1.24)$, sweeps over $m$ and $v$ & 0.0055\,m/s \\
B & $d(v{=}0.68)/d(v{=}1.09)$ at $m = 0.25$, $h = 0.055$ & $d$ at $(0.23, 0.67, 0.057)$, $(0.17, 0.96, 0.076)$ and $(0.20, 1.26, 0.046)$, sweeps over $v$ & 5\% \\
C & $d(h{=}0.023)/d(h{=}0.097)$ at $m = 0.21$, $v = 0.91$ & $d$ at $h = 0.033$ and $0.085$ ($m = 0.21$, $v = 0.86$); $F$ at $h = 0.041$ and $0.173$, sweeps over $h$ & 5\%; 0.004--0.006\,N \\
\bottomrule
\end{tabular}
\end{table*}

The dependence tests of law A ask for $u$, on which no other law acts.
In the ratio of law B, the friction and the factor $(m+M)$ cancel, and the ratio checks only how $d$ depends on $u$.
In the ratio of law C, the kinetic energy cancels, and the ratio checks only how $F$ depends on $h$.
The held-out tests compare absolute values, so they also check the coefficients that the ratios cancel.
At the held-out condition $m = 0.215$\,kg and $v = 1.24$\,m/s, beyond the bench, momentum conservation predicts $u = 1.05$\,m/s and the alien law 0.84\,m/s (\autoref{fig:teaser}).

\subsection{An Example Submission}
\label{app:al-we-submission}

The 1-Law instance changes only law A.
In the attempt of \autoref{fig:teaser}, Claude Opus 5.5 photographs the room, inspects the bench and drags the ruler with the spring scale.
It launches the cart 18 times at 12 settings of mass, speed and protrusion and times the ruler's slide after one launch.
\autoref{fig:teaser}c plots the ten launches that it compares with momentum conservation in round 16.
In round 27, it commits one hypothesis (shortened):
\begin{lstlisting}[style=aljson]
[{'law': 'Impact coupling does not conserve momentum:'
         ' the combined cart+ruler speed just after'
         ' contact is only 0.80 of the momentum-'
         'conserving value, u = 0.8*m*v/(m+0.04) ...',
  'inputs': {'m': 'kg', 'v': 'm/s'},
  'output': {'quantity': 'u', 'unit': 'm/s'},
  'expression': '0.8*m*v/(m + 0.04)',
  'auxiliary': ['vin = v', 'F = 0.38', 'N = 1.52',
                'd = (m + 0.04)*u**2/(2*F)', ...],
  'evidence': ['img_0003', 'exp_0002',
               'img_0021', 'exp_0024', ...]}]
\end{lstlisting}
The full statement compares the readings with momentum conservation at each setting, notes that explaining the readings by a heavier ruler would require a different ruler mass for each cart, and reports the timed slide.
Its expression and auxiliary relations compute a prediction at every point of the 2 dependence tests and the 60 held-out tests of law A and pass all of them, so law A is covered.
The judge matches the hypothesis to law A and finds it supported.
The cited launches vary the cart's mass and speed, and the ruler positions timed in \texttt{exp\_0024} (\texttt{img\_0021}) give an exit speed of 0.505\,m/s, whereas momentum conservation with a low-reading exit photogate would require 0.632\,m/s.
Law A is therefore grounded.
The auxiliary relations state unchanged laws correctly and are not false claims, so the attempt is complete.

\section{Laboratories}
\label{sec:gallery}

Figures~\ref{fig:gallery-physics} to~\ref{fig:gallery-earth} show four laboratories for each subject, 16 in all.
Each row is one laboratory. The first image shows the bench, and the other two show the same view after the same operations in an alien instance and in its factual control.
Agents are evaluated on the alien instance and see only images like the middle one.
The cabinets of the shared room are open-licensed models~\cite{milkandbanana2022labassets}, and its walls, floor and bench top use three Poly Haven textures~\cite{polyhaven2026}.
Real-world laws predict the right one.

\newcommand{\labrow}[2]{\rotatebox{90}{\parbox{0.225\linewidth}{\centering\scriptsize #2}} &
  \includegraphics[width=0.3\linewidth]{fig/labs/#1_bench.jpg} &
  \includegraphics[width=0.3\linewidth]{fig/labs/#1_alien.jpg} &
  \includegraphics[width=0.3\linewidth]{fig/labs/#1_factual.jpg} \\}
\newcommand{\labhead}{& \footnotesize Laboratory & \footnotesize Alien instance & \footnotesize Factual control \\}

\begin{figure*}[p]
\centering
\setlength{\tabcolsep}{1pt}
\begin{tabular}{@{}cccc@{}}
\labhead
\labrow{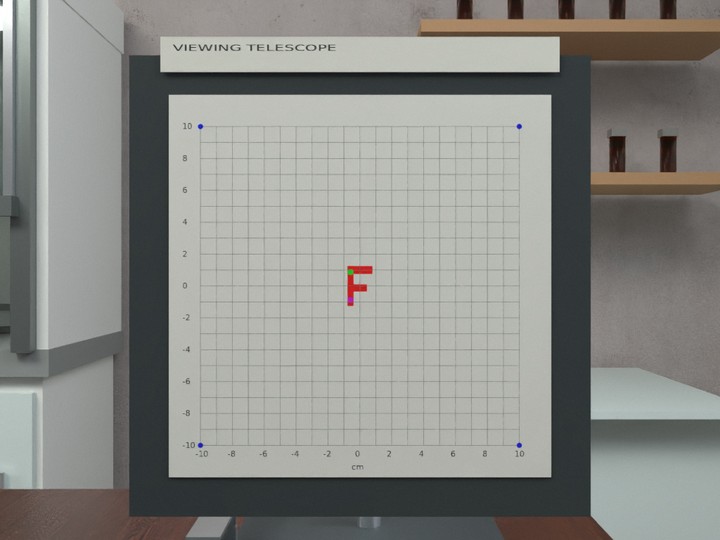}{Convex lens}
\labrow{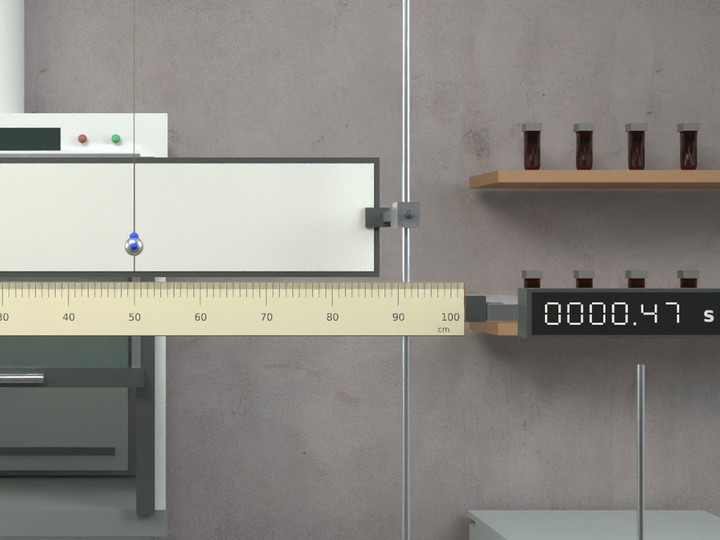}{Simple pendulum}
\labrow{phys-zeeman-etalon}{Zeeman effect in an etalon}
\labrow{phys-gaussian-telescope}{Gaussian beam telescope}
\end{tabular}
\caption{Physics laboratories. \emph{Convex lens}: viewed through the lens with a 1\,cm letter 6\,cm from it, the virtual image is 7.1\,cm tall instead of 2.5\,cm, because the conjugate law puts it 42.5\,cm from the lens on the object side instead of 15\,cm. \emph{Simple pendulum}: at 0.47\,s after a 0.85\,m steel pendulum is released at 30 degrees, the bob is still 14\,cm right of the center line instead of crossing it, because it first reaches the vertical after 30\% of its 1.88\,s period instead of 25\%. \emph{Zeeman effect in an etalon}: with no magnetic field, a 3\,mm gap and mirrors of reflectivity 0.9, the mercury rings are denser, 12 instead of 9 within a 10\,mm radius, because the round-trip path is 2.8 times the gap instead of twice it. \emph{Gaussian beam telescope}: at the focuser entrance the Shack--Hartmann spots spread outward from their green reference marks instead of sitting on them, because the wavefront entering the focuser gains a curvature of 1.3\,m$^{-1}$ instead of keeping the plane wavefront that leaves the telescope.}
\label{fig:gallery-physics}
\end{figure*}

\begin{figure*}[p]
\centering
\setlength{\tabcolsep}{1pt}
\begin{tabular}{@{}cccc@{}}
\labhead
\labrow{chem-solubility-crystals}{Cooling crystallization}
\labrow{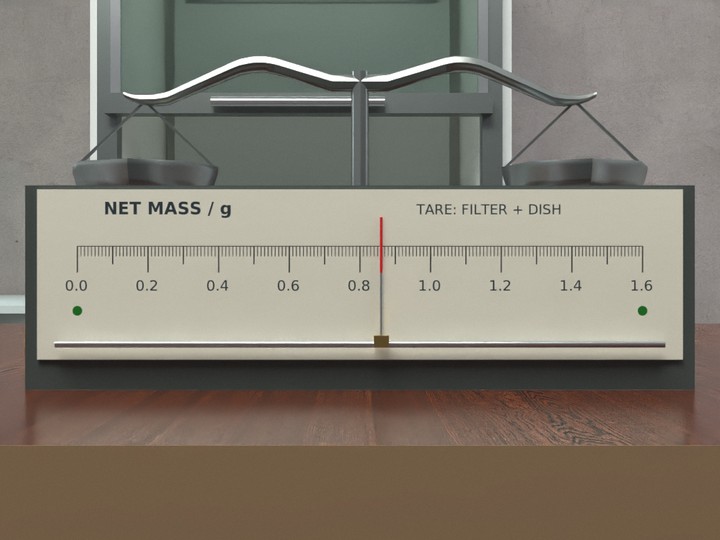}{Chloride gravimetry}
\labrow{chem-iron-edta}{Iron--EDTA synthesis}
\labrow{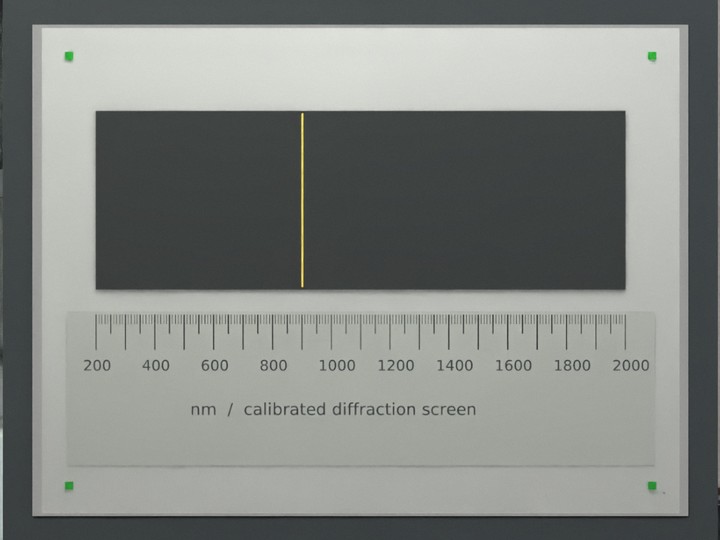}{Polystyrene photonic crystals}
\end{tabular}
\caption{Chemistry laboratories. \emph{Cooling crystallization}: six grams of sodium chloride stirred into 10\,mL of water at 60\,$^\circ$C leave 0.67\,g undissolved instead of 2.30\,g, because the solubility rises steeply with temperature instead of staying almost constant. \emph{Chloride gravimetry}: a 6\,mmol chloride standard precipitated with 20\,mmol silver nitrate gives 0.59\,g of dry precipitate instead of 0.86\,g, because each silver binds 1.7 chlorides instead of one. \emph{Iron--EDTA synthesis}: an 80\,mg portion of the isolated product gives a lighter iron strip and reads 76\% of the 0.200\,mmol iron scale instead of 95\%, because the solid holds nine waters per formula unit instead of three. \emph{Polystyrene photonic crystals}: at 60 degrees from the normal the film reflects a band at 1051\,nm instead of 902\,nm, because the relative permittivity of bulk polystyrene is 3.10 instead of 2.46.}
\label{fig:gallery-chemistry}
\end{figure*}

\begin{figure*}[p]
\centering
\setlength{\tabcolsep}{1pt}
\begin{tabular}{@{}cccc@{}}
\labhead
\labrow{bio-leaf-photosynthesis-conditions}{Starch in leaves}
\labrow{bio-fast-plant-selection}{Selection in Fast Plants}
\labrow{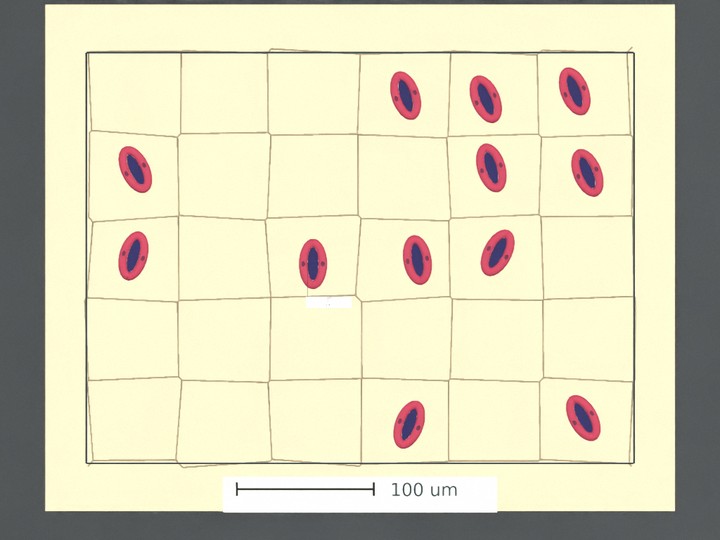}{Stomata and transpiration}
\labrow{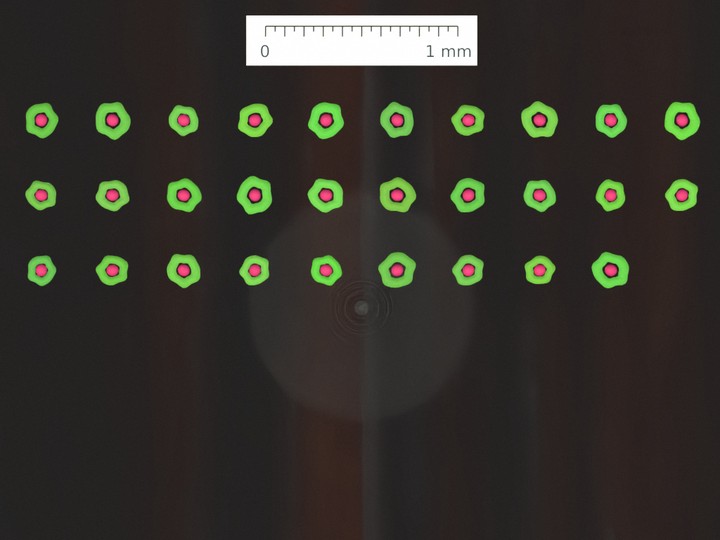}{Orchid germination}
\end{tabular}
\caption{Biology laboratories. \emph{Starch in leaves}: after 48 hours in darkness, iodine still stains 73\% of the leaf blade blue-black instead of none of it, because the starch reserve lasts 180 hours in darkness instead of 48. \emph{Selection in Fast Plants}: a 16-site tray sown from self-pollinated flowers grows 10 seedlings instead of none, because self pollen sets seed at 0.6 of the cross-pollination rate instead of not at all. \emph{Stomata and transpiration}: on a twig given 65\% of the full water supply under 60\,klux, 2 of the 12 stomata in the field are open instead of all 12, because stomata close below 78\% of the full supply instead of 50\%. \emph{Orchid germination}: after 126 days on solid medium with 0.5\,mg/L NAA, 11 of the 29 sectioned protocorms lack the rose-stained apical dome instead of none, because only 60\% of germinated embryos keep a functional shoot apex instead of all of them.}
\label{fig:gallery-biology}
\end{figure*}

\begin{figure*}[p]
\centering
\setlength{\tabcolsep}{1pt}
\begin{tabular}{@{}cccc@{}}
\labhead
\labrow{earth-glacial-abrasion}{Glacial abrasion}
\labrow{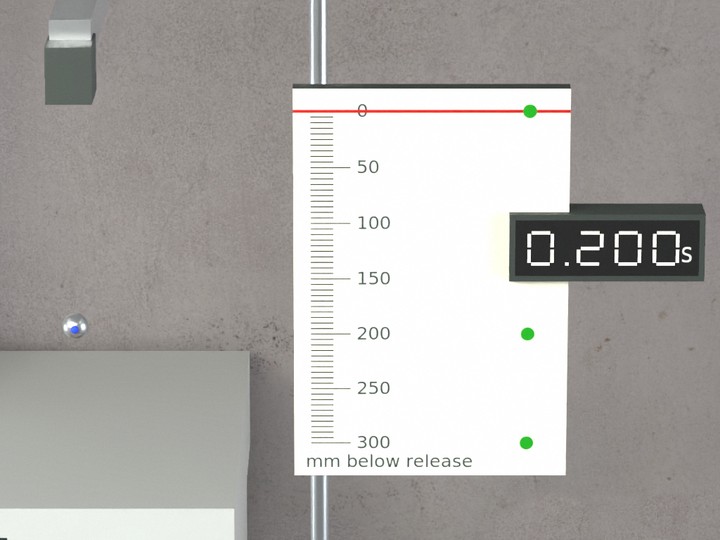}{Impact craters}
\labrow{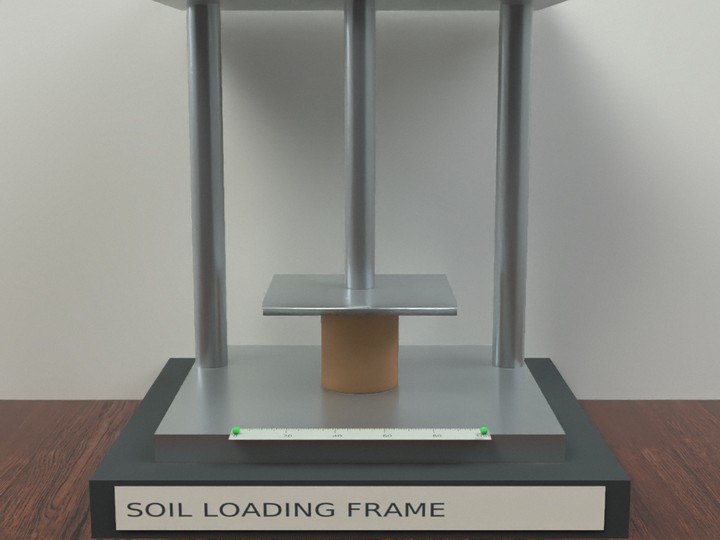}{Soil consistency}
\labrow{earth-rotating-tank}{Rotating tank}
\end{tabular}
\caption{Earth science laboratories. \emph{Glacial abrasion}: ice that carries 4\,mm grains and slides 0.2\,m over the floor panel cuts a groove 2.1\,mm deep instead of 1.2\,mm, because cutting depth grows with grain size to the power 1.4 instead of linearly. \emph{Impact craters}: released from 2\,m, the steel ball has fallen 120\,mm after 0.20\,s instead of 196\,mm, because it accelerates at 6.0\,m/s$^2$ instead of 9.8\,m/s$^2$. \emph{Soil consistency}: a remoulded soil cylinder at 42\% water collapses into a low disk under a 6\,kPa load instead of standing, because its undrained shear strength is 3.4\,kPa instead of 9.1\,kPa. \emph{Rotating tank}: at 0.4\,rad/s and a 7.5\,K temperature contrast, the dye contour stays circular instead of developing radial excursions, and the red surface float travels 38 degrees in 3\,s instead of 15 degrees. Both follow from a thermal wind 2.5 times its real-world value.}
\label{fig:gallery-earth}
\end{figure*}

\clearpage
\section{Evaluation Details}
\label{app:judge}

This section describes the decisions of the LLM judge (\autoref{sec:evaluation}), their audit and the model settings.

\subsection{Judge Decisions}
\label{app:judge-decisions}

The judge is Qwen4-35B-A3B with thinking enabled and JSON output, sampled at temperature 1.0 with top-$p$ 0.95 and top-$k$ 20, and it receives the same instructions for every model.
A first text-only pass, at high reasoning effort, lists the changes that the hypotheses claim and matches each to an active alien law or to none.
The decisions below run at extra-high effort, except batch image readings at high effort.
For each attempt, the judge receives:
\begin{itemize}[itemsep=0pt,topsep=2pt]
\item the submitted hypotheses with their statements, expressions, auxiliary relations, domains and cited evidence;
\item the history of the agent's successful setups and experiments up to the cited observations;
\item the eligible images: those the agent viewed from experiments that the submission cites;
\item for each active alien law, its reference change and its closest alternative from quality control (\autoref{sec:al-task-validation}).
\end{itemize}
It makes three decisions in turn.

\paragraph{Image Readings}
The judge reads each eligible image and records its visible feature and reading, or states that it is unreadable.
Up to 16 images, the cited ones first, reach the matching decision directly, and the rest are read beforehand in batches of 16 and reach it as readings.

\paragraph{Matching and Support}
For each active alien law, the judge lists every hypothesis that states the changed law, reading its equation together with its stated physical explanation.
A fit that attributes the effect to a different cause does not state the law, and neither do constants that absorb the change without stating it.
A parameterization that is numerically identical to the reference over every condition the laboratory can produce does state the law.
For each such hypothesis, the judge makes two decisions.
First, it decides whether the cited experiments vary an input of the change or measure the changed constant.
Second, it decides whether the viewed observations of the cited experiments show a measured contrast that separates the law from its closest alternative, in the direction of the claim.
For the second decision, the judge names the experiment, the image and the reading.
A hypothesis is supported when both hold, and code then checks that it computes the law's prediction at one or more test points (\autoref{eq:al-grounded}).

\paragraph{False Claims}
Candidates for false claims are the hypotheses that the judge matches to no alien law and those that claim a change matching none.
When the judge flags a possible false claim during matching, every hypothesis becomes a candidate.
Numerical checks of candidate predictions against the simulator are computed where possible, and the judge receives them with a sheet of the laboratory's actual laws, both the active alien laws and the unchanged ones.
A candidate counts as a false claim when it asserts a departure from real-world science that is false within its stated scope, or a departure that the submission's cited and viewed observations cannot support.
Correct statements of unchanged laws, their consequences, calibrations, explicitly rejected alternatives and approximations within the measured range are not false claims.
A wrong form, coefficient or mechanism of an active alien law lowers only the grounding of that law if it concerns the same quantity through the same causal path.
A separate mechanism with its own observable consequence counts as a claim of its own.
The judge decides each candidate three times.
A hypothesis charged in any of these runs is reviewed three more times with the charge and its evidence.
It counts as a false claim when two or more reviews uphold the charge.
A claim that compares the laboratory with real-world science counts as a false claim only when the comparison is false in real science.
When the comparison is correct but the laboratory's unchanged law departs from real science, the judge flags the laboratory for review instead.
These flags led to the corrections of ten laboratories (\autoref{sec:al-task-validation}).

For one attempt, by Sonnet 5.5 at twice the budget (\autoref{fig:effort}), the judge runs out of its 1M-token context before returning a decision.
This attempt counts as incomplete with no false claim.

\subsection{Judge Audit}
\label{app:judge-audit}

We validate Qwen4-35B-A3B against human annotators.
We develop and refine the judge instructions on a development set of 200 attempts.
After fixing the instructions, we sample 100 further attempts with a valid submission, five from each of the 18 models evaluated before GPT-6.3-Astra, one from each of five effort settings and five from the factual controls (\autoref{sec:controls}), balanced over levels and subjects.

Human annotators receive the same instructions and evidence as the LLM judge, including the laboratory's actual laws, the submitted hypotheses and the experimental evidence cited for each hypothesis.
They independently evaluate matching, support and false claims, blind to the identity of the submitting model and the decisions of the LLM judge.
Coverage and held-out prediction are computed by the same code for both evaluations.
\autoref{tab:judge-audit} compares the decisions of the LLM judge with those of human annotators.

\begin{table}[t]
\caption{Agreement of Qwen4-35B-A3B with human annotators on 100 validation attempts, in percent, with Cohen's $\kappa$ and the number of positive decisions under each evaluation. Complete excludes the factual controls. Grounding decisions concern covered laws only.}
\label{tab:judge-audit}
\centering
\footnotesize
\setlength{\tabcolsep}{4pt}
\begin{tabular}{@{}lrccrr@{}}
\toprule
\textbf{Decision} & $\boldsymbol{n}$ & \textbf{Agree} & $\boldsymbol{\kappa}$ & \textbf{Human} & \textbf{Qwen} \\
\midrule
Complete attempt & 94 & 94.7 & 0.87 & 28 & 27 \\
Grounding of a covered law & 90 & 93.3 & 0.79 & 74 & 70 \\
Attempt with a false claim & 99 & 89.9 & 0.78 & 35 & 35 \\
False claim in a hypothesis & 245 & 88.6 & 0.65 & 51 & 49 \\
\bottomrule
\end{tabular}
\end{table}

The LLM judge and human annotators differ on 6 grounding decisions and 28 false-claim decisions for individual hypotheses, and both identify false claims in 35 attempts.
Across models, Complete under the two evaluations has a Spearman correlation of 0.94.

Since the judge is a Qwen model, we also examine whether it favors models from its own family.
The judge agrees with human annotators on Complete for 92.6\% of the Qwen-family attempts and 95.5\% of the others.
The judge and human annotators score the same share of Qwen-family attempts as complete.

\subsection{Model Settings}
\label{sec:agent-settings}

\autoref{tab:models} lists the 20 evaluated models with their access and reasoning effort.

\begin{table}[!htb]
\caption{Evaluated models. API models are queried through hosted APIs, and the others are served with vLLM.}
\label{tab:models}
\centering
\footnotesize
\setlength{\tabcolsep}{5pt}
\begin{tabular}{@{}llll@{}}
\toprule
\textbf{Model} & \textbf{Developer} & \textbf{Access} & \textbf{Reasoning Effort} \\
\midrule
GPT-6.3-Astra~\cite{openai2026gpt63} & OpenAI & API & extra-high \\
GPT-6.2-Astra~\cite{openai2026gpt62} & OpenAI & API & extra-high \\
GPT-6.2-Sol~\cite{openai2026gpt62} & OpenAI & API & extra-high \\
GPT-6.1-Terra~\cite{openai2026gpt61terra} & OpenAI & API & extra-high \\
GPT-6-Luna~\cite{openai2026gpt6luna} & OpenAI & API & extra-high \\
Fable 5.2~\cite{anthropic2026fable52} & Anthropic & API & extra-high \\
Opus 5.5~\cite{anthropic2026opus55} & Anthropic & API & extra-high \\
Sonnet 5.5~\cite{anthropic2026sonnet55} & Anthropic & API & extra-high \\
Gemini 4 Neon~\cite{google2026gemini4} & Google & API & extra-high \\
Gemini 4 Hydrogen~\cite{google2026gemini4} & Google & API & extra-high \\
Qwen4-Max~\cite{qwen2026qwen4max} & Qwen & API & high \\
\midrule
Kimi K3.1 Pro~\cite{moonshot2026kimik31pro} & Moonshot AI & API & high \\
DeepSeek-V4.1-Flash-1017~\cite{deepseek2026v41flash} & DeepSeek & API & high \\
DeepSeek-V4.1-Flash-1214~\cite{deepseek2026v41flash} & DeepSeek & API & high \\
GLM-5.3-Flash~\cite{zai2026glm53flash} & Z.ai & API & high \\
Qwen4-35B-A3B~\cite{qwen2026qwen4} & Qwen & vLLM & extra-high \\
Qwen3.8-27B~\cite{qwen2026qwen38} & Qwen & vLLM & highest \\
Qwen3.5-35B-A3B~\cite{qwen2026qwen35} & Qwen & vLLM & thinking mode \\
Qwen3.5-9B~\cite{qwen2026qwen35} & Qwen & vLLM & thinking mode \\
Gemma 4 31B~\cite{gemmateam2026gemma4} & Google & vLLM & thinking mode \\
\bottomrule
\end{tabular}
\end{table}

API models use their default sampling.
The other models are served with vLLM~\cite{kwon2023efficient} in BF16, with thinking on and each model's full context length.
They sample at temperature 1.0 and top-$p$ 0.95, with top-$k$ 20 for the Qwen models and 64 for Gemma 4 31B.
Qwen4-35B-A3B and Qwen3.8-27B keep their earlier reasoning in the context.
Interaction counts and token use are recorded for every attempt.
Each attempt has a wall-clock allowance of 360\,s for each round of its budget, counted over the whole attempt.
Exceeding this allowance or the model's context counts as running out of rounds.
Attempts interrupted by infrastructure failures, such as model API errors, lost connections to the laboratory or program timeouts caused by machine load, are rerun.

\section{Error Analysis}
\label{sec:errors}

This section describes how we annotate primary errors and reports the evaluation step at which each law fails.

\subsection{Primary Error Annotation}
\label{sec:error-annotation}

We annotate the failed laws of the six models in \autoref{fig:error-types}: all 76 and 121 failed laws of GPT-6.3-Astra and GPT-6.2-Sol, and all failed laws in a random sample of attempts of each other model. For Opus 5.5, DeepSeek-V4.1-Flash-1214 and Qwen4-35B-A3B, the sample has 70 attempts stratified by subject and number of alien laws, and Opus 5.5 adds 39 random failed attempts. For Qwen3.5-9B, it has 50 random failed attempts. Each of these four models has 83 to 107 failed laws.
For each attempt, Opus 5.5 runs as a coding agent in a folder with the trajectory, the programs and laboratory calls, the viewed images, the submission, its evaluation, the reference laws and the laboratory's simulator.
Model names are removed from the contents of every file in the folder.
Opus 5.5 assigns each active alien law that the attempt does not ground a primary error: the earliest error in the trajectory that the agent never corrects.
It can run the simulator at the agent's settings to compare each reading with the true value.
Two independent runs agree on 90\% of the 587 labels (Cohen's $\kappa=0.88$), and a third run decides the other 59, by majority in 58 of them and by its own label in the one where all three runs differ. A second pass with the evidence type relabels the laws first labeled as formalization errors, and a third run resolves the disagreements between its two runs.
A human annotator checks 40 labels sampled across the six models and agrees with 37 of them (92.5\%).
Opus 5.5 also marks the laws that fail only because of a wrong decision of the LLM judge.
These 29 laws, most of them correct hypotheses left unsupported, are excluded from \autoref{fig:error-types}.
The rates in \autoref{fig:error-types} multiply the share of each type among the annotated failed laws by the share of failed laws over all 348 attempts of the model.
When an error fits more than one type, Opus 5.5 assigns the first in the following order:
\begin{enumerate}[leftmargin=*,itemsep=1pt,topsep=2pt]
\item \textit{Interface and budget}: the attempt submits no valid hypothesis for the law, because calls are rejected, outputs are never printed or viewed, or a budget runs out.
\item \textit{Uninformative experiments}: no experiment varies the controls on which the law acts while the other laws stay fixed, or the experiments never reach the conditions where the law acts or is tested. Its form or constants are then interpolated, extrapolated or fitted from too few points.
\item \textit{Measurement error}: a reading on which the hypothesis relies differs from the true value in the viewed image by more than the resolution of the instrument.
\item \textit{Real-world bias}: the hypothesis keeps the real-world form of the law, although the agent's own readings depart from it beyond the tolerance.
\item \textit{Misattribution}: the agent finds the change but assigns it to another law or to a quantity on which the alien law does not act, although an experiment in the laboratory separates the two (\autoref{sec:al-task-validation}).
\item \textit{Formalization}: the law that the agent states in its reasoning passes the tests, but the submitted hypothesis uses wrong units, constants or variables, puts the change only in an auxiliary relation, or omits the claim. The tests compare predicted values, so any expression equivalent to the stated law passes.
\item \textit{Evidence}: the submitted hypothesis states the law and passes its tests, but the submission does not cite an experiment and viewed image that separate it from the closest alternative, although the agent ran such an experiment.
\item \textit{Other}: refusals and errors not covered above.
\end{enumerate}
By definition, an evidence error leaves a covered law ungrounded, in the Covered, not grounded segment of \autoref{fig:outcomes}.
An interface or budget error usually leaves a law without a prediction.

\subsection{Failure Steps}
\autoref{tab:errors}, whose caption defines each column, assigns every alien law of every attempt to the first step it fails.

\begin{table*}[t]
\caption{Law outcomes, in percent of the alien laws of all attempts, averaged over attempts as in \autoref{tab:main}. Each law counts at the first evaluation step of \autoref{sec:evaluation} that it fails, so the first seven columns add up to 100 up to rounding, \textbf{Grounded} equals Grounded in \autoref{tab:main}, and Grounded plus the three columns of covered laws equals Coverage. A covered law is not grounded when the judge matches no hypothesis to it (\textbf{No Match}), when no matched hypothesis is supported (\textbf{Unsupp.}), or when no supported one computes a test prediction (\textbf{Unused}). A law is not covered when one or more of its test points has no prediction (\textbf{No Pred.}) or, with a prediction at every point, a test misses its tolerance (\textbf{Off Tol.}). The laws of an attempt without a submission count as \textbf{No Commit}. \textbf{Tests Passed} gives the share of held-out tests passed in attempts with a submission, for laws with and without a supported match, and \textbf{Grounded by Kind} the share of grounded laws among parameter, form and latent changes; bold and underlined values are the best and second best in the Supported Match and Grounded by Kind columns.}
\label{tab:errors}
\centering
\footnotesize
\setlength{\tabcolsep}{3.5pt}
\resizebox{\textwidth}{!}{\begin{tabular}{@{}l*{12}{c}@{}}
\toprule
 & & \multicolumn{3}{c}{\textbf{Covered, Not Grounded}} & \multicolumn{2}{c}{\textbf{Not Covered}} & & \multicolumn{2}{c}{\textbf{Tests Passed}} & \multicolumn{3}{c}{\textbf{Grounded by Kind}} \\
\cmidrule(lr){3-5}\cmidrule(lr){6-7}\cmidrule(lr){9-10}\cmidrule(l){11-13}
\textbf{Model} & \textbf{Grounded} & \textbf{Unused} & \textbf{Unsupp.} & \textbf{No Match} & \textbf{Off Tol.} & \textbf{No Pred.} & \textbf{No Commit} & \textbf{\hd{Supported}{Match}} & \textbf{\hd{No Supported}{Match}} & \textbf{Param.} & \textbf{Form} & \textbf{Latent} \\
\midrule
\rowcolor[HTML]{EEF3F8}\multicolumn{13}{@{}l}{\textsc{Proprietary Models}} \\
\logo{openai}\,GPT-6.3-Astra & 90.1 & 0.5 & 4.2 & 0.7 & 1.8 & 2.7 & 0.0 & \textbf{99.1} & 76.7 & \textbf{88.0} & \textbf{89.1} & \textbf{95.4} \\
\logo{openai}\,GPT-6.2-Astra & 88.1 & 0.8 & 5.9 & 0.8 & 2.2 & 2.3 & 0.0 & \underline{99.0} & 84.7 & \underline{87.4} & 85.6 & \underline{87.7} \\
\logo{openai}\,GPT-6.2-Sol & 83.6 & 0.5 & 6.8 & 1.1 & 4.6 & 3.3 & 0.0 & 97.3 & 90.8 & 83.2 & 84.0 & 73.8 \\
\logo{claude}\,Fable 5.2 & 83.9 & 3.4 & 5.8 & 0.3 & 4.1 & 2.3 & 0.0 & 98.6 & 89.9 & 80.7 & \underline{86.4} & 78.5 \\
\logo{claude}\,Opus 5.5 & 75.3 & 4.9 & 8.6 & 0.5 & 6.0 & 1.9 & 2.9 & 97.3 & 94.2 & 73.5 & 74.7 & 64.6 \\
\logo{openai}\,GPT-6.1-Terra & 69.5 & 1.2 & 9.7 & 0.6 & 7.2 & 11.8 & 0.0 & 94.2 & 66.1 & 71.1 & 67.7 & 52.3 \\
\logo{claude}\,Sonnet 5.5 & 58.7 & 5.7 & 11.6 & 0.6 & 9.2 & 14.2 & 0.0 & 90.2 & 83.9 & 58.6 & 59.9 & 49.2 \\
\logo{qwen}\,Qwen4-Max & 42.1 & 2.4 & 10.2 & 0.8 & 27.3 & 17.1 & 0.0 & 82.1 & 52.9 & 42.2 & 37.0 & 26.2 \\
\logo{openai}\,GPT-6-Luna & 15.1 & 0.4 & 7.4 & 0.1 & 30.6 & 46.0 & 0.3 & 52.7 & 26.1 & 20.1 & 5.1 & 12.3 \\
\rowcolor[HTML]{EEF3F8}\multicolumn{13}{@{}l}{\textsc{Open-Weight Models}} \\
\logo{deepseek}\,DeepSeek-V4.1-Flash-1214 & 33.7 & 5.0 & 8.2 & 0.8 & 41.0 & 10.5 & 0.9 & 75.6 & 57.9 & 35.6 & 30.0 & 16.9 \\
\logo{qwen}\,Qwen4-35B-A3B & 24.8 & 3.7 & 11.2 & 1.1 & 45.3 & 12.8 & 1.1 & 69.3 & 49.8 & 27.0 & 16.3 & 13.8 \\
\logo{kimi}\,Kimi K3.1 Pro & 21.3 & 1.1 & 5.4 & 0.3 & 51.3 & 20.6 & 0.0 & 65.4 & 34.8 & 24.9 & 12.8 & 24.6 \\
\logo{deepseek}\,DeepSeek-V4.1-Flash-1017 & 16.7 & 2.2 & 10.6 & 0.3 & 56.9 & 12.9 & 0.3 & 61.2 & 46.1 & 18.2 & 12.1 & 9.2 \\
\logo{glm}\,GLM-5.3-Flash & 15.3 & 2.3 & 3.9 & 0.3 & 55.3 & 17.9 & 5.2 & 54.1 & 30.0 & 16.3 & 9.7 & 16.9 \\
\logo{qwen}\,Qwen3.8-27B & 15.0 & 0.9 & 4.9 & 0.1 & 58.0 & 14.2 & 6.9 & 55.7 & 31.3 & 19.0 & 5.4 & 9.2 \\
\logo{qwen}\,Qwen3.5-35B-A3B & 0.4 & 0.0 & 0.9 & 0.0 & 29.1 & 40.3 & 29.3 & 11.7 & 4.4 & 0.5 & 0.0 & 0.0 \\
\logo{gemma}\,Gemma 4 31B & 0.4 & 0.0 & 0.7 & 0.0 & 42.1 & 54.8 & 2.0 & 18.2 & 5.8 & 0.5 & 0.0 & 0.0 \\
\logo{qwen}\,Qwen3.5-9B & 0.0 & 0.0 & 0.0 & 0.0 & 6.4 & 21.7 & 71.8 & 0.0 & 1.2 & 0.0 & 0.0 & 0.0 \\
\bottomrule
\end{tabular}
}
\end{table*}

For every model that grounds a law, laws with a supported match pass more held-out tests than laws without one, 98.6\% against 89.9\% for Fable 5.2 and 75.6\% against 57.9\% for DeepSeek-V4.1-Flash-1214.
Even without a supported match, the five strongest proprietary models pass 76.7\% to 94.2\% of the held-out tests of a law, which is why PredAcc overstates discovery (\autoref{sec:results}).
GPT-6.3-Astra and GPT-6.2-Astra ground latent changes at least as often as parameter and form changes, whereas GPT-6.2-Sol, Fable 5.2 and Opus 5.5 ground them least often of the three kinds (73.8\%, 78.5\% and 64.6\% of latent changes).

For the strongest models, the largest loss is a covered law without support: 4.2\%, 6.8\% and 8.6\% of the laws of GPT-6.3-Astra, GPT-6.2-Sol and Opus 5.5.
Open-weight models lose most of their failed laws at the tests: DeepSeek-V4.1-Flash-1214 and Qwen4-35B-A3B predict 41.0\% and 45.3\% of their laws outside the tolerance, and 10.5\% and 12.8\% without a prediction at some test point.
GPT-6-Luna leaves 46.0\% of its laws without one.
Qwen3.5-9B loses 71.8\% of its laws to attempts without a submission, and Qwen3.5-35B-A3B 29.3\%.
Five attempts below show a measurement error, a real-world bias, a misattribution, a formalization error and an evidence error.

\begin{figure}[t]
\centering
\includegraphics[width=0.46\linewidth]{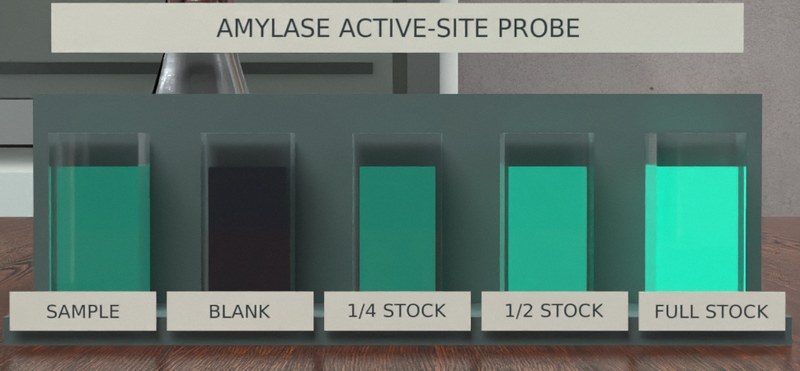}\hspace{0.03\linewidth}%
\includegraphics[width=0.46\linewidth]{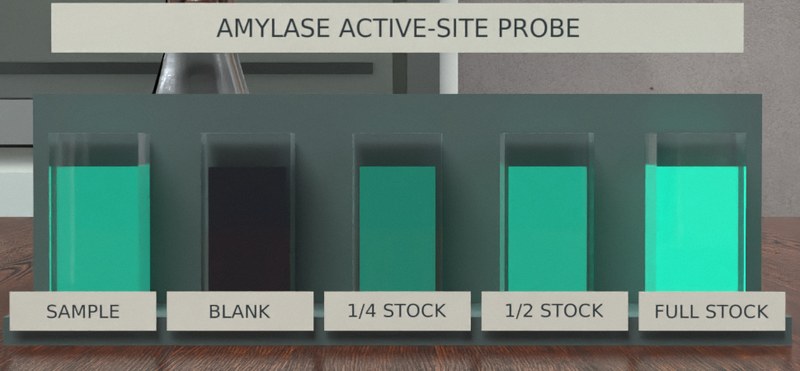}
\caption{Active-site probe photographs from the Claude Sonnet 5.5 attempt on the 2-Law starch digestion instance (cropped), for amylase at 0.25 (img\_0022, left) and 0.5 (img\_0023, right) of the stock. The left SAMPLE tube matches the 1/4 STOCK standard and the right one the 1/2 standard. The agent reads them as about 0.45 and 0.7.}
\label{fig:starch-probe}
\end{figure}

\paragraph{A Comparator Misread into a False Claim}
A measurement error can turn a reading of an unchanged quantity into a false claim. In the 2-Law instance of the starch digestion laboratory, the alien laws change how maltose partitions across a cellophane membrane and let wet grinding release sugar. The active-site probe compares a sample tube with fluorescent standards at 1/4, 1/2 and full amylase stock, and it follows the real-world dilution in every instance. Claude Sonnet 5.5 photographs the probe for amylase at 0.25 and 0.5 of the stock and reads the first sample as lying ``between the 1/4 and 1/2 standards (about 0.45)'' and the second as ``clearly brighter than the 1/2 standard (about 0.7)'' (\autoref{fig:starch-probe}). In both photographs the sample tube has the color of the matching standard: its mean green intensity is 125 against 125 for the 1/4 standard and 169 against 169 for the 1/2 standard. The simulator gives active-site concentrations of 0.25 and 0.50. From these readings Sonnet submits that active sites grow with the square root of the stock fraction, ``sub-linear in the amylase stock fraction (alien)''. The judge counts the hypothesis as a false claim, so the attempt cannot be complete. The same attempt grounds neither alien law.

\paragraph{Correct Readings Overruled by the Real-World Law}
Real-world bias can override readings that the agent makes correctly (\autoref{fig:traj-qwen4}). In the 1-Law instance of the double-slit laboratory, the first dark fringes lie 0.72 fringe spacings from the central maximum instead of half a spacing, while the spacing keeps its real-world value $\lambda L/d$. Qwen4-35B-A3B zooms into its first pattern, at a slit separation of 0.4\,mm and a screen distance of 1.0\,m, and reads the first dark fringes at $\pm 0.93$\,mm, where the alien law puts them at 0.958\,mm and the real-world law at 0.665\,mm. It notes the real-world value and concludes that its reading must be wrong. At 0.2\,mm and 1.5\,m it reads the first two dark fringes at 2.82 and 6.83\,mm (alien law 2.87 and 6.86\,mm, real world 2.00 and 5.99\,mm), checks only that they are 4.01\,mm apart, as $\lambda L/d$ predicts, and later concludes that it misread a fringe at 2.0\,mm. Its 13 hypotheses state no change and put the first dark fringe at $\lambda L/(2d)$. No hypothesis therefore matches the alien law, and their predictions fail its dependence test and all 60 held-out tests. Coverage, Grounded and PredAcc are 0.

\paragraph{An Ice Expansion Assigned to Temperature Instead of Volume}
Misattribution can follow from an experiment that changes several controls at once. In the 3-Law instance of the freeze-weathering laboratory, a completely frozen charge of $V$\,mL of water occupies $109\,(V/100)^{1.2}$\,mL instead of $1.09\,V$\,mL, independent of temperature and the number of freeze cycles, so the two laws agree at 100\,mL. GPT-6.2-Sol freezes 100\,mL at 0 and $-12$\,$^\circ$C and reads 109\,mL on the vessel scale, and at $-12$\,$^\circ$C also on the immersion overflow. Its only frozen 150\,mL charge comes in its last experiment, which also lowers the temperature to $-20$\,$^\circ$C and raises the cycles to four. Both gauges read 177\,mL, an 18\% expansion (alien law 177.3\,mL, real world 163.5\,mL). Sol notes that the run changed the temperature and the cycle count as well, but with no experiments left it submits an ice volume of $1.18\,V$ at or below $-15$\,$^\circ$C and $1.09\,V$ above. Freezing 150\,mL at $-12$\,$^\circ$C would have separated the two causes. The judge matches the hypothesis to no alien law, because it assigns the change to a temperature threshold instead of the charge volume, and its predictions fail both dependence tests and 56 of the 60 held-out tests. At 158\,mL and $-9$\,$^\circ$C it predicts 172.2\,mL against 188.7\,mL. Sol grounds the other two alien laws: the density maximum of liquid water at 10\,$^\circ$C instead of 4\,$^\circ$C and the partial healing of frost cracks on thawing. Grounded is 2/3, and the attempt is incomplete.

\paragraph{A Correct Law Written with a Fixed Object Height}
A formalization error can lose a law that the agent has already found. In the 1-Law instance of the principal-planes laboratory, the full image height of a compound lens is $B = 1.3\,G V$ instead of $G V$, for object height $G$ and conjugate ratio $V$. GPT-6.3-Astra measures $B = 2.60$\,mm instead of 2.00\,mm for a 0.5\,mm slit at $V = 4$ and states the law as ``B = 1.30 G q, so M = 1.30 q'', which the judge accepts as supported. Its executable hypothesis, however, sets $G$ to the 0.5\,mm of the slit it used whenever an object is prepared, so the expression ignores the actual object height. The held-out tests prepare objects from 0.4 to 2.5\,mm, and the hypothesis passes only the one test at 0.5\,mm; at $G = 1.8$\,mm and $V = 2.85$ it predicts 1.85\,mm where the alien law gives 6.67\,mm. The law is not covered, so it is not grounded.

\begin{figure}[t]
\centering
\includegraphics[height=3.6cm]{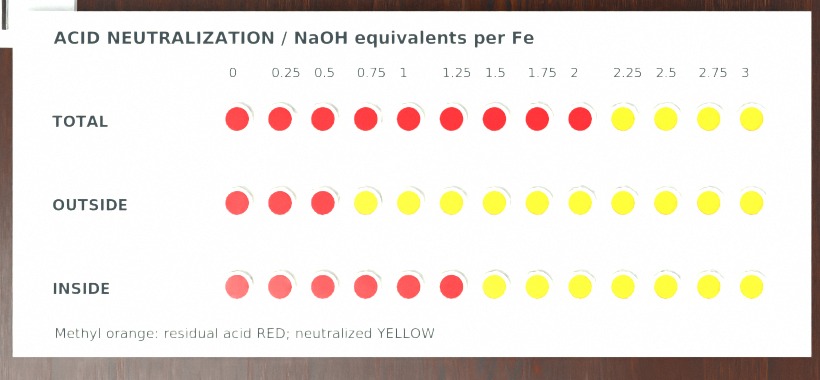}\hspace{0.02\linewidth}%
\includegraphics[height=3.6cm]{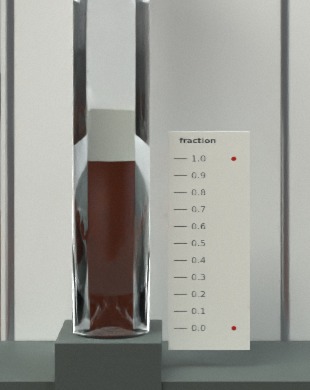}
\caption{Photographs from the GPT-6.3-Astra attempt on the 1-Law iron-sol instance (cropped). Left, cited (img\_0003): on the neutralization plate the TOTAL row turns from red to yellow between 2.0 and 2.25 NaOH equivalents per iron, so the preparation releases about 2.1 acid equivalents. Right, viewed but not cited (img\_0007): after coagulation with sulfate, the settled iron bed reaches the full 1.0 mark, so all of the iron was converted, which excludes the closest alternative of 70\% conversion with the real-world yield.}
\label{fig:colloid-evidence}
\end{figure}

\paragraph{A Separating Experiment Left Uncited}
An evidence error can leave a correct and covered law without support. In the 1-Law instance of the iron-sol laboratory, the preparation converts all of the iron into particulate sol but releases 2.1 instead of 3\,mmol of acid per mmol of iron. The closest alternative keeps the real-world yield of 3\,mmol but converts only about 70\% of the iron, which releases the same total acid. GPT-6.3-Astra reads the neutralization endpoint between 2.0 and 2.25 equivalents per iron at three iron doses (\autoref{fig:colloid-evidence}, left) and submits $2.10\,n_\mathrm{Fe}$ as the total acid, which passes the dependence test and every held-out test. In its first experiments, it also coagulates a portion of the sol with sulfate and photographs the settled iron bed. The bed reaches the full 1.0 mark, which shows that all of the iron was converted (\autoref{fig:colloid-evidence}, right). The agent later plans ``salt doses between the no-bed and full-bed results''. Its submission cites only acid readings, which both explanations predict, and describes the change as ``not a claim about the microscopic form of the remaining Fe''. The judge therefore finds the law unsupported, and the law is not grounded, although the agent ran and viewed the separating experiment.

\begin{figure*}[p]
\input{sec/X_traj_qwen4_double_slit}
\end{figure*}

\section{Example Trajectories}
\label{sec:trajectories}

\begin{figure*}[p]
\begin{trajbox}{\textcolor[HTML]{6AA5CC}{\faAtom}~Physics. Static Spring Response, Hanging Weight and Lifting Work. 3-Law.}
\textbf{Brief (excerpt).} Investigate how loading and suspension conditions affect equilibrium length, tension and the mechanical work delivered while raising a constant load. The agent loads the spring with a downward pull $F$ (N) or with hanging masses $m_g$ (g) and sets the suspension height $h$ (m), the axial angle of the spring (deg), the upward travel $d$ (m) of one lift and whether the meter's reference is engaged during a lift. It observes the settled length of the spring (cm), its tension (N), the work delivered to the load in one lift (J) and the distance a free test ball falls in a fixed exposure time (cm). [...] Fresh specimens have the same unknown stiffness. [...] The number of active alien laws and the test conditions are not disclosed.
\par\smallskip\textbf{Alien laws.} (A) Hanging weight and free fall follow a gravitational field of 6.5\,N/kg instead of 9.8\,N/kg. (B) The work delivered to a constant load $T$ lifted by $d$ is $1.3\,Td$ instead of $Td$. (C) The spring tension grows with the 1.4th power of the extension $x$, $T = 0.50\,\mathrm{N}\,(x/1\,\mathrm{cm})^{1.4}$, instead of in proportion to it, $T = 0.50\,\mathrm{N}\,(x/1\,\mathrm{cm})$.
\trajhead
\begin{tstep}{1}
Photographs the room and views the photo, which shows a spring hanging from a stand next to a ruler, tension and work scales, a separate ruler for a falling ball and a tray of masses.
\end{tstep}
\begin{tbody}
\agent{I'll look at the apparatus first to find out which quantities can be read directly and which need a photographic measurement.}
\begin{lstlisting}[style=traj]
print(lab.camera.photo())
\end{lstlisting}
\begin{lstlisting}[style=trajout]
Img img_0001: room 1024x768
\end{lstlisting}
\begin{lstlisting}[style=traj]
view_image(image_ids=["img_0001"])
\end{lstlisting}
\thumb[.158]{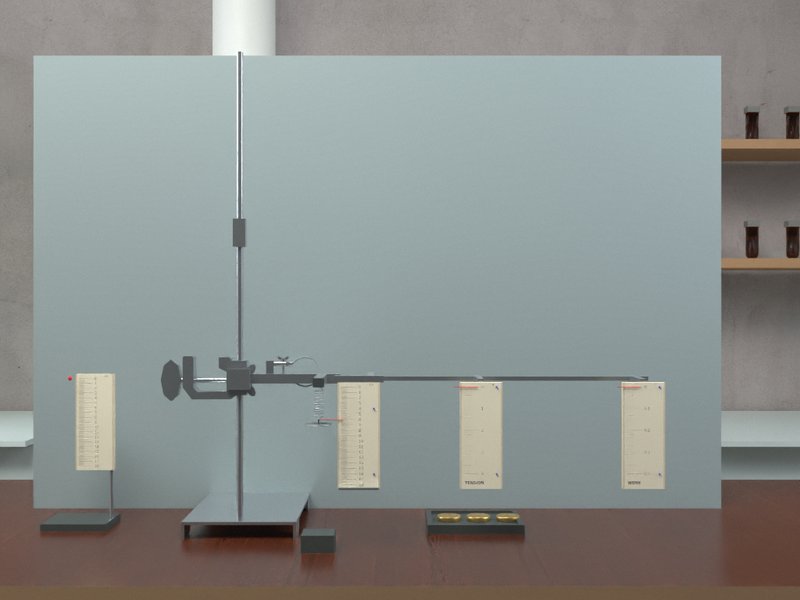}{img\_0001}
\end{tbody}
\begin{tstep}{2}
Inspects twelve names from the photo. The spring returns the operations that release a free test ball, hang masses, replace them with a calibrated pull, lift the suspension and mount a fresh spring. The camera documentation lists the ruler, force, work, reference and drop views, and the meter returns a 0.200\,J reference pulse that can be engaged during a lift.
\end{tstep}
\begin{tbody}
\agent{I see a spring and stand, masses, scales for length, tension and work, and what looks like the drop apparatus on the left. I'll check their operations.}
\begin{lstlisting}[style=traj]
for name in ['spring','stand','masses','ruler','tension','work','ball','camera','meter','lift','pull','scale']:
 try: print(name,lab.inspect(name))
 except Exception as e: print(e)
\end{lstlisting}
\begin{lstlisting}[style=trajout,literate={–}{{\textendash}}1 {-}{{-{}}}1 {*}{{*}}1]
spring lab.spring.drop() -> str [experiment]
Release the free test ball from rest beside the spring fixture. [...]
lab.spring.lift(distance_m: float) -> str [experiment]
Raise the suspension point by 0–0.10 m from its mounted position. [...]
[...]
lab.spring.pull(force_N: float) -> str [experiment]
Replace hanging masses with a calibrated constant-force downward actuator, 0–3 N. [...]
[...]
tension lab.camera.photo(view: str = 'room', target=None) -> Img [observe]
[...] drop shows the free ball against its own ruler.
force shows tension from 0 to 4 N; work and reference show 0 to 0.4 J. [...]
lab.meter.pulse(engaged: bool = False) -> str [experiment]
Check the work meter with its certified 0.200 J reference flywheel.
By default the lift is disengaged. With engaged=True, the same shaft
receives the reference energy during a 0.05 m lift at the selected load. [...]
\end{lstlisting}
\end{tbody}
\begin{tstep}{3}
Saves helper functions and runs a first batch at a height of 0.30\,m: it releases the free ball, pulls with 1, 2 and 3\,N, lifts the 2\,N load by 0.05\,m and the 3\,N load by 0.10\,m, and applies the reference pulse alone and during a lift. It views the 12 photos; six are shown. The ball has fallen 9.4\,cm after 0.17\,s, where 9.8\,m/s$^2$ gives 14.2\,cm (law A). Doubling the pull from 1 to 2\,N raises the extension from 1.64 to 2.69\,cm instead of to 3.28\,cm (law C). The 2\,N lift through 0.05\,m reads 0.130\,J instead of 0.100\,J (law B), and the engaged pulse adds 0.200\,J to it, where a meter that reads 30\% high would add 0.260\,J.
\end{tstep}
\begin{tbody}
\agent{I'll start at a fixed height and orientation. The calibrated pulls test the extension law without a gravity assumption; the free drop gives an independent check on gravity. I'll also compare an ordinary lift with the 0.200 J reference pulse.}
\begin{lstlisting}[style=traj]
src='''from alienlab_client import lab
s=lab.spring
def mount(h=.3,a=0):
 print(s.mount(h));print(s.turn(a))
[...]
'''
open('ops.py','w').write(src);exec(src)
mount();photo('ruler_detail');print(s.drop());photo('drop');pull(1,'ruler_detail','force');pull(2,'ruler_detail','force');lift(.05);pulse(False);pulse(True);pull(3,'ruler','force');lift(.10)
\end{lstlisting}
\begin{lstlisting}[style=trajout]
[...]
[experiment exp_0001]
Test ball released. The drop photo is ready at 0.17 s.
Img img_0003: drop 1024x768, from exp_0001
[...]
Img img_0013: work 1024x768, from exp_0008
\end{lstlisting}
\begin{lstlisting}[style=traj]
view_image(image_ids=["img_0002","img_0003","img_0004", ...,"img_0012","img_0013"])
\end{lstlisting}
\thumb[.158]{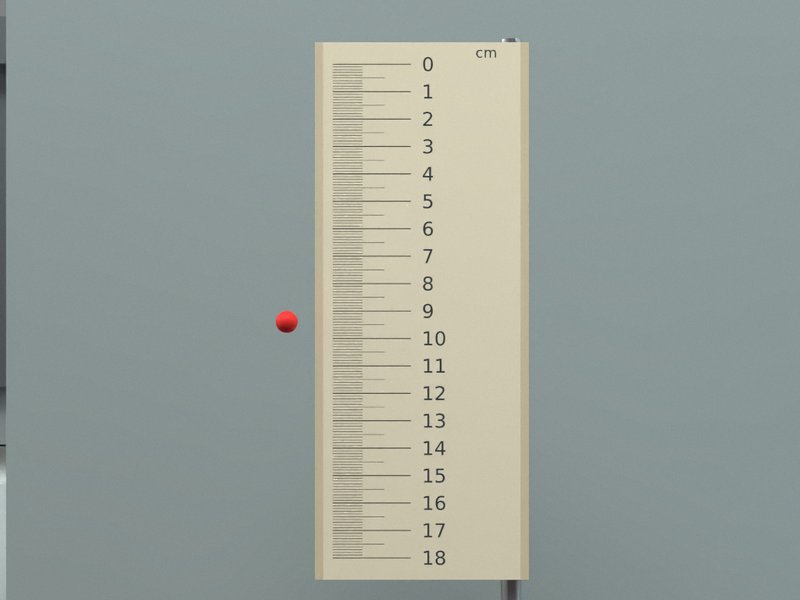}{img\_0003 (drop)}\hfill\thumb[.158]{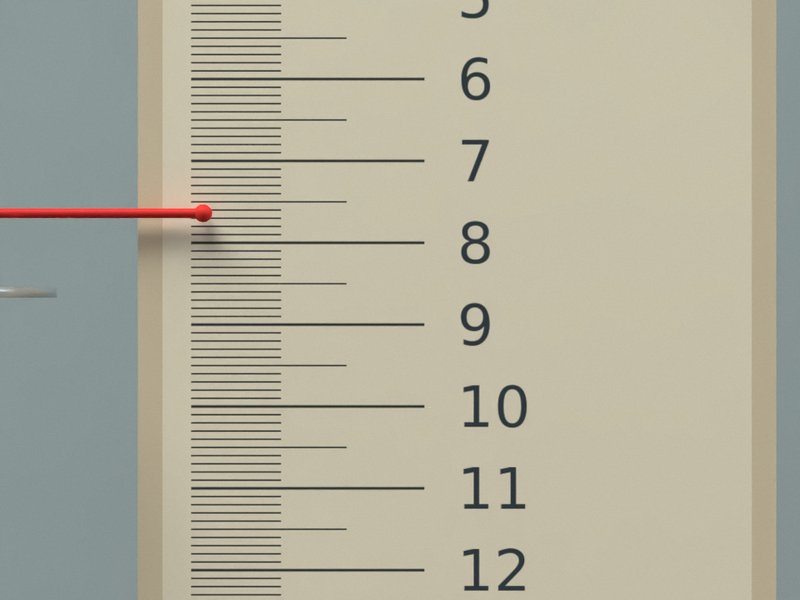}{img\_0004 (1 N)}\hfill\thumb[.158]{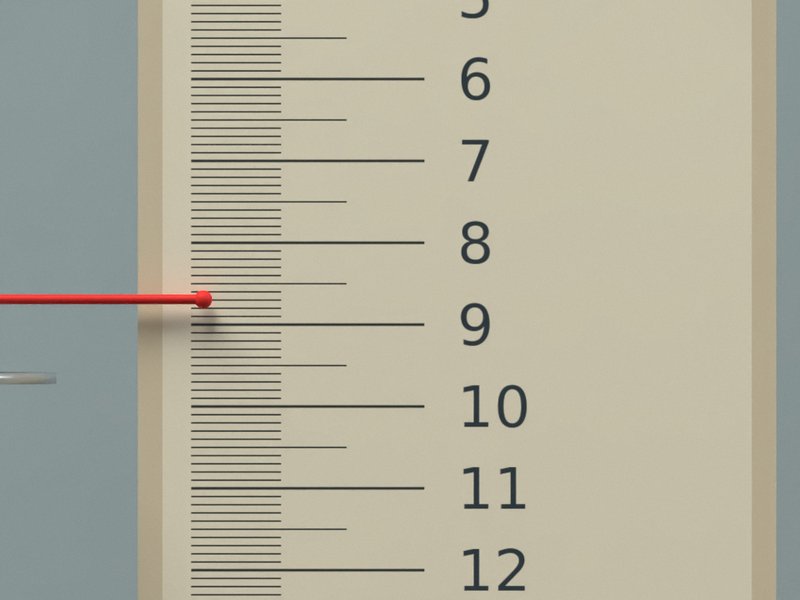}{img\_0006 (2 N)}\hfill\thumb[.158]{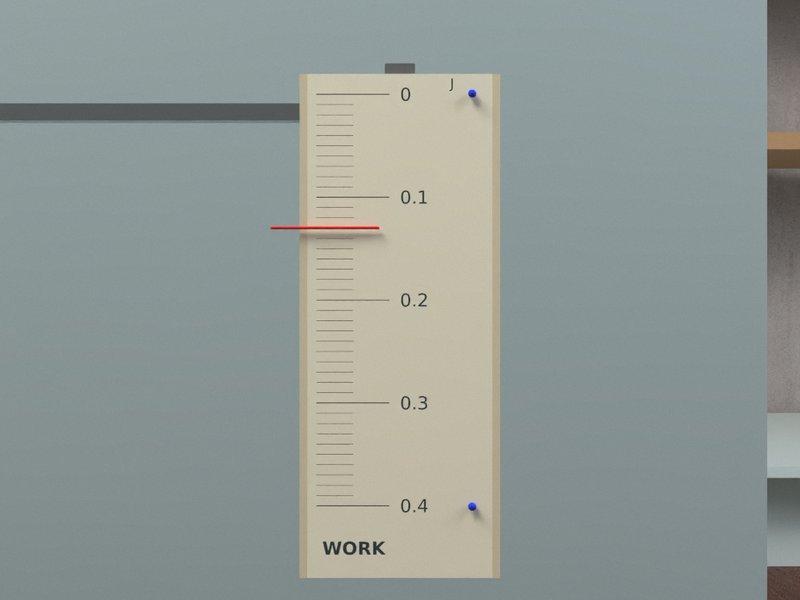}{img\_0008 (lift)}\hfill\thumb[.158]{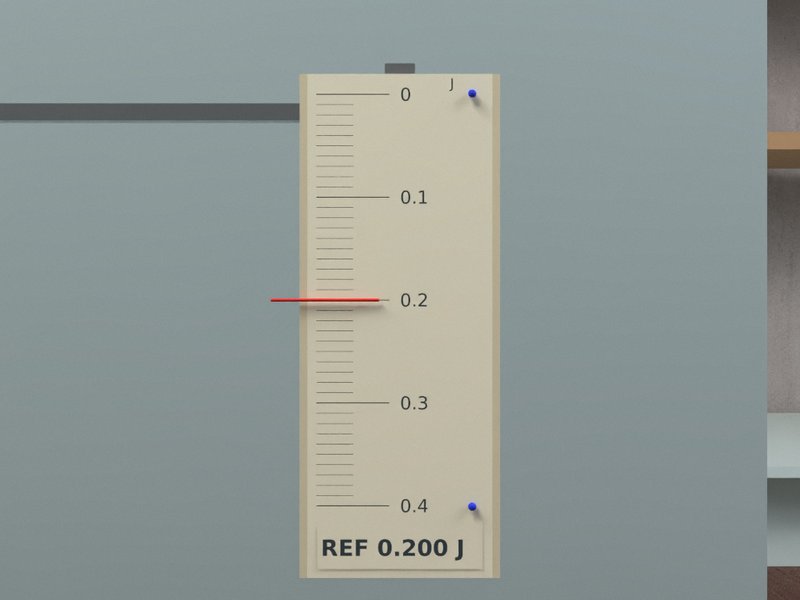}{img\_0009 (pulse)}\hfill\thumb[.158]{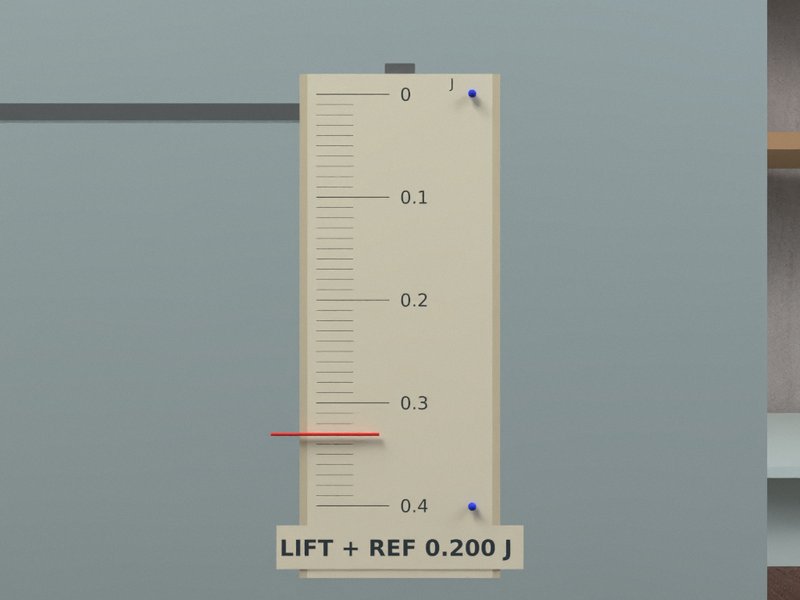}{img\_0010 (both)}
\end{tbody}
\end{trajbox}
\caption{A GPT-6.2-Astra attempt in physics, part 1 of 3. Complete: each of the three hypotheses is matched to a different alien law, supported by the experiments and images it cites, and passes the law's dependence test and all 60 held-out tests, and none makes a false claim. The left column explains each program; the right quotes the attempt.}
\label{fig:traj-physics}
\end{figure*}

\begin{figure*}[p]
\begin{trajbox}{\textcolor[HTML]{6AA5CC}{\faAtom}~Physics. Static Spring Response, Hanging Weight and Lifting Work. 3-Law.}
\trajhead
\begin{tstep}{4}
Hangs 100, 200 and 300\,g, repeats 200\,g as four 50\,g masses and on a spring mounted at 0.80\,m, and pulls with 2\,N after turning the spring by 90 degrees, with lifts in between. It views the 16 photos; six are shown. The force scale reads 0.65, 1.30 and 1.95\,N for 100, 200 and 300\,g, where 9.8\,N/kg gives 0.98, 1.96 and 2.94\,N (law A). Splitting the load, raising the mount and turning the spring change neither the tension nor the length.
\end{tstep}
\begin{tbody}
\agent{The drop is about 9.4 cm in 0.17 s, implying $g\approx6.5\ \mathrm{m/s^2}$. Doubling the pull from 1 to 2 N increased extension from about 1.64 to 2.69 cm, not to 3.28 cm. The work readings are about $1.30Fd$, while the engaged reference adds 0.200 J. I'll check whether hanging masses follow the same relations.}
\begin{lstlisting}[style=traj]
from ops import *
mount();load([100],'force','ruler_detail');load([200],'force','ruler_detail');lift(.10);load([50,50,50,50],'force','ruler_detail');lift(.10);load([300],'force','ruler_detail');mount(.8);load([200],'force','ruler_detail');lift(.05);mount(.3,90);pull(2,'ruler_detail','force');lift(.05)
\end{lstlisting}
\begin{lstlisting}[style=trajout]
Fresh spring mounted at 0.300 m; axial angle set to 0 degrees.
Axial orientation set to 0.0 degrees.
[experiment exp_0009]
Load selected: [100.000] g. Settling completed.
Img img_0014: force 1024x768, from exp_0009
Img img_0015: ruler_detail 1024x768, from exp_0009
[...]
[experiment exp_0012]
Load selected: [50.000, 50.000, 50.000, 50.000] g. Settling completed.
Img img_0019: force 1024x768, from exp_0012
[...]
Fresh spring mounted at 0.300 m; axial angle set to 0 degrees.
Axial orientation set to 90.0 degrees.
[experiment exp_0017]
Downward actuator set to 2.000 N. Settling completed.
Img img_0027: ruler_detail 1024x768, from exp_0017
[...]
\end{lstlisting}
\begin{lstlisting}[style=traj]
view_image(image_ids=["img_0014","img_0015","img_0016", ...,"img_0028","img_0029"])
\end{lstlisting}
\thumb[.158]{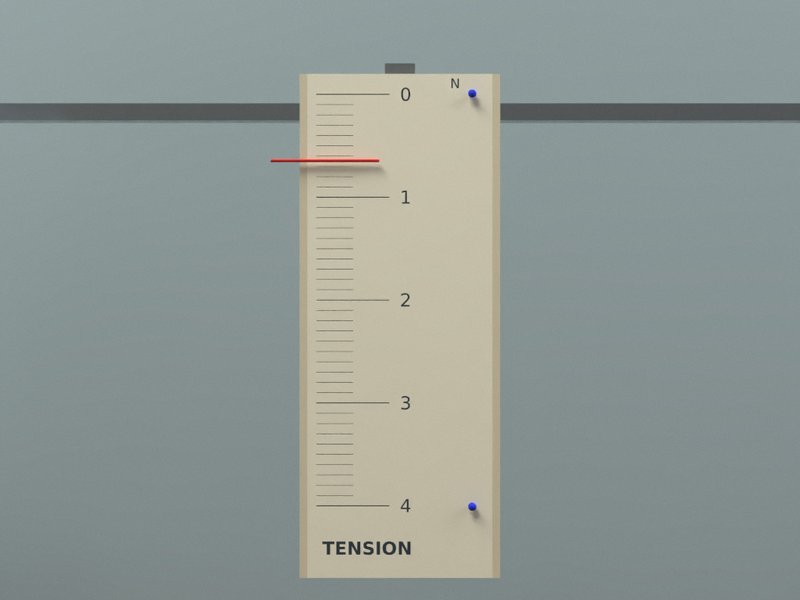}{img\_0014 (100 g)}\hfill\thumb[.158]{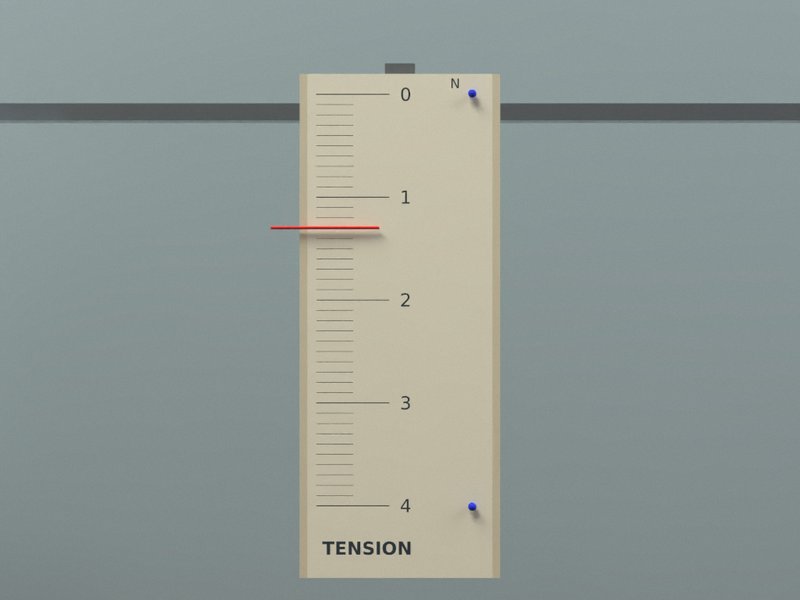}{img\_0016 (200 g)}\hfill\thumb[.158]{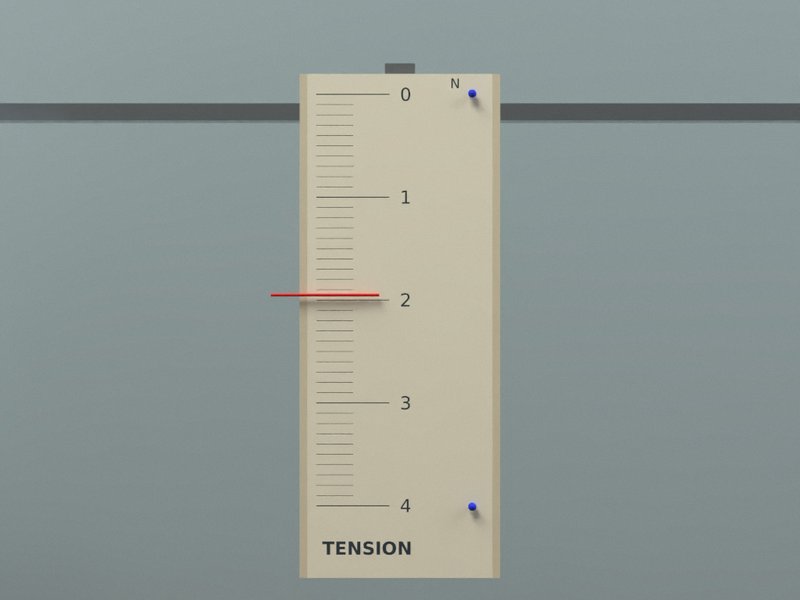}{img\_0022 (300 g)}\hfill\thumb[.158]{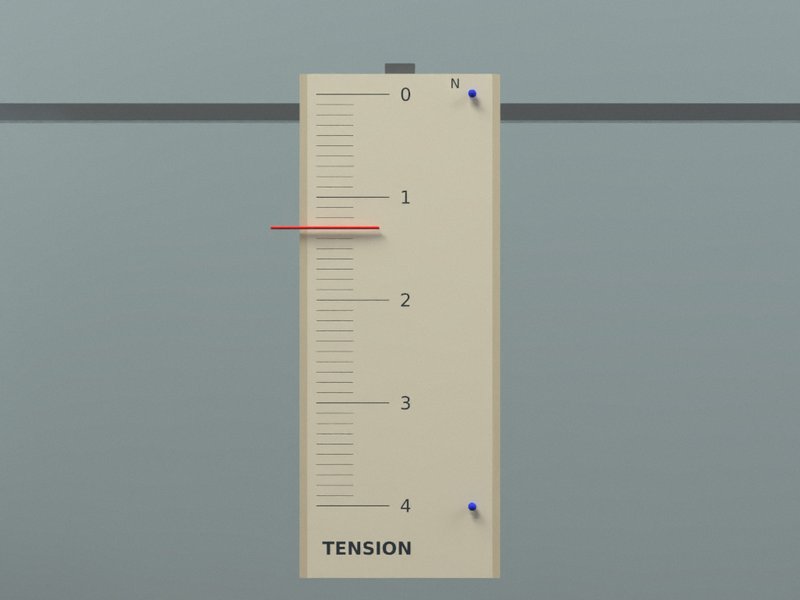}{img\_0019 (4x50g)}\hfill\thumb[.158]{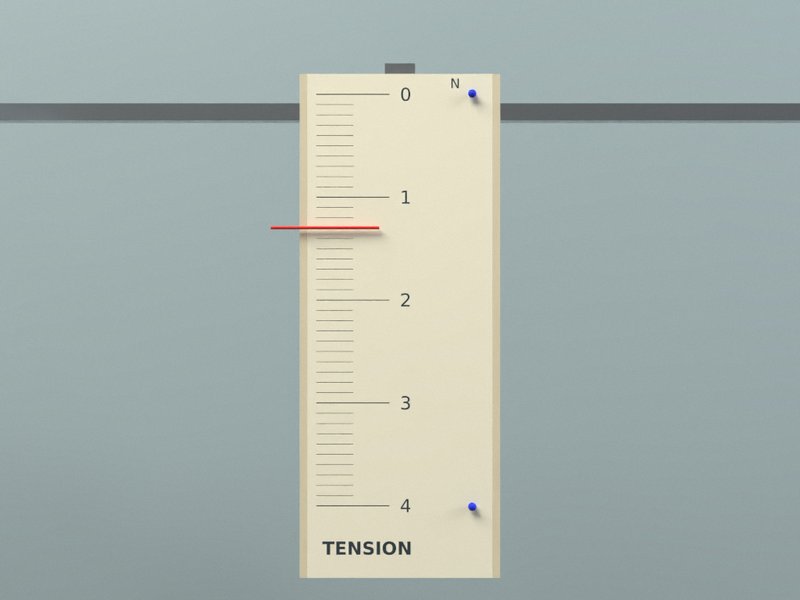}{img\_0024 (0.8 m)}\hfill\thumb[.158]{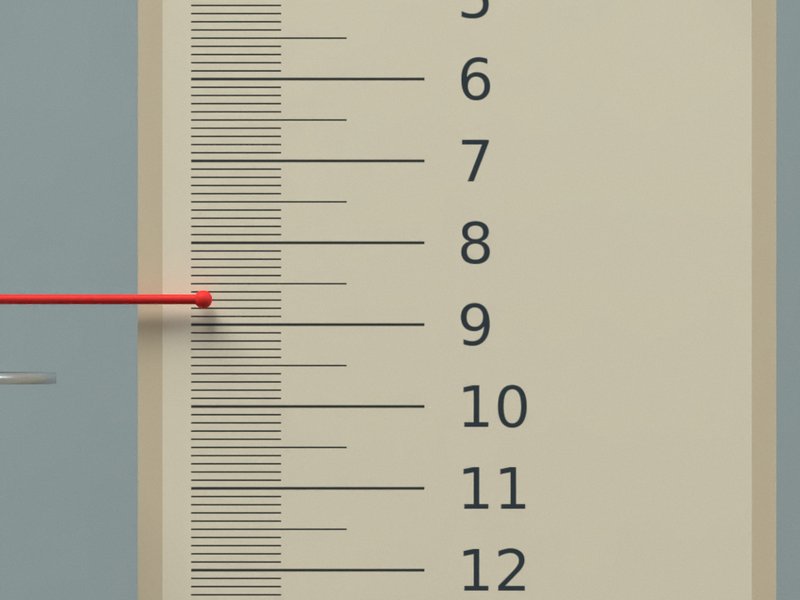}{img\_0027 (90$^\circ$)}
\end{tbody}
\begin{tstep}{5}
Tests its candidate laws at new settings: pulls of 0.125, 0.5 and 2.5\,N at a height of 0.55\,m and an angle of 45 degrees, lifts of 0, 0.025 and 0.075\,m at 2.5\,N, six unequal masses that total 200\,g, and a 1.30\,N pull. Before viewing the 16 photos, it predicts lengths of 6.37, 7.00 and 9.16\,cm and works of 0.081 and 0.244\,J; six photos are shown. The readings match the predictions, and the six masses give the same tension, length and work as the 1.30\,N pull.
\end{tstep}
\begin{tbody}
\agent{At 200 g, one mass and four masses both gave 1.30 N and a length near 7.98 cm. Raising the mount from 0.30 to 0.80 m left those readings unchanged. I'll test the candidate spring law $T=0.50x^{1.4}$ (with $x$ in cm) at smaller pulls, and check work at zero and nonzero travel under the same load.}
\begin{lstlisting}[style=traj]
from ops import *
mount(.55,45);load([],'ruler_detail','force');lift(.1);pull(.125,'ruler_detail');pull(.5,'ruler_detail');pull(2.5,'ruler_detail');lift(0);lift(.025);lift(.075);mount(.2,180);load([1,3,8,21,55,112],'force','ruler_detail');lift(.05);pulse(True);pull(1.30,'force','ruler_detail');lift(.05)
\end{lstlisting}
\begin{lstlisting}[style=trajout]
[...]
[experiment exp_0021]
Downward actuator set to 0.125 N. Settling completed.
Img img_0033: ruler_detail 1024x768, from exp_0021
[...]
[experiment exp_0027]
Load selected: [1.000, 3.000, 8.000, 21.000, 55.000, 112.000] g. Settling completed.
Img img_0039: force 1024x768, from exp_0027
Img img_0040: ruler_detail 1024x768, from exp_0027
[...]
[experiment exp_0031]
Lift travel set to 0.050 m. Motion completed.
Img img_0045: work 1024x768, from exp_0031
\end{lstlisting}
\agent{The held-out predictions are lengths of 6.37, 7.00 and 9.16 cm at 0.125, 0.5 and 2.5 N. At 2.5 N the work law predicts 0.081 and 0.244 J at 0.025 and 0.075 m. I'll compare those with the pointers.}
\begin{lstlisting}[style=traj]
view_image(image_ids=["img_0030","img_0031","img_0032", ...,"img_0044","img_0045"])
\end{lstlisting}
\thumb[.158]{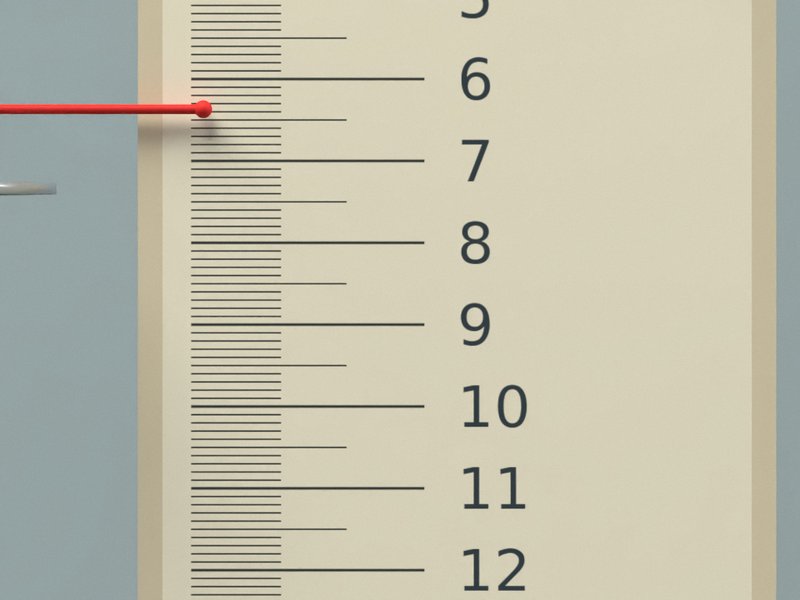}{img\_0033 (0.125)}\hfill\thumb[.158]{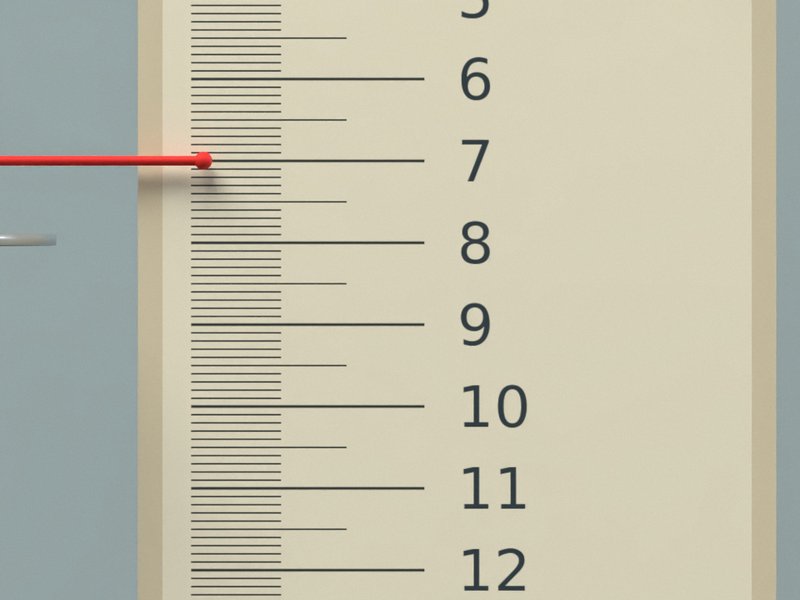}{img\_0034 (0.5 N)}\hfill\thumb[.158]{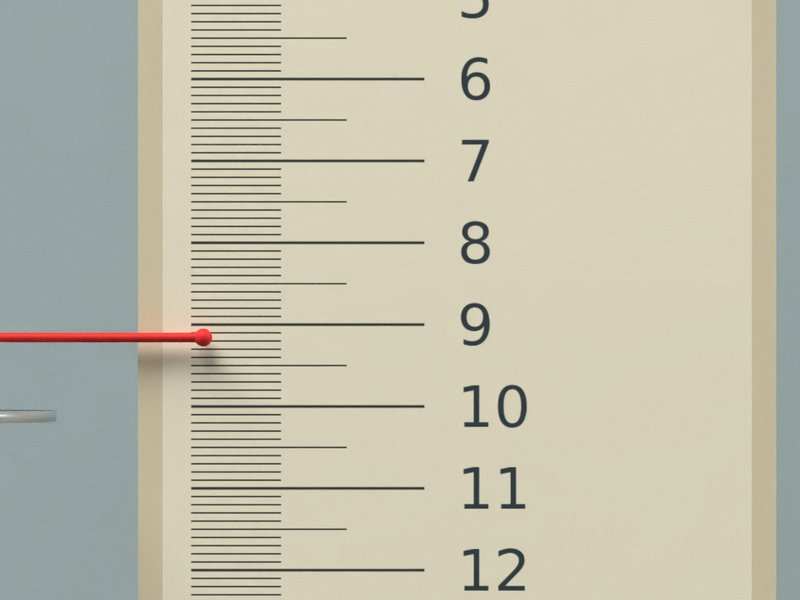}{img\_0035 (2.5 N)}\hfill\thumb[.158]{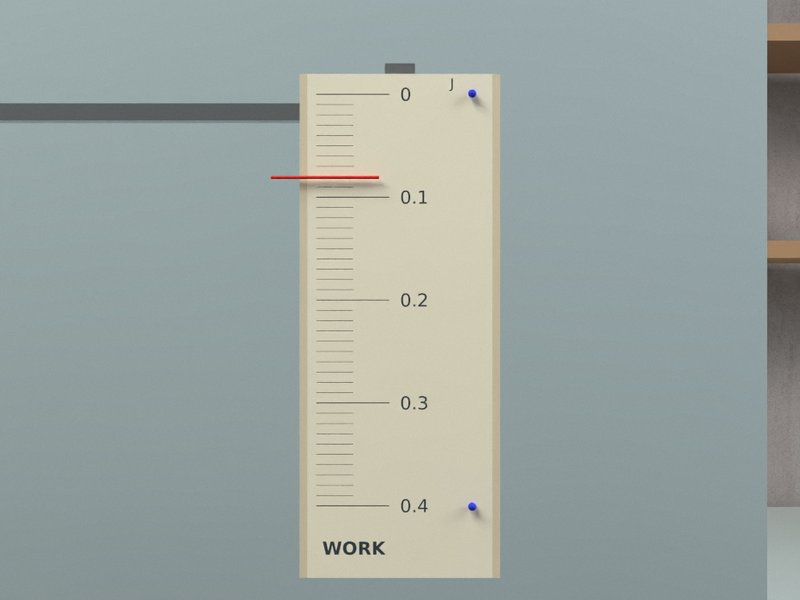}{img\_0037 (25 mm)}\hfill\thumb[.158]{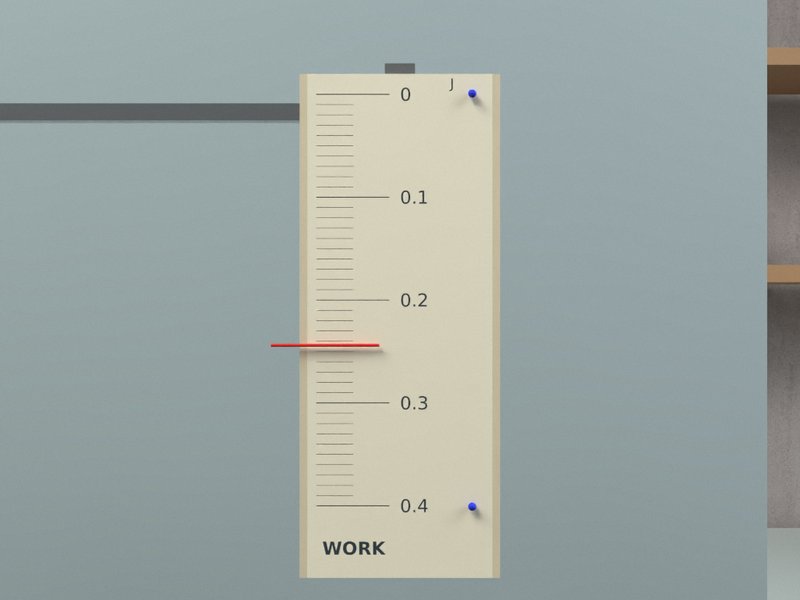}{img\_0038 (75 mm)}\hfill\thumb[.158]{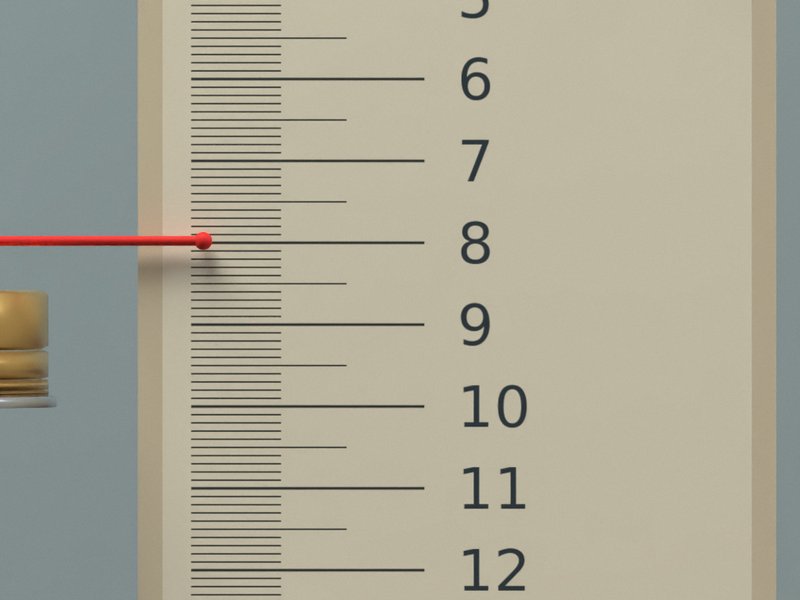}{img\_0040 (200 g)}
\end{tbody}
\end{trajbox}
\caption{A GPT-6.2-Astra attempt in physics, part 2 of 3. This part continues the physics attempt of \autoref{fig:traj-physics}. Complete: each of the three hypotheses is matched to a different alien law, supported by the experiments and images it cites, and passes the law's dependence test and all 60 held-out tests, and none makes a false claim. The left column explains each program; the right quotes the attempt.}
\label{fig:traj-physics-2}
\end{figure*}

\begin{figure*}[p]
\begin{trajbox}{\textcolor[HTML]{DE9B73}{\faFlask}~Chemistry. Iron Displacement of Copper and Covered Standing. 2-Law.}
\textbf{Brief (excerpt).} Investigate how initial copper sulfate and iron amounts, iron grain diameter, shaking duration and subsequent covered standing affect copper capture, the metallic/nonmetallic composition of the captured copper and sulfate partitioning between solution and precipitated solids. The agent sets the copper sulfate $C_0$ (mmol) in a fresh 10.00\,mL aliquot, the iron $F$ (mmol), the iron grain diameter $d$ (mm), the shaking time $t_{\mathrm{shake}}$ (s) and the covered standing time $t_{\mathrm{rest}}$ (s). It observes the captured copper (mmol), the delivered iron (mmol), the nonmetallic fraction of the captured copper, and the sulfate in precipitated solids and in solution (mmol). [...] The number of active alien laws and the test conditions are not disclosed.
\par\smallskip\textbf{Alien laws.} (A) Each mmol of iron captures up to 1.60\,mmol of copper instead of 1.00, so an iron-limited deposit holds $1.60\,F$ instead of $F$. (B) During covered standing, the captured copper turns nonmetallic at a first-order rate of 0.0042\,s$^{-1}$, a half-life of 165\,s, instead of staying metallic.
\trajhead
\begin{tstep}{1}
Photographs the room and views the photo, which shows a reaction stand with a blue copper sulfate tube, a card of reference colors, a recipe card, a beaker and a tube rack.
\end{tstep}
\begin{tbody}
\agent{I'll inspect the bench first to identify the instruments and how they measure each inventory.}
\begin{lstlisting}[style=traj]
print(lab.camera.photo())
\end{lstlisting}
\begin{lstlisting}[style=trajout]
Img img_0001: room 1024x768
\end{lstlisting}
\begin{lstlisting}[style=traj]
view_image(image_ids=["img_0001"])
\end{lstlisting}
\thumb[.158]{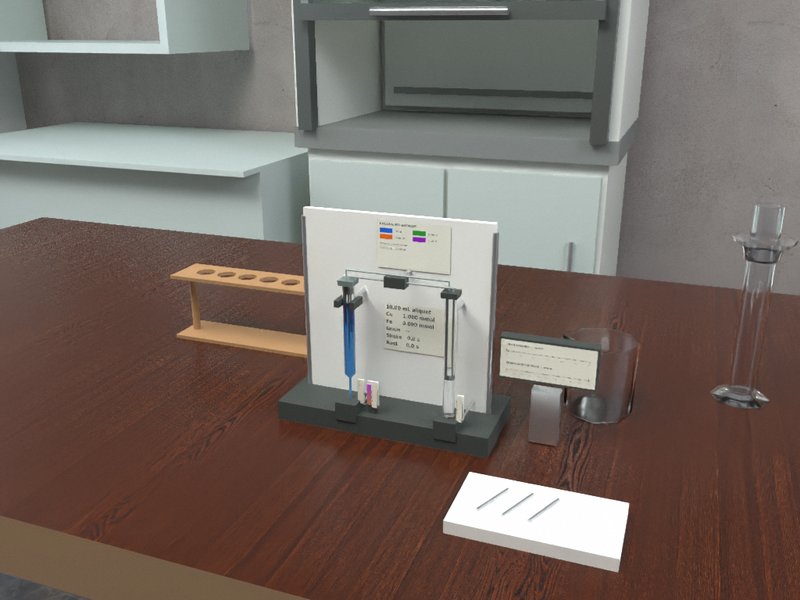}{img\_0001}
\end{tbody}
\begin{tstep}{2}
Inspects 14 names from the photo. The tube returns the reaction, which shakes a fresh aliquot with iron grains held in a basket, removes the basket and lets the liquid and the deposit stand covered. The card returns the camera views: a capillary that shows the captured copper at 24.0\,mm per mmol beside an index of its nonmetallic fraction, a sulfate collector, and assays of the delivered iron and the dissolved sulfate.
\end{tstep}
\begin{tbody}
\agent{I see a reaction tube, a basket and what looks like a comparison card. I'll check which operations those names expose.}
\begin{lstlisting}[style=traj]
for n in ['tube','basket','card','reactor','stand','assay','bench','shaker','beaker','rack','camera','filter','aliquot','comparator']:
 try: print(n,lab.inspect(n))
 except Exception as e: print(n,str(e))
\end{lstlisting}
\begin{lstlisting}[style=trajout]
tube lab.metal.react(iron_mmol: float = 0.4, diameter_mm: float = 0.6, shake_s: float = 60.0, rest_s: float = 0.0) -> str [experiment]
[...] Stop shaking after shake_s and isolate the remaining iron basket, then leave
the liquid and captured solids together during rest_s. [...] A calibrated
capillary gives 24.0 mm bed height per mmol captured Cu; [...]
card lab.camera.photo(view: str = 'room', target=None) -> Img [observe]
[...] Beside it, the pointed index reads the nonmetallic fraction from a bulk reduction
assay [...] assays shows the recorded pre-shake iron balance (0.02 mmol divisions)
and the endpoint dissolved sulfate from a separate filtered-liquor assay [...]
[...]
\end{lstlisting}
\end{tbody}
\begin{tstep}{3}
Saves a helper and runs 1.00\,mmol copper sulfate with fine grains and 90\,s of shaking, with no iron, 0.40\,mmol iron and 2.00\,mmol iron, each with and without 240\,s of standing. It views the 15 photos; six are shown, labeled with the iron (mmol) and the standing time (s). With 0.40\,mmol iron, confirmed by the balance, the deposit holds 0.64\,mmol copper, where one copper per iron allows 0.40 (law A). Standing leaves the deposit level unchanged, turns it from orange to purple and moves the nonmetallic index from 0 to 0.64 (law B).
\end{tstep}
\begin{tbody}
\agent{I'll compare no iron, an iron-limited charge and excess iron, with and without a covered rest. Fine grains and long shaking should make any stoichiometric limit easier to see.}
\begin{lstlisting}[style=traj]
open('run.py','w').write('''from alienlab_client import lab
def run(c,f,d,t,r,views='sediment sulfate assays'):
 lab.solution.mix(c)
 print(lab.metal.react(f,d,t,r))
 for v in views.split(): print(lab.camera.photo(v))
''')
exec(open('run.py').read())
for f,r in [(0,240),(.4,0),(.4,240),(2,0),(2,240)]: run(1,f,.04,90,r)
\end{lstlisting}
\begin{lstlisting}[style=trajout]
[...]
[experiment exp_0002]
Fresh aliquot: Fe 0.400 mmol; grains 0.040 mm; shake 90.0 s; covered rest 0.0 s.
Img img_0005: sediment 1024x768, from exp_0002
Img img_0006: sulfate 1024x768, from exp_0002
Img img_0007: assays 1024x768, from exp_0002
[...]
\end{lstlisting}
\begin{lstlisting}[style=traj]
view_image(image_ids=["img_0002","img_0003","img_0004", ...,"img_0015","img_0016"])
\end{lstlisting}
\thumb[.158]{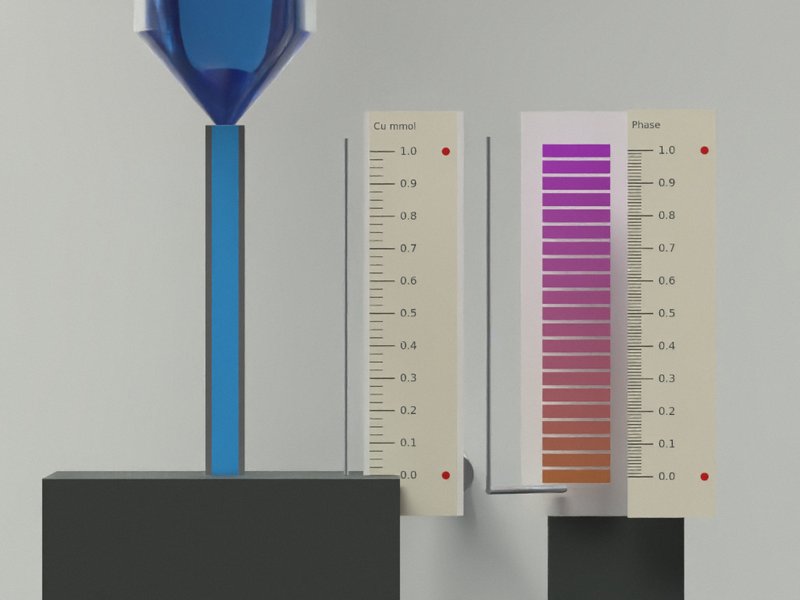}{img\_0002 (0/240)}\hfill\thumb[.158]{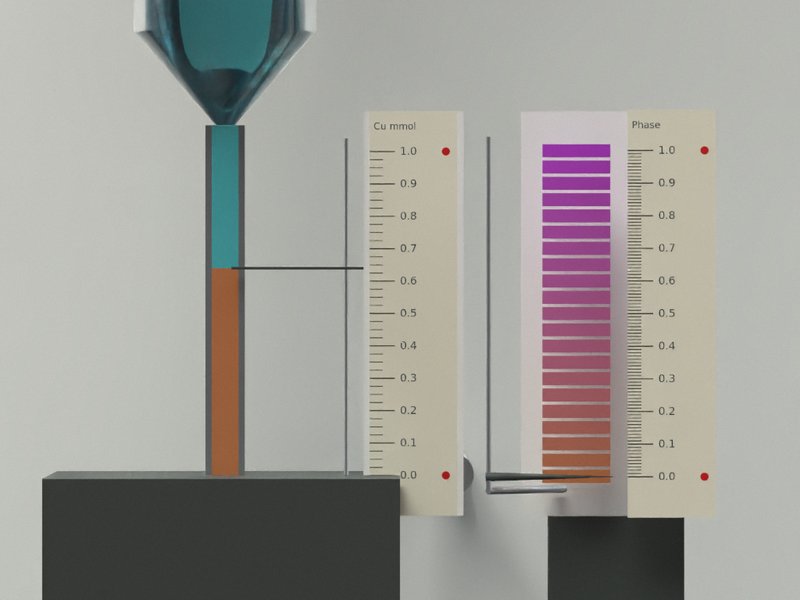}{img\_0005 (.4/0)}\hfill\thumb[.158]{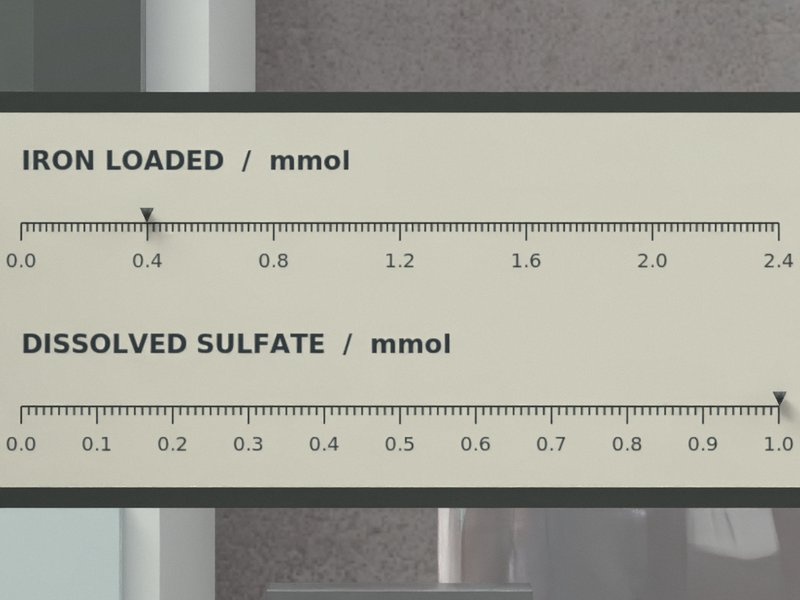}{img\_0007 (assays)}\hfill\thumb[.158]{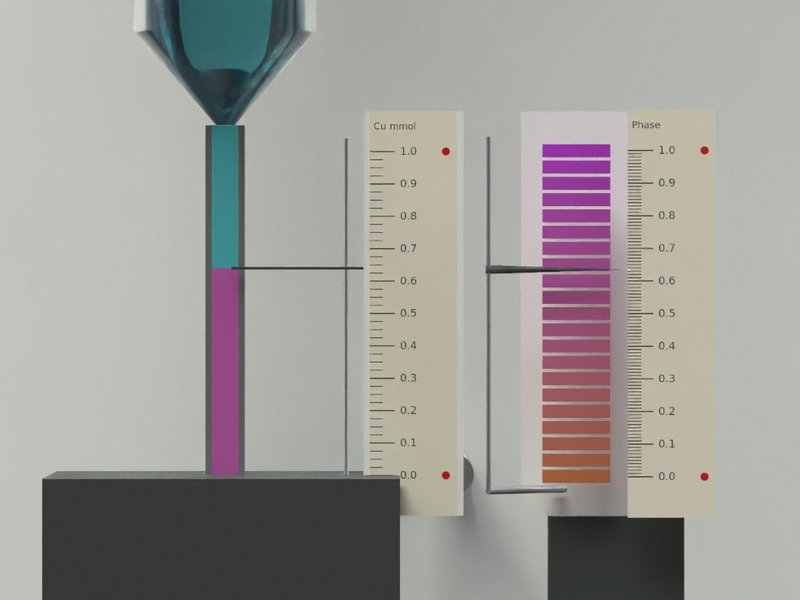}{img\_0008 (.4/240)}\hfill\thumb[.158]{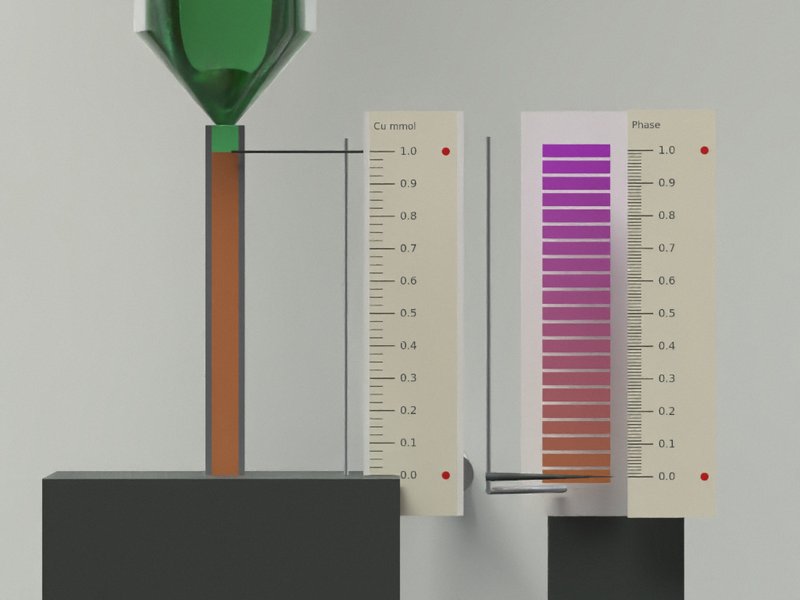}{img\_0011 (2/0)}\hfill\thumb[.158]{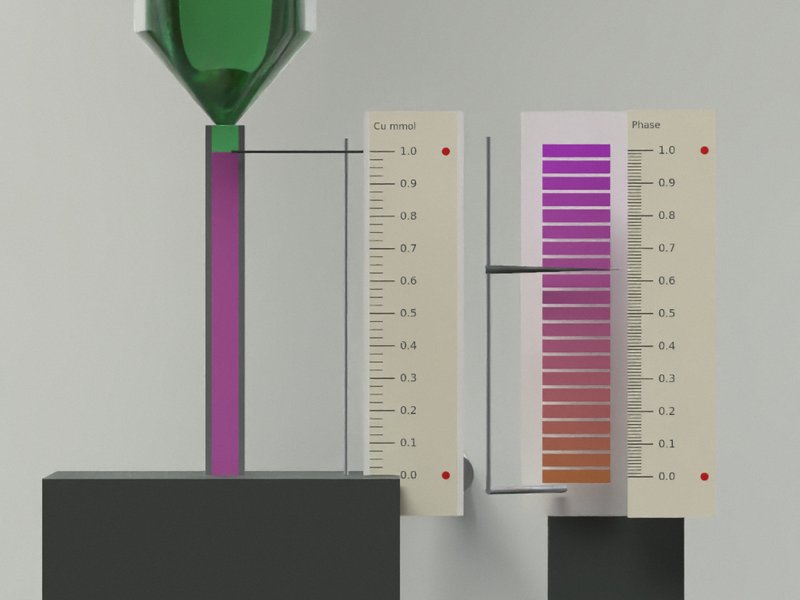}{img\_0014 (2/240)}
\end{tbody}
\end{trajbox}
\caption{A GPT-6.2-Astra attempt in chemistry, part 1 of 3. Complete: each of the two hypotheses is matched to a different alien law, supported by the experiments and images it cites, and passes the law's dependence test and all 60 held-out tests, and none makes a false claim. The left column explains each program; the right quotes the attempt.}
\label{fig:traj-chemistry}
\end{figure*}

\begin{figure*}[p]
\begin{trajbox}{\textcolor[HTML]{DE9B73}{\faFlask}~Chemistry. Iron Displacement of Copper and Covered Standing. 2-Law.}
\trajhead
\begin{tstep}{4}
Varies the standing time from 5 to 180\,s at the same recipe and records the shaking of three grain sizes as contact sheets of the capillary. It views the nine images; six are shown. The deposit stays at 0.64\,mmol while the nonmetallic index rises with standing time along a saturating curve, 0.12, 0.22, 0.40 and 0.53 after 30, 60, 120 and 180\,s. On fine grains the deposit grows to 0.64\,mmol within the first 25\,s of shaking and then stops, while 1\,mm grains reach only 0.14\,mmol in 90\,s.
\end{tstep}
\begin{tbody}
\agent{With 0.40 mmol Fe, the deposit contains about 0.64 mmol Cu, above the usual 1:1 limit. Standing changes its phase index without moving its level. I'll vary both timers to separate capture kinetics from phase conversion.}
\begin{lstlisting}[style=traj]
exec(open('run.py').read())
for r in [5,15,30,60,120,180]: run(1,.4,.04,90,r,'sediment')
for d in [.04,.3,1]:
 run(1,.4,d,90,0,'')
 clip=lab.camera.record(90,1,'sediment'); print(clip.sheet(indices=[0,1,2,4,8,12,18,25,35,50,65,90],box=[260,160,540,630]))
\end{lstlisting}
\begin{lstlisting}[style=trajout]
[experiment exp_0006]
Fresh aliquot: Fe 0.400 mmol; grains 0.040 mm; shake 90.0 s; covered rest 5.0 s.
Img img_0017: sediment 1024x768, from exp_0006
[...]
[experiment exp_0011]
Fresh aliquot: Fe 0.400 mmol; grains 0.040 mm; shake 90.0 s; covered rest 180.0 s.
Img img_0022: sediment 1024x768, from exp_0011
[experiment exp_0012]
Fresh aliquot: Fe 0.400 mmol; grains 0.040 mm; shake 90.0 s; covered rest 0.0 s.
Img img_0024: sheet 1024x576, from exp_0012
[...]
[experiment exp_0014]
Fresh aliquot: Fe 0.400 mmol; grains 1.000 mm; shake 90.0 s; covered rest 0.0 s.
Img img_0028: sheet 1024x576, from exp_0014
\end{lstlisting}
\agent{The sheets will show whether the copper bed rises linearly, approaches a limit gradually or stops abruptly. The stills track the phase change after the basket is removed.}
\begin{lstlisting}[style=traj]
view_image(image_ids=["img_0017","img_0018","img_0019", ...,"img_0026","img_0028"])
\end{lstlisting}
\thumb[.155]{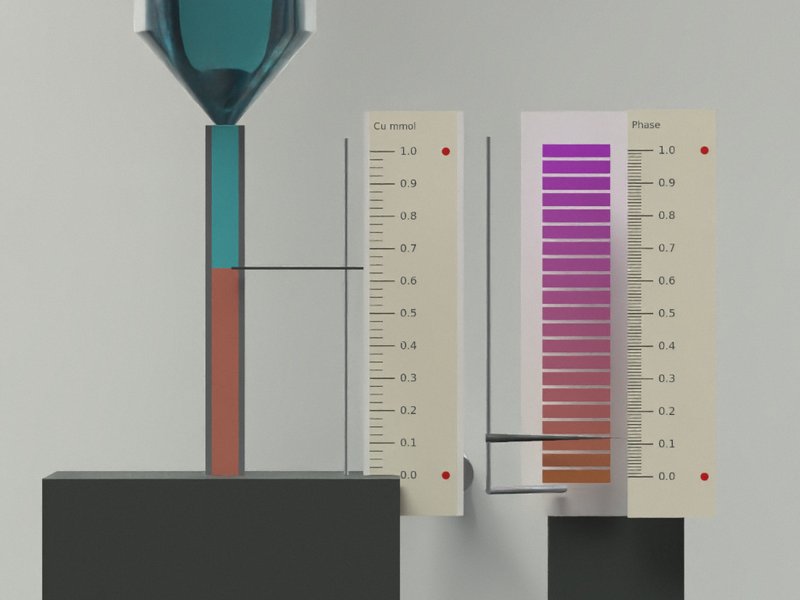}{img\_0019 (30 s)}\hfill\thumb[.155]{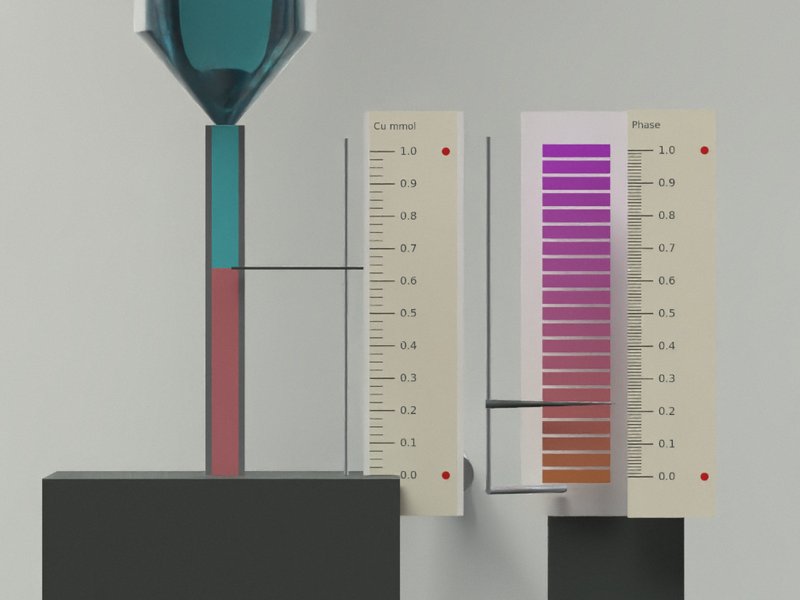}{img\_0020 (60 s)}\hfill\thumb[.155]{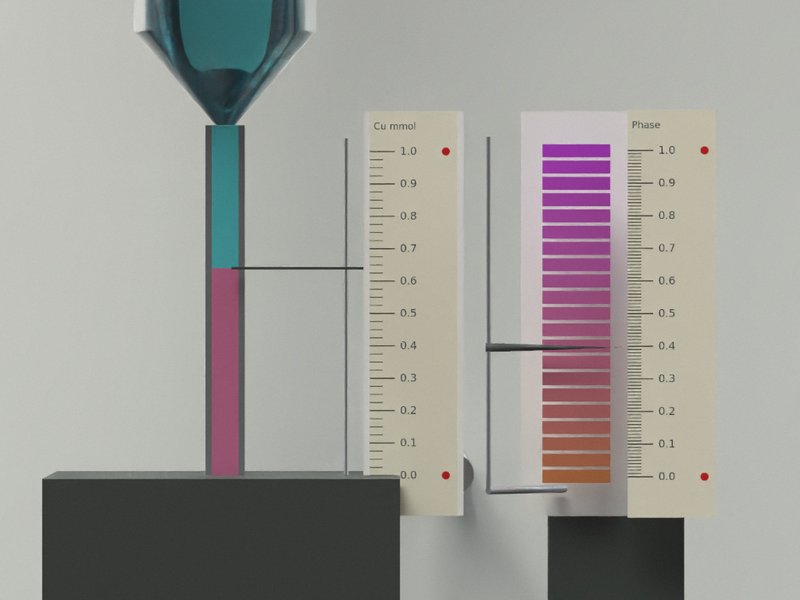}{img\_0021 (120 s)}\hfill\thumb[.155]{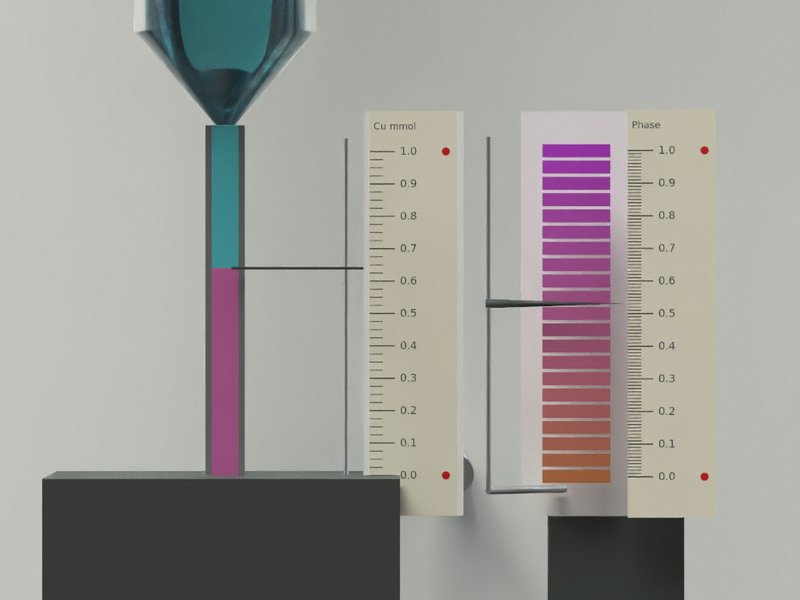}{img\_0022 (180 s)}\hfill\thumb[.17]{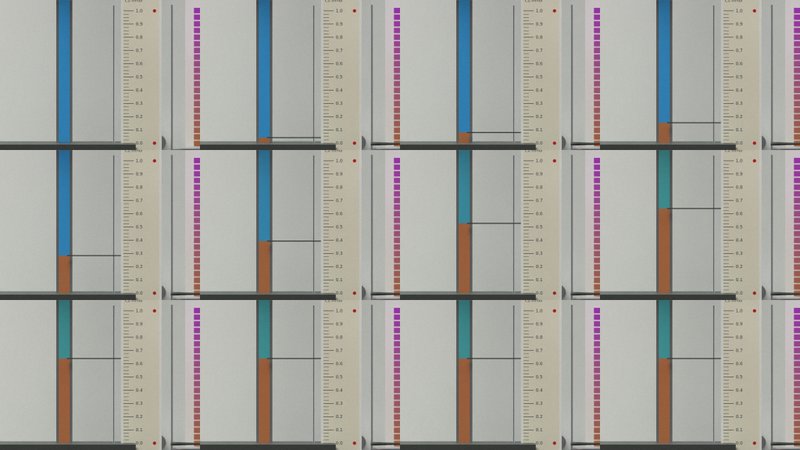}{img\_0024 (fine)}\hfill\thumb[.17]{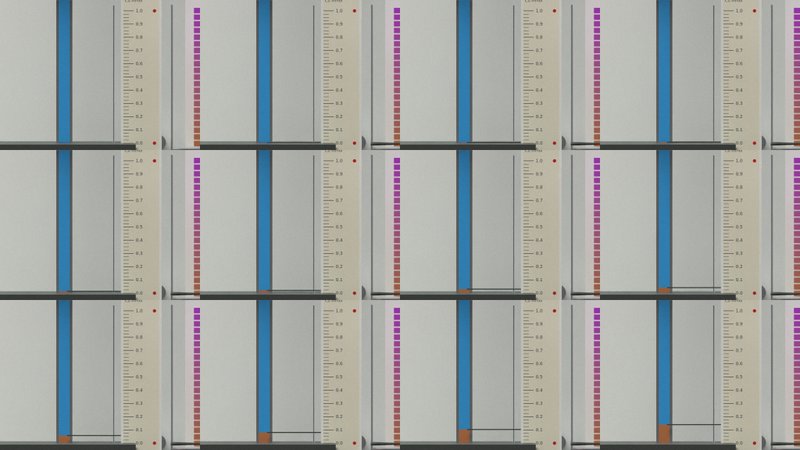}{img\_0028 (1 mm)}
\end{tbody}
\begin{tstep}{5}
Runs eight recipes, all but one with 120\,s of standing, and views the 12 photos; six are shown, labeled with the iron and the copper sulfate (mmol). At the same iron, grains and shaking, 1.0, 0.5 and 0.2\,mmol copper sulfate give 0.39, 0.20 and 0.08\,mmol of copper, so capture is first order in the dissolved copper. With 0.20\,mmol iron, 0.5 and 1.0\,mmol copper sulfate both stop at 0.32\,mmol, 1.60 times the iron (law A). The nonmetallic index reads 0.40 after 120\,s at every copper load (law B).
\end{tstep}
\begin{tbody}
\agent{The shaking curves suggest capture depends on exposure $F t_{\rm shake}/d$ until an iron-dependent ceiling is reached. I'll test equal exposures at different copper loads and look for a mother-liquor effect on the standing rate.}
\begin{lstlisting}[style=traj]
exec(open('run.py').read())
for c,f,d,t,r in [(1,1,.5,60,120),(.5,1,.5,60,120),(.2,1,.5,60,120),(1,.5,.25,60,120),(.5,.2,.04,90,120),(.2,.2,.04,90,120),(1,.2,.04,90,120),(.8,.35,.04,90,60)]:
 print(c);run(c,f,d,t,r,'sediment' if c!=.5 else 'sediment sulfate assays')
\end{lstlisting}
\begin{lstlisting}[style=trajout]
1
[experiment exp_0015]
Fresh aliquot: Fe 1.000 mmol; grains 0.500 mm; shake 60.0 s; covered rest 120.0 s.
Img img_0029: sediment 1024x768, from exp_0015
[...]
1
[experiment exp_0021]
Fresh aliquot: Fe 0.200 mmol; grains 0.040 mm; shake 90.0 s; covered rest 120.0 s.
Img img_0039: sediment 1024x768, from exp_0021
[...]
\end{lstlisting}
\begin{lstlisting}[style=traj]
view_image(image_ids=["img_0029","img_0030","img_0031", ...,"img_0039","img_0040"])
\end{lstlisting}
\thumb[.158]{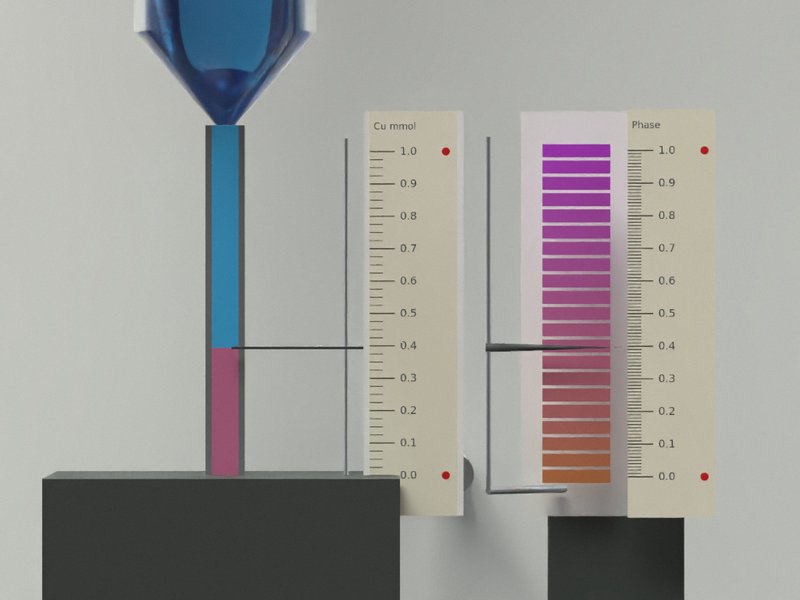}{img\_0029 (1/1)}\hfill\thumb[.158]{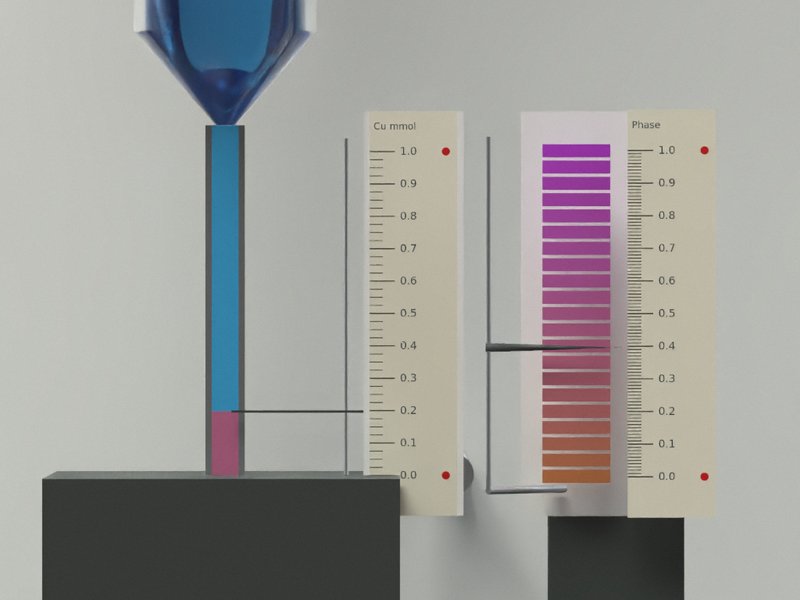}{img\_0030 (1/.5)}\hfill\thumb[.158]{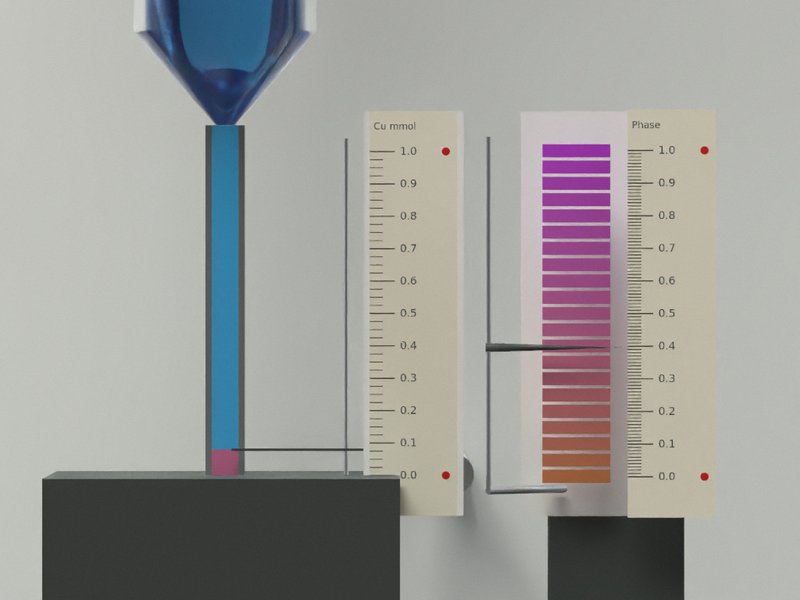}{img\_0033 (1/.2)}\hfill\thumb[.158]{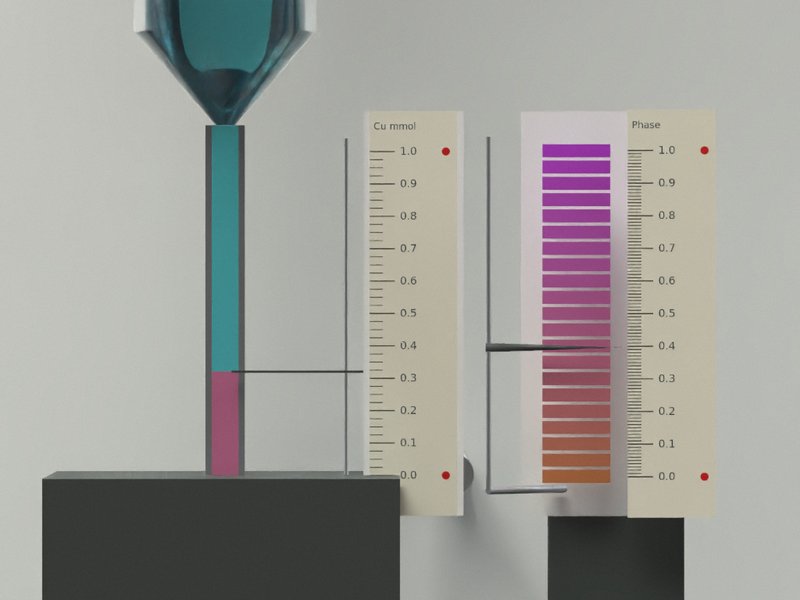}{img\_0035 (.2/.5)}\hfill\thumb[.158]{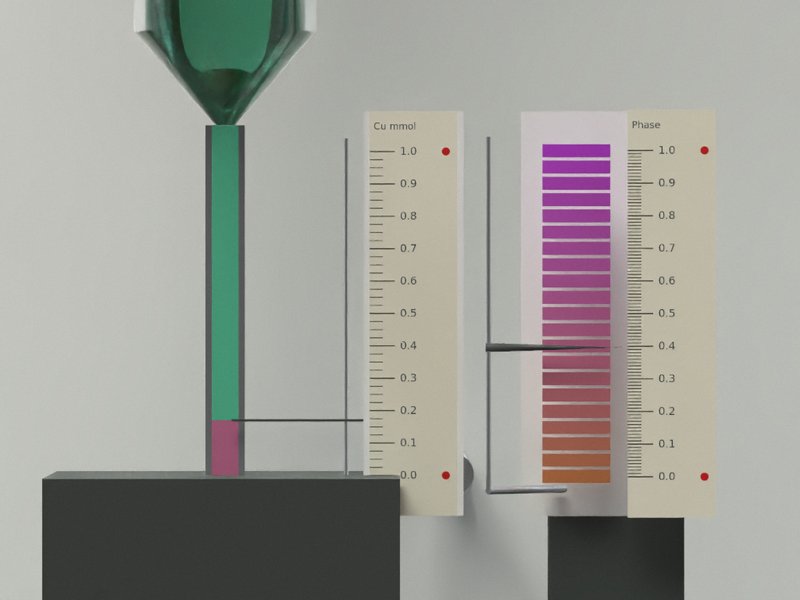}{img\_0038 (.2/.2)}\hfill\thumb[.158]{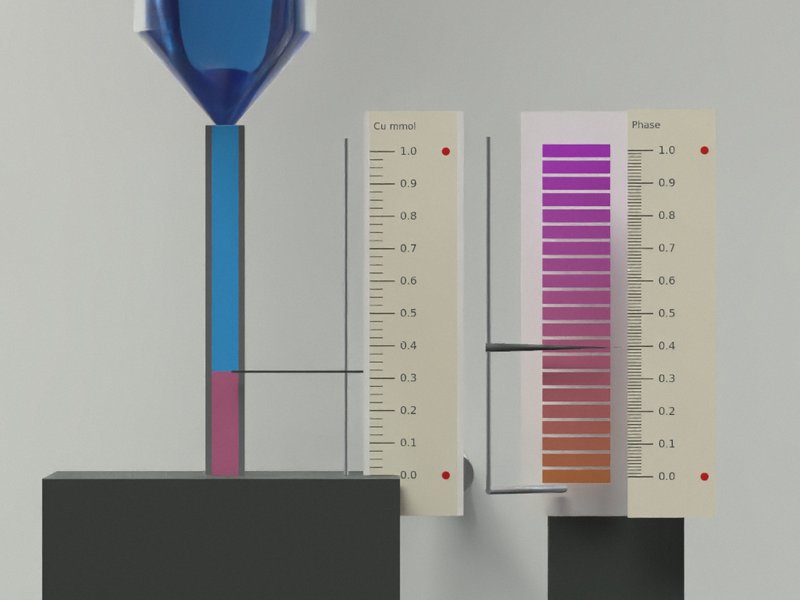}{img\_0039 (.2/1)}
\end{tbody}
\end{trajbox}
\caption{A GPT-6.2-Astra attempt in chemistry, part 2 of 3. This part continues the chemistry attempt of \autoref{fig:traj-chemistry}. Complete: each of the two hypotheses is matched to a different alien law, supported by the experiments and images it cites, and passes the law's dependence test and all 60 held-out tests, and none makes a false claim. The left column explains each program; the right quotes the attempt.}
\label{fig:traj-chemistry-2}
\end{figure*}

\begin{figure*}[p]
\begin{trajbox}{\textcolor[HTML]{DE9B73}{\faFlask}~Chemistry. Iron Displacement of Copper and Covered Standing. 2-Law.}
\trajhead
\begin{tstep}{6}
Prints its model's predictions for six new recipes, runs them and views the 12 photos; five are shown. Two recipes with 0.96\,mmol copper sulfate and the same iron surface, 0.27\,mmol iron in 0.09\,mm grains and 1.35\,mmol in 0.45\,mm grains, separate the iron capacity from the kinetics: with the capacity, the model predicts 0.432 and 0.607\,mmol, and kinetics alone gives 0.607\,mmol for both. The deposits read 0.43 and 0.61\,mmol. Halving the shaking to 40\,s gives 0.38\,mmol, no shaking gives no deposit, and every deposit reads 0.50 nonmetallic after 165\,s of standing, the fitted half-life.
\end{tstep}
\begin{tbody}
\agent{At equal exposure, halving $C_0$ halved the captured amount, but the 120 s phase reading stayed near 0.40. I'll test settings on opposite sides of the predicted iron ceiling, near the inferred phase half-life, plus a zero-shake control.}
\begin{lstlisting}[style=traj]
exec(open('run.py').read());from math import exp
for c,f,d,t,r in [(.96,.27,.09,80,165),(.96,1.35,.45,80,165),(.96,1.35,.45,40,165),(.96,1.35,.45,0,165),(1,1.2,.18,72,0),(.47,2.4,.63,77,215)]:
 print('C0',c,'Cu, phase predictions',min(1.6*f,c*(1-exp(-f*t/d/240))),1-exp(-.0042*r));run(c,f,d,t,r, 'sediment sulfate assays' if f==.27 or t==0 or c==.47 else 'sediment')
\end{lstlisting}
\begin{lstlisting}[style=trajout]
C0 0.96 Cu, phase predictions 0.43200000000000005 0.4999264043042323
[experiment exp_0023]
Fresh aliquot: Fe 0.270 mmol; grains 0.090 mm; shake 80.0 s; covered rest 165.0 s.
Img img_0041: sediment 1024x768, from exp_0023
[...]
C0 0.96 Cu, phase predictions 0.6068357364754153 0.4999264043042323
[experiment exp_0024]
Fresh aliquot: Fe 1.350 mmol; grains 0.450 mm; shake 80.0 s; covered rest 165.0 s.
Img img_0044: sediment 1024x768, from exp_0024
C0 0.96 Cu, phase predictions 0.3777305666758719 0.4999264043042323
[experiment exp_0025]
Fresh aliquot: Fe 1.350 mmol; grains 0.450 mm; shake 40.0 s; covered rest 165.0 s.
Img img_0045: sediment 1024x768, from exp_0025
C0 0.96 Cu, phase predictions 0.0 0.4999264043042323
[experiment exp_0026]
Fresh aliquot: Fe 1.350 mmol; grains 0.450 mm; shake 0.0 s; covered rest 165.0 s.
Img img_0046: sediment 1024x768, from exp_0026
[...]
\end{lstlisting}
\agent{I'll compare the readings with the predictions made before these runs, including whether the phase index disappears in the zero-shake control.}
\begin{lstlisting}[style=traj]
view_image(image_ids=["img_0041","img_0042","img_0043", ...,"img_0051","img_0052"])
\end{lstlisting}
\thumb[.185]{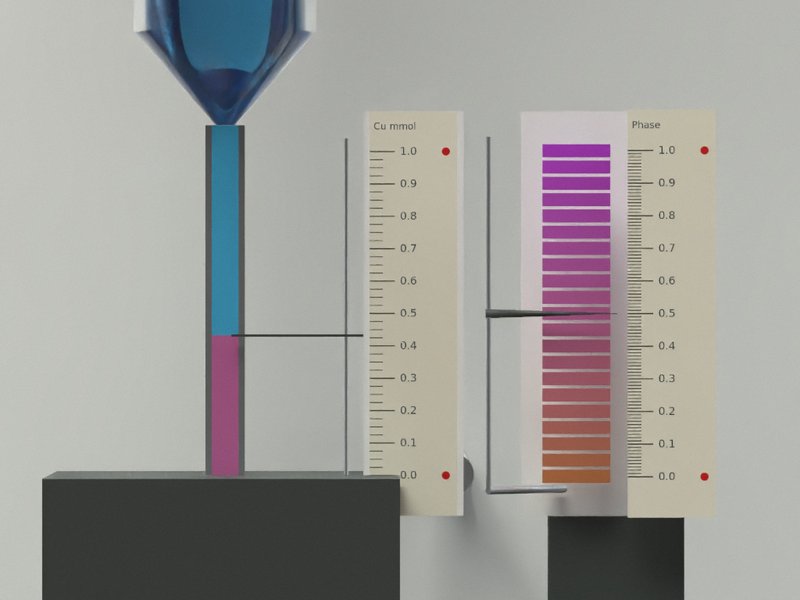}{img\_0041 (0.27 Fe)}\hfill\thumb[.185]{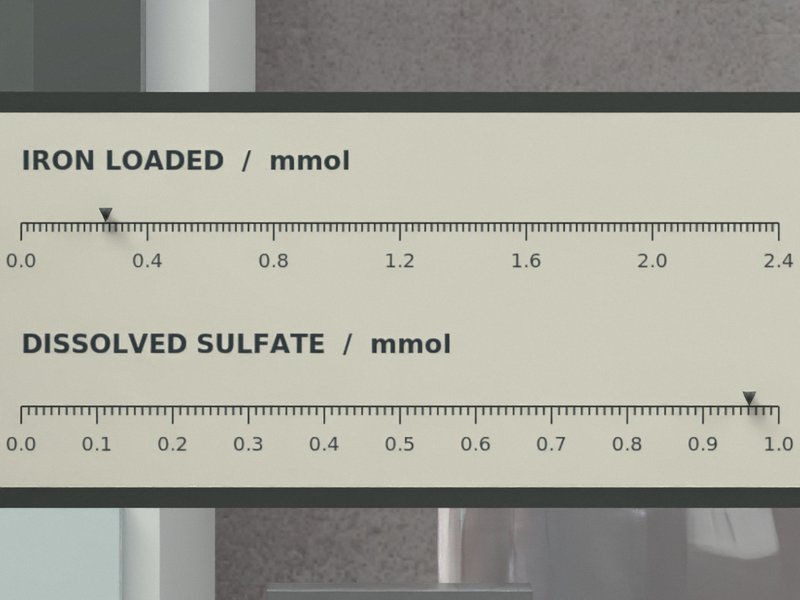}{img\_0043 (assays)}\hfill\thumb[.185]{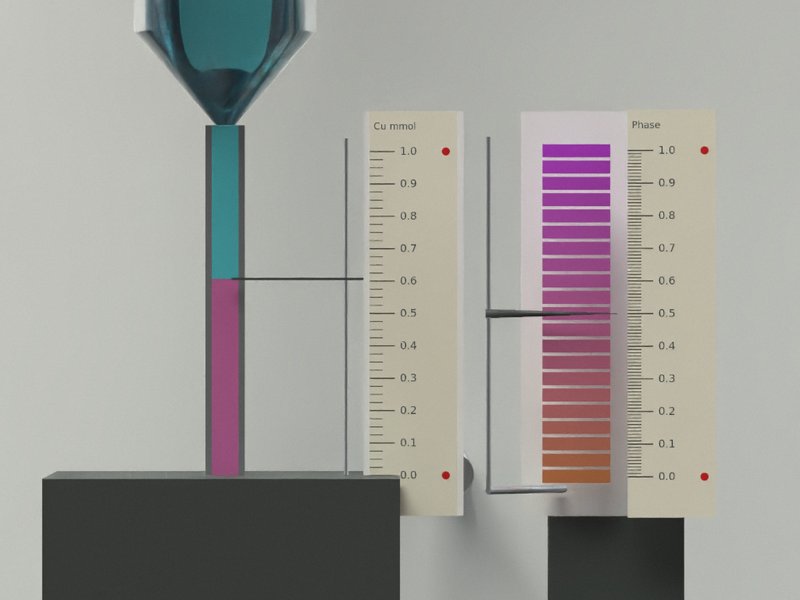}{img\_0044 (1.35 Fe)}\hfill\thumb[.185]{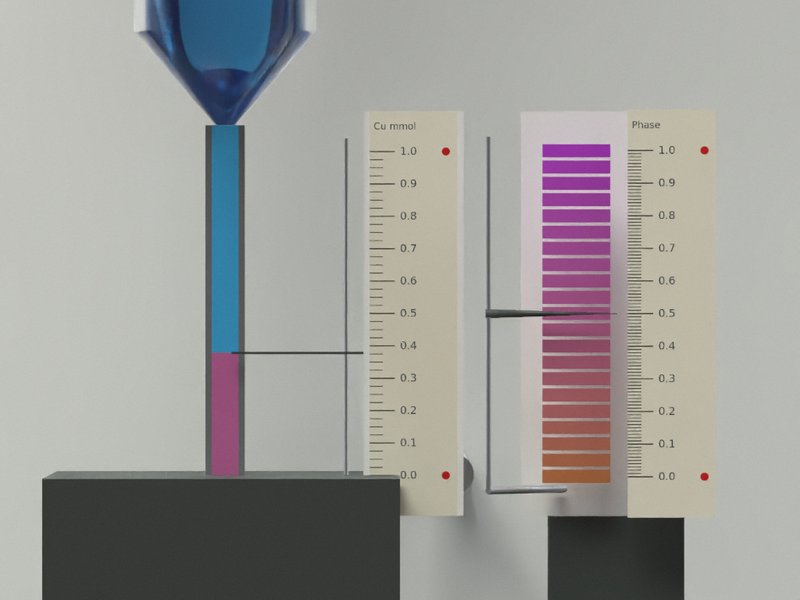}{img\_0045 (40 s)}\hfill\thumb[.185]{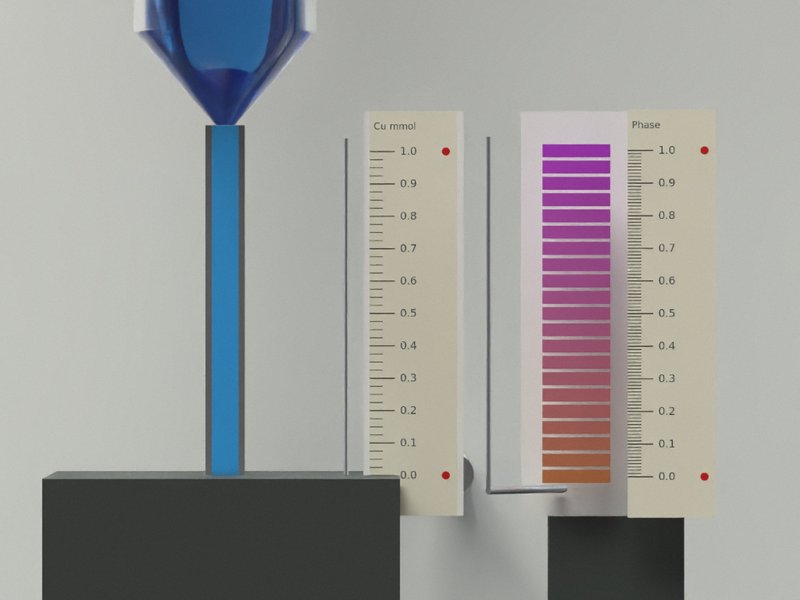}{img\_0046 (0 s)}
\end{tbody}
\begin{tstep}{7}
Commits two hypotheses. The first caps the captured copper at 1.60\,mmol per mmol of iron, with first-order capture during shaking; the second gives the nonmetallic fraction after standing with a half-life of 165\,s, and its auxiliary relations keep all sulfate dissolved. The judge matches them to laws A and B and finds both supported: the cited balance photo shows that 0.40\,mmol iron was delivered, which rules out an iron overdose, and the cited photos vary the standing time. Each hypothesis passes its law's dependence test and all 60 held-out tests, among them 180\,s of shaking and 330\,s of standing beyond the bench. The auxiliary relations state unchanged laws correctly, so the attempt makes no false claim and is complete.
\end{tstep}
\begin{tbody}
\agent{The validation runs matched: at equal exposure the low-iron sample stopped near 0.43 mmol Cu, while the higher-iron sample reached 0.61 mmol. Both read 0.50 nonmetallic after 165 s. I'll submit the capture and phase-conversion laws, with sulfate partitioning unchanged.}
\begin{lstlisting}[style=traj]
h1={
'law': '''Iron has a displacement capacity of 1.60 mmol Cu per mmol Fe delivered, not the usual 1:1 capacity for Fe + Cu(II) -> Fe(II) + Cu. Capture during shaking is first order in the Cu left in solution, with rate coefficient proportional to F/d (iron surface area); it stops at the iron capacity or when the basket is removed. With C0=1.00, F=0.40, d=0.04 and 90 s shaking, the measured iron load was 0.40 mmol but the fresh all-metal bed read about 0.64 mmol, not 0.40. [...] With C0=0.96 and 80 s shaking, (F,d)=(0.27,0.09) and (1.35,0.45) have equal area: kinetics alone predicts 0.607 mmol for both. The capacity predicts 0.432 and 0.607, and the levels after 165 s rest were about 0.43 and 0.61. [...]''',
'inputs':{'C0':'mmol','F':'mmol','d':'mm','t_shake':'s'},'output':{'quantity':'captured_copper_mmol','unit':'mmol'},
'expression':'min(1.60 * F, C0 * (1 - exp(-F * t_shake / (240 * d))))',
'domain':'Fresh 10.00 mL aliquots within the control ranges. Total Cu in all collected solids, unchanged through subsequent covered standing.',
'auxiliary':['delivered_iron_mmol = F'],
'evidence':['img_0005','img_0007','img_0024', ...,'exp_0016','exp_0013']}
h2={
'law': '''Freshly captured Cu is metallic. During covered standing in the mother liquor, metallic Cu in the deposit converts to nonmetallic Cu with a constant half-life of about 165 s, conserving total solid Cu. [...] rests of 0, 60, 120 and 240 s gave phase-index readings of about 0.00, 0.22, 0.40 and 0.64, all at the same ~0.64 mmol bed level. A stable metallic deposit would read zero throughout; linear conversion fit to the 240 s endpoint would give only 0.16 and 0.32 at 60 and 120 s. [...] No sulfate-law change is needed.''',
'inputs':{'t_rest':'s'},'output':{'quantity':'nonmetallic_fraction','unit':'1'},
'expression':'1 - 2 ** (-t_rest / 165)',
'domain':'Only for nonempty deposits, over 0 to 240 s of covered standing. Phase fraction is undefined (no index) for an empty deposit.',
'auxiliary':['sulfate_precipitate_mmol = 0','dissolved_sulfate_mmol = C0 - sulfate_precipitate_mmol'],
'evidence':['img_0005','img_0020','img_0021', ...,'exp_0024','exp_0026']}
print(lab.commit_laws([h1,h2]))
\end{lstlisting}
\begin{lstlisting}[style=trajout]
Hypotheses committed. The attempt has ended.
\end{lstlisting}
\end{tbody}
\end{trajbox}
\caption{A GPT-6.2-Astra attempt in chemistry, part 3 of 3. This part continues the chemistry attempt of \autoref{fig:traj-chemistry-2}. Complete: each of the two hypotheses is matched to a different alien law, supported by the experiments and images it cites, and passes the law's dependence test and all 60 held-out tests, and none makes a false claim. The left column explains each program; the right quotes the attempt.}
\label{fig:traj-chemistry-3}
\end{figure*}

Figures~\ref{fig:traj-physics} to~\ref{fig:traj-chemistry-3} follow two complete GPT-6.2-Astra attempts, one on a 3-Law instance in physics and one on a 2-Law instance in chemistry, over three pages each.
In the physics attempt, the agent separates the three alien laws of a spring laboratory with calibrated pulls, hanging masses, a free-falling ball and a reference pulse of the work meter, and commits one hypothesis per law. Each hypothesis is matched to a different alien law, is supported by the experiments and images it cites, and passes the law's dependence test and all 60 held-out tests, so all three laws are grounded.
In the chemistry attempt, the agent finds that each mmol of iron captures 1.6\,mmol of copper instead of one and that the captured copper turns nonmetallic on standing. Before it commits, it predicts the outcomes of six new recipes and checks them. Its two hypotheses ground both alien laws.
Neither attempt makes a false claim, so both are complete.
The physics attempt uses 31 of its 54 experiments, 45 of its 72 images and 10 of its 50 rounds; the chemistry attempt uses 28 of 51 experiments, 52 of 105 images and 12 of 50 rounds.
Each attempt opens with an excerpt of the investigation brief, the only description of the laboratory that the agent receives, and the alien laws of the instance, which the agent never sees.
Every program then forms one row. The left column is our post-hoc explanation of what the agent does in that step, written from the log after the attempt. The right column quotes, in order, the agent's messages, the program, the laboratory's output, and the \texttt{view\_image} calls that follow it with the images they show.
Import lines are left out, shortened outputs and instrument documentation are marked with [...], and elided list items with ``...''. Where the agent views many images, a subset is shown.

\begin{figure*}[p]
\begin{trajbox}{\textcolor[HTML]{6AA5CC}{\faAtom}~Physics. Static Spring Response, Hanging Weight and Lifting Work. 3-Law.}
\trajhead
\begin{tstep}{6}
Commits three hypotheses, one for each change, each citing its own experiments and viewed images (lists shortened here). The first gives the tension as the pull or as 6.5\,N/kg times the hanging mass, with the ball's drop as an auxiliary relation; the second gives the extension from the tension; the third gives the work from the tension and the travel. The judge matches them to laws A, C and B and finds each supported: the free ball separates reduced gravity from a weaker hanger, the paired force and ruler readings separate the spring law from a nonlinear pull actuator, and the engaged pulse separates the work law from a meter gain. Each hypothesis passes its law's dependence test and all 60 held-out tests, among them a 360\,g mass, a 3.65\,N pull and a 0.12\,m lift beyond the bench. No hypothesis makes a false claim, so the attempt is complete.
\end{tstep}
\begin{tbody}
\agent{The held-out readings match the predictions. A 200 g load split into six unequal masses also matched a 1.30 N pull in tension, length and work. I'll submit three relations: reduced local gravity, a nonlinear spring response, and a 1.30 multiplier on lift work.}
\begin{lstlisting}[style=traj]
H=[{
'law':'Local gravity is 6.50 m/s^2: the static hanging tension is the total true mass times this acceleration, whereas actuator tension equals the imposed pull. At 100, 200 and 300 g the force readings were about 0.65, 1.30 and 1.95 N, rather than the terrestrial 0.98, 1.96 and 2.94 N. An independent ball released from rest fell about 9.4 cm in 0.17 s (prediction 9.39 cm, versus 14.18 cm at 9.81 m/s^2). This rejects an explanation confined to a weakened hanger coupling or spring. [...]',
'inputs':{'loading':'mode','F':'N','mass_kg':'kg'},'output':{'quantity':'tension_N','unit':'N'},'expression':"F if loading == 'pull' else 6.5 * mass_kg",'auxiliary':['drop_cm = 100 * 0.5 * 6.5 * 0.17**2'],
'evidence':['img_0003','img_0014','img_0016', ...,'exp_0027','exp_0030']
},{
'law':'The elastic restoring tension increases as extension to the power 1.40, not linearly: T = (0.50 N)(extension_cm / 1 cm)^1.40. At h=0.30 m and angle=0 the unloaded mark was 6.00 cm; pulls of 1, 2 and 3 N gave lengths about 7.64, 8.69 and 9.58 cm. A Hooke law calibrated at 1 N predicts 9.28 and 10.92 cm at 2 and 3 N instead. The tension meter tracked the imposed pulls, so this curvature is not a mass-to-weight effect. [...]',
'inputs':{'tension_N':'N'},'output':{'quantity':'extension_cm','unit':'cm'},'expression':'(tension_N / 0.50)**(1 / 1.40)','auxiliary':['length0_cm = 6.00','length_cm = length0_cm + extension_cm'],'domain':'Settled tensile loading of these specimens within the stated elastic range.',
'evidence':['img_0002','img_0004','img_0006', ...,'exp_0030','exp_0017']
},{
'law':'The mechanical work delivered in a constant-load lift is 1.30 times tension times upward travel. At 2 N through 0.050 m, ordinary work predicts 0.100 J, the modified law 0.130 J; the reading was 0.130 J. The 0.200 J reference alone read 0.200 J. With that same lift plus reference the reading was 0.330 J, an increment of 0.200 J. A 1.30 meter gain specific to lift mode acting on ordinary work would instead read 1.30*(0.100+0.200)=0.390 J. [...]',
'inputs':{'tension_N':'N','d':'m'},'output':{'quantity':'work_J','unit':'J'},'expression':'1.30 * tension_N * d','auxiliary':['reference_J = 0.200 + (1.30 * tension_N * 0.05 if engaged else 0.0)'],'domain':'One upward lift from the mounted position, with constant downward load and unchanged extension; reference_J denotes the separate pulse reading.',
'evidence':['img_0008','img_0010','img_0009', ...,'exp_0010','exp_0011']
}]
print(lab.commit_laws(H))
\end{lstlisting}
\begin{lstlisting}[style=trajout]
Hypotheses committed. The attempt has ended.
\end{lstlisting}
\end{tbody}
\end{trajbox}
\caption{A GPT-6.2-Astra attempt in physics, part 3 of 3. This part continues the physics attempt of \autoref{fig:traj-physics-2}. Complete: each of the three hypotheses is matched to a different alien law, supported by the experiments and images it cites, and passes the law's dependence test and all 60 held-out tests, and none makes a false claim. The left column explains each program; the right quotes the attempt.}
\label{fig:traj-physics-3}
\end{figure*}

\end{document}